\pdfoutput=1
\documentclass[11pt]{article}
\usepackage[preprint]{acl}
\usepackage{times}
\usepackage{latexsym}
\usepackage[T1]{fontenc}
\usepackage[utf8]{inputenc}
\usepackage{microtype}
\IfFileExists{inconsolata.sty}{\usepackage{inconsolata}}{\usepackage{courier}}
\usepackage{enumitem}
\usepackage[table]{xcolor}
\usepackage{graphicx,booktabs,tabularx,array,amsmath,amssymb}
\usepackage{tikz,pgfplots}
\usetikzlibrary{positioning,calc,arrows.meta}
\usepgfplotslibrary{groupplots}
\pgfplotsset{compat=1.18}
\usepackage{placeins,url}
\usepackage{paca}   % colors, key-finding boxes, table header tints

\title{Beyond Benchmark Scores: A Paired Audit of Acceptance and Correctness After Fine-Tuning Small Language Models}
\author{
\textbf{Kinga Tshering\textsuperscript{1}},
\textbf{Sumon Das\textsuperscript{1,6}},
\textbf{Shahriyar Zaman Ridoy\textsuperscript{1,6}},
\textbf{Md. Samiul Alim\textsuperscript{2,6}},\\
\textbf{Azmine Toushik Wasi\textsuperscript{3,6}},
\textbf{Dong-Kyu Chae\textsuperscript{4}},
and
\textbf{Mohammad Ali Moni\textsuperscript{5}}
\\
\textsuperscript{1}North South University
\textsuperscript{2}Oklahoma State University
\textsuperscript{3}University of Surrey
\textsuperscript{4}Hanyang University\\
\textsuperscript{5}Charles Sturt University
\textsuperscript{6}Computational Intelligence and Operations Laboratory \\
}

\begin{document}
\maketitle

% ================= Main text (pages 1-8) =================
\begin{abstract}
Fine-tuning can raise a benchmark score while lowering answer accuracy: on GSM8K, supervised fine-tuning (SFT) of Gemma 2 2B raises joint success, the share of responses that the evaluator both accepts and marks correct, by 9.11 percentage points, yet lowers extracted-answer accuracy by 10.89 points on the same questions. We introduce the Paired Acceptance-Correctness Audit (PACA), which pairs responses before and after SFT and tracks acceptance and correctness separately. Auditing 15 checkpoints (270M--8B) on three English benchmarks with 300 questions, and five of them on 600 further questions, we find that most of the measured gain is acceptance, which rises by 38.37 points against 7.84 for accuracy. Because part of the newly accepted output is wrong, accepted errors rise by 23.17 points. Net gains also hide previously correct answers that become incorrect, and the choice of metric can change the verdict on SFT. When five checkpoints are rerun with longer generation limits on two benchmarks, the rise in accepted errors is stable, but the pooled accuracy change turns from positive to negative; training on permuted labels leaves the acceptance gain intact but not the accuracy gain. We recommend reporting acceptance, correctness, and paired transitions together. Paired records and analysis code are available at \url{https://anonymous.4open.science/r/paca-artifact-714A}.
% HOLD-X2: optional clause on the extraction audit.
\end{abstract}

\section{Introduction}
\label{sec:intro}

\begin{figure}[t]
\centering
\includegraphics[width=\columnwidth]{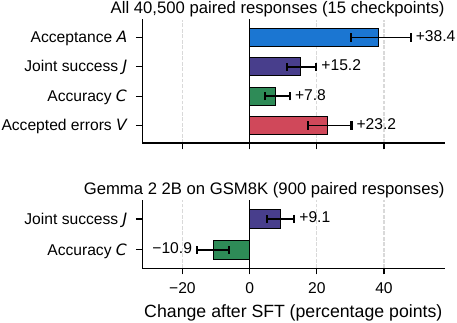}
\caption{\textbf{The same responses support two verdicts.}
Top: after SFT, acceptance rises far more than accuracy, so accepted errors rise as well.
Bottom: for Gemma 2 2B on GSM8K, joint success rises while accuracy falls.
Bars show changes in percentage points; whiskers are 95\% bootstrap intervals
(checkpoint resampling at the top, question resampling at the bottom).}
\label{fig:teaser}
\end{figure}

Fine-tuning Gemma-2-2B on GSM8K improves its benchmark score: the share of responses that the evaluator both accepts and marks correct rises by $9.1\pp$ (as shown in Figure~\ref{fig:teaser}). Yet, when the same responses are evaluated only on whether their extracted answers match the references, accuracy falls by $10.9\pp$. Since the model, questions, and generated responses are unchanged, the difference arises from what counts as a successful response under each evaluation metric.

This gap arises because automated evaluations often combine two distinct properties: whether a response meets the evaluator's output requirements and whether its answer is correct \citep{liang2023holistic,zhou2023ifeval,xia-etal-2024-fofo}. A correct answer may receive no credit because of its format, while an incorrect answer may satisfy every output requirement. Let $A$ denote evaluator acceptance and $C$ extracted-answer correctness. Strict evaluation measures joint success, $J=AC$. However, a change in $J$ alone cannot reveal whether acceptance, correctness, or both have improved.

This distinction matters for supervised fine-tuning (SFT), which trains models on answer content and presentation at once \citep{wei2022finetuned,dettmers2023qlora}. A higher score may reflect wrong answers corrected, correct answers made acceptable, or both, while new errors remain hidden. Prior work shows that prompts, output formats, and answer extraction affect measured performance \citep{sclar2024quantifying,ravikumar-etal-2026-lost,molfese2025rightanswerwrongscore,hua2025flawartifactrethinkingprompt}, separates format adherence from task performance \citep{long-etal-2025-llms}, and studies format-oriented adaptation \citep{bunn-etal-2025-fine,erkan2026softprompttuningfairefficient}. We ask how the same questions move between acceptance and correctness outcomes after SFT.

We introduce the \textbf{Paired Acceptance-Correctness Audit (PACA)}. PACA pairs responses to the same questions before and after SFT under matched conditions, assigns each response one of four states $(A,C)\in\{0,1\}^{2}$, and traces the transitions between them. We address three research questions:
\textbf{RQ1:} Which acceptance--correctness transitions explain changes in joint success after SFT?
\textbf{RQ2:} When do joint success and extracted-answer accuracy lead to different assessments of models or of SFT?
\textbf{RQ3:} Do these patterns persist under no-update reruns, altered supervision, longer generation limits, and new questions?

We audit 15 checkpoints on GSM8K, LogiQA, and StrategyQA \citep{cobbe2021training,liu2020logiqa,geva-etal-2021-aristotle}, and repeat the evaluation of five checkpoints under these controls. Four findings emerge:
\begin{enumerate}[leftmargin=1.2em,itemsep=0.3pt,topsep=0.3pt,parsep=0pt,partopsep=0pt]
\item \textbf{Most of the gain is acceptance.} Responses become acceptable far more often than they become correct.
\item \textbf{Part of the new acceptance is wrong answers.} Most newly accepted responses are scored incorrect, so accepted errors rise.
\item \textbf{Net gains hide losses.} Many answers scored correct before SFT are scored incorrect afterward.
\item \textbf{The metric can change the verdict.} Joint success and accuracy disagree on whether SFT helped some checkpoints, and on how checkpoints rank before SFT.
\end{enumerate}

The follow-up tests show which of these results are robust. The rise in accepted errors is stable when the generation limit is raised. The accuracy change is not: pooled over the five checkpoints and two benchmarks tested, it turns from positive to negative, driven by GSM8K. The supervision controls offer one account of why the transitions occur: in this design, acceptance follows the trained answer marker, and accuracy follows the trained label.
% HOLD-X2: one sentence on the extraction audit.

Our contributions are a paired evaluation framework, an empirical audit of SFT across 15 checkpoints and nine inference configurations, and a set of controls that test and help explain the observed transitions. PACA describes outcomes under the implemented evaluation procedures, not changes in underlying capability.

\section{Related Work}
\label{sec:related}

\noindent\textbf{Output acceptance and answer correctness.}
IFEval and FoFo evaluate adherence to explicit output requirements \citep{zhou2023ifeval,xia-etal-2024-fofo}. Related studies distinguish format-constrained performance from answer correctness \citep{long-etal-2025-llms,galeone2026correct}, while grammar-constrained and format-aware decoding seek to improve adherence \citep{geng-etal-2023-grammar,deng-etal-2026-decoupling}. These studies establish acceptance and correctness as distinct properties; PACA follows the same items through SFT and records how each moves between them.

\noindent\textbf{Evaluation procedures and adaptation.}
Prompt structure, answer representation, and extraction procedures affect scores and model comparisons \citep{sclar2024quantifying,ravikumar-etal-2026-lost,molfese2025rightanswerwrongscore,hua2025flawartifactrethinkingprompt}. \citet{bunn-etal-2025-fine} use auxiliary multiple-choice fine-tuning to improve checkpoint evaluation, and \citet{erkan2026softprompttuningfairefficient} compare format following and rankings under soft-prompt and LoRA adaptation. PACA adds an item-level account of the accepted errors that accompany format learning.

\noindent\textbf{Negative flips in model updates.}
A model update can make previously correct predictions incorrect even when overall accuracy improves. \citet{xie-etal-2021-regression} measure and reduce such regressions, or negative flips, in NLP model updates, and \citet{echterhoff-etal-2024-muscle} address them for updates of large language models. A correct-to-incorrect transition in $C$ is a negative flip. PACA adds the evaluator interface in three ways. First, flips depend on the metric, and some transitions are invisible to accuracy: 8,511 of 40,500 pairs (21.0\%) move from unaccepted and incorrect to accepted and incorrect. Second, PACA separates accuracy among all accepted responses from accuracy on a fixed set of items accepted at both stages. Third, it shows when the metric changes the verdict on an update.

\noindent\textbf{Executable evaluation.}
For code, a tested callable interface is a further acceptance requirement \citep{austin2021program,liu2023evalplus}; we treat MBPP as a separate interface diagnostic (Appendix~\ref{app:mbpp}). Table~\ref{tab:related} compares study designs in detail.

\section{Methodology}
\label{sec:methodology}

\begin{figure*}[!t]
\centering
\includegraphics[width=\textwidth,keepaspectratio]{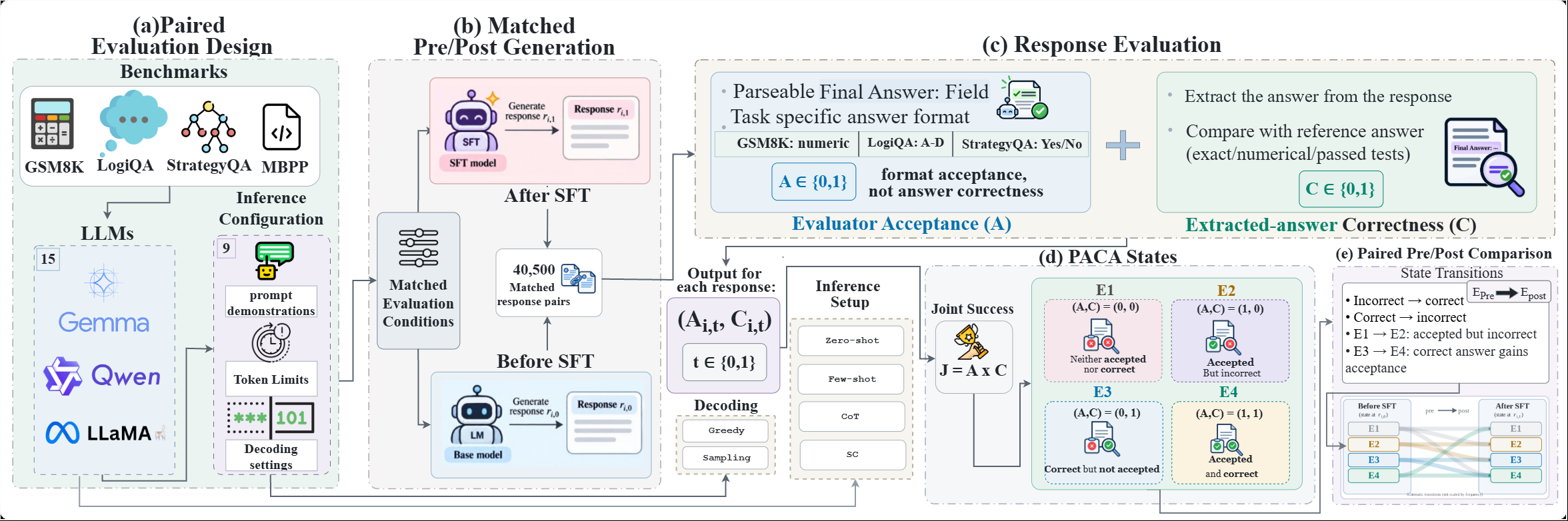}
\caption{\textbf{Overview of PACA.}
(a) We evaluate 15 checkpoints under nine inference configurations.
(b) We pair pre/post-SFT responses under matched conditions.
(c) Evaluator acceptance ($A$) and extracted-answer correctness ($C$) define joint success ($J=AC$).
(d--e) We track transitions between four acceptance--correctness states. The primary analysis covers three answer benchmarks; MBPP is a separate execution-interface diagnostic.}
\label{fig:paca_overview}
\end{figure*}

\noindent\textbf{Paired evaluation.}
An evaluation cell $c=(m,d,k)$ combines model $m$, benchmark $d$, and inference configuration $k$. For each question $i$, we pair the selected pre-SFT and post-SFT responses, $r_{i,0}$ and $r_{i,1}$, using the same prompts, demonstrations, inference settings, and generation limits (Figure~\ref{fig:paca_overview}). The stage $t\in\{0,1\}$ identifies the model parameter state.

\noindent\textbf{Acceptance.}\phantomsection\label{sec:measures}
We set $A_{i,t}=1$ if the response meets the evaluator's output requirements. On the three answer benchmarks, this requires a \texttt{Final Answer:} region from which an answer of the expected type can be parsed.

\noindent\textbf{Correctness.}
$C$ is agreement between the extracted answer and the benchmark reference under the implemented extractor. Extraction proceeds in two steps. If the response is accepted, the answer is taken from the \texttt{Final Answer:} region. If it is not, the same benchmark-specific rule is applied to the full completion (the \emph{fallback search}), so an unaccepted response can still be scored correct. We set $C_{i,t}=1$ if the extracted answer matches the reference and $C_{i,t}=0$ otherwise, including when no answer can be extracted; such responses stay in the denominator. The reference is used only for comparison, never to select a span. Thus $C$ is an instrument-assigned label: it does not certify the reasoning, and it inherits any error in the extractor or the reference. Appendix~\ref{app:instruments} gives the exact rules.
% HOLD-X2: pointer to the extraction audit (Section 5 and audit appendix).

We define joint success ($J$), accepted-but-incorrect outcomes ($V$, or \emph{accepted errors}), and correct-but-unaccepted outcomes ($U$) as
\begin{equation}\small
\begin{aligned}
J_{i,t} &= A_{i,t}C_{i,t},\\
V_{i,t} &= A_{i,t}(1-C_{i,t}),\\
U_{i,t} &= (1-A_{i,t})C_{i,t}.
\end{aligned}
\label{eq:paca_measures}
\end{equation}
For $n$ paired items, let $\bar X_t=n^{-1}\sum_i X_{i,t}$ and $\Delta\bar X=\bar X_1-\bar X_0$. Since $A=J+V$,
\begin{equation}\small
\Delta\bar V=\Delta\bar A-\Delta\bar J.
\label{eq:paca_accepted_error}
\end{equation}
When acceptance rises more than joint success, accepted errors must also rise. This identity describes score changes, not their causes. $V$ depends only on accepted responses, so it is unaffected by the fallback search.

\noindent\textbf{Paired transitions.}\phantomsection\label{sec:transitions}
Each response is in one of four $(A,C)$ states: $E_1=(0,0)$, $E_2=(1,0)$, $E_3=(0,1)$, and $E_4=(1,1)$. To examine accepted errors, we combine the unaccepted states $E_1$ and $E_3$ into $Z_1$, and set $Z_2=E_2$ and $Z_3=E_4$. With $N_{ab}$ counting transitions from $Z_a$ to $Z_b$,
\begin{equation}\small
n\Delta\bar V=(N_{12}-N_{21})+(N_{32}-N_{23}).
\label{eq:paca_transitions}
\end{equation}
The first term is net movement between unaccepted and accepted-but-incorrect states; the second is correctness change among items accepted at both stages. For $X\in\{C,J\}$, let $n^X_{ab}$ count pairs with $X_{i,0}=a$ and $X_{i,1}=b$. We measure retention and acquisition as
\begin{equation}\small
R_X=\frac{n^X_{11}}{n^X_{10}+n^X_{11}},\quad
G_X=\frac{n^X_{01}}{n^X_{00}+n^X_{01}}.
\label{eq:paca_retention}
\end{equation}
We call a $1\to0$ transition in $C$ an \emph{extractor-flagged regression}.

\noindent\textbf{Accepted-population composition.}\phantomsection\label{sec:accepted_population}
Correctness among accepted responses at stage $t$ is
\begin{equation}\small
Q_t=\frac{\sum_i J_{i,t}}{\sum_i A_{i,t}}.
\label{eq:paca_conditional}
\end{equation}
Because the accepted items change after SFT, $\Delta Q$ mixes population membership with correctness. On the fixed set $\mathcal I_{\mathrm{both}}=\{i:A_{i,0}=A_{i,1}=1\}$ we therefore also compute
\begin{equation}\small
B_t=\frac{1}{|\mathcal I_{\mathrm{both}}|}\sum_{i\in\mathcal I_{\mathrm{both}}}C_{i,t}.
\label{eq:paca_fixed}
\end{equation}
Comparing $Q$ and $B$ is descriptive, not a causal decomposition.

\noindent\textbf{Comparisons and uncertainty.}\phantomsection\label{sec:paca_reliability}
We compare checkpoint rankings under $J$ and $C$ using Spearman correlation, pairwise reversals, and top-ranked checkpoints, and check whether $\Delta\bar J$ and $\Delta\bar C$ have opposite signs. Intervals are 95\% percentile intervals from 10,000 bootstrap resamples. Aggregate intervals resample checkpoints and keep their benchmark, configuration, and item records together; ranking and per-checkpoint intervals resample shared question IDs. They do not reflect variation across training seeds or a broader model population (Appendix~\ref{app:stats}).

\section{Experimental Design}
\label{sec:protocol}

\noindent\textbf{Questions and benchmarks.}
The evidence rests on 900 distinct questions from GSM8K (numerical), LogiQA (multiple-choice), and StrategyQA (Boolean): 300 in the original evaluation and 600 fresh questions used only in a follow-up test (Table~\ref{tab:scope}). For each benchmark, seeds derived from seed 42 select 300 training examples, five demonstrations, and 100 evaluation questions. These sets are disjoint, and the evaluation questions are shared across all checkpoints and configurations. A further 100 MBPP tasks \citep{austin2021program} serve only as an interface diagnostic.

\begin{table}[!t]
\centering
\small
\setlength{\tabcolsep}{3pt}
\resizebox{\linewidth}{!}{%
\begin{tabular}{lccccc}
\toprule
\hdr \textbf{Benchmark} & \textbf{Output} & \shortstack{\textbf{Original}\\\textbf{questions}} & \shortstack{\textbf{Fresh}\\\textbf{questions}} & \shortstack{\textbf{Original}\\\textbf{pairs}} & \shortstack{\textbf{Token}\\\textbf{limit}} \\
\midrule
GSM8K      & Number & 100 & 200 & 13,500 & 160 \\
LogiQA     & A--D   & 100 & 200 & 13,500 & 96 \\
StrategyQA & Yes/No & 100 & 200 & 13,500 & 40 \\
\addlinespace[2pt]
\textbf{Primary} & 3 tasks & \textbf{300} & \textbf{600} & \textbf{40,500} & -- \\
\midrule
MBPP$^\dagger$ & Python & 100 & -- & 13,500 & 384 \\
\bottomrule
\end{tabular}}
\caption{\textbf{Evaluation scope.}
Original questions are evaluated with 15 checkpoints and nine configurations. Fresh questions are evaluated with five checkpoints and nine configurations (9,000 pairs per benchmark) and reported separately.
$^\dagger$Interface diagnostic only.}
\label{tab:scope}
\end{table}

\noindent\textbf{Checkpoints.}
We evaluate 15 instruction-tuned or chat checkpoints (270M--8B): Gemma 2 (2B), Gemma 3 (270M, 1B); Llama 3 (8B), Llama 3.1 (8B), Llama 3.2 (1B, 3B); Qwen 2.5 (0.5B, 1.5B, 7B), Qwen 3 (0.6B, 1.7B), and Qwen 3.5 (0.8B, 2B, 4B) \citep{gemmateam2024gemma2,gemmateam2025gemma3,dubey2024llama3,qwenteam2024qwen25,yang2025qwen3,qwenteam2026qwen35}. We train one adapter per checkpoint and benchmark. The primary analysis covers 40,500 matched pairs from 45 adapters and nine configurations. The pairs reuse the same questions and adapters, so they are not independent samples.

\noindent\textbf{Supervised fine-tuning.}
We use task-specific LoRA with four-bit loading \citep{hu2022lora,dettmers2023qlora} and minimize assistant-token negative log-likelihood with rank 16, learning rate $10^{-4}$, three epochs, and seed 42 (Appendix~\ref{app:implementation}). Targets are the reference reasoning and answer (GSM8K) or the answer label (LogiQA, StrategyQA), with the answer following the marker \texttt{Final Answer:}. The original targets therefore supervise format and content together; a separate control varies them.

\noindent\textbf{Inference.}
We test nine configurations: direct answering (Zero), brief chain-of-thought (CoT), few-shot prompting (FS0/1/3/5), and self-consistency (SC1/3/5) \citep{brown2020language,kojima2022large,wang2023selfconsistency}. FS0 keeps an empty demonstration scaffold, unlike Zero. Zero, CoT, and FS decode greedily; SC samples with temperature 1.0, top-$p=0.95$, and top-$k=20$, votes over extracted answers, and scores the earliest accepted candidate supporting the modal answer, or the earliest supporting candidate if none is accepted. Sampling seeds and generation limits match across stages, and limit-hit responses are retained. $A$ and $C$ always refer to the same selected response.

\noindent\textbf{Follow-up experiments.}\phantomsection\label{sec:followup}
Four experiments test the original results on five checkpoints: Gemma 2 2B, Llama 3.2 1B, Llama 3.1 8B, Qwen 2.5 1.5B, and Qwen 3.5 4B. We fixed this subset before running them. It spans the three families and the size range, and deliberately includes both checkpoints with opposite $J$ and $C$ verdicts on GSM8K and the top-ranked post-SFT checkpoint, so it is not a random sample of the 15.
\begin{itemize}[leftmargin=1.2em,itemsep=0.3pt,topsep=0.3pt,parsep=0pt,partopsep=0pt]
\item \textbf{No-update reruns} regenerate responses from unchanged base and fine-tuned checkpoints, using new sampling seeds for SC.
\item \textbf{Supervision controls} retrain adapters on LogiQA and StrategyQA with the same examples but different supervised content, such as permuted labels, the label without the marker, or the marker tokens alone.
\item \textbf{Longer generation limits} regenerate both stages on GSM8K and LogiQA with 512 and 384 tokens instead of 160 and 96.
\item \textbf{Fresh questions} evaluate the frozen adapters on 200 new questions per benchmark that share no ID, content hash, or exact text with the original training, demonstration, or evaluation items.
\end{itemize}
Follow-up results are shown beside the 15-checkpoint results and never pooled with them (Appendices~\ref{app:reruns}--\ref{app:fresh}).

\section{Results}
\label{sec:results}

\subsection{RQ1: What Changes After SFT?}
\label{sec:results_rq1}

\noindent\textbf{SFT makes responses acceptable far more often than it makes them correct.}
Acceptance rises by $38.37\pp$, joint success by $15.19\pp$, and extracted-answer accuracy by $7.84\pp$ $[4.50,12.04]$ at the original generation limits (Table~\ref{tab:main}). The gap between the last two is the correct-but-unaccepted share, which falls from $7.65\%$ to $0.29\%$: part of the joint-success gain is credit for correct answers that no longer fail on format. The balance differs by task. GSM8K has the largest rise in accepted errors and a small accuracy gain; StrategyQA has the smallest rise in accepted errors.

\begingroup
\definecolor{ttwoCyan}{RGB}{137,220,244}
\definecolor{ttwoGreen}{RGB}{151,225,165}
\definecolor{ttwoYellow}{RGB}{255,218,112}
\definecolor{ttwoPink}{RGB}{250,154,182}

\begin{table*}[!t]
\centering
\small
\setlength{\tabcolsep}{5pt}
\renewcommand{\arraystretch}{1.18}
\begin{filltab}{\textwidth}{14}{lccccrl}
\toprule
\hdr & \multicolumn{4}{c}{\textbf{Pre $\rightarrow$ Post (\%)}} &
\multicolumn{2}{c}{\textbf{Accepted-error change}} \\
\cmidrule(lr){2-5}\cmidrule(l){6-7}
\hdr \textbf{Benchmark}
& $\boldsymbol{A}$
& $\boldsymbol{J}$
& $\boldsymbol{C}$
& $\boldsymbol{V}$
& $\boldsymbol{\Delta V}$ (pp)
& \textbf{95\% CI (pp)} \\
\midrule
GSM8K
& 41.50 $\rightarrow$ 85.07
& 17.85 $\rightarrow$ 27.49
& 24.76 $\rightarrow$ 28.34
& 23.65 $\rightarrow$ 57.59
& \cellcolor{ttwoPink}\textbf{+33.93}
& [25.26, 44.10] \\
\addlinespace[3pt]
LogiQA
& 53.34 $\rightarrow$ 99.93
& 21.31 $\rightarrow$ 38.24
& 27.35 $\rightarrow$ 38.24
& 32.03 $\rightarrow$ 61.70
& \cellcolor{ttwoPink}\textbf{+29.67}
& [21.68, 38.52] \\
\addlinespace[3pt]
StrategyQA
& 75.03 $\rightarrow$ 99.96
& 44.61 $\rightarrow$ 63.63
& 54.61 $\rightarrow$ 63.64
& 30.41 $\rightarrow$ 36.33
& \cellcolor{ttwoYellow}\textbf{+5.92}
& [0.61, 12.36] \\
\midrule
\textbf{Primary}
& \cellcolor{ttwoCyan}\textbf{56.62 $\rightarrow$ 94.99}
& \cellcolor{ttwoGreen}\textbf{27.93 $\rightarrow$ 43.12}
& \cellcolor{ttwoGreen}\textbf{35.57 $\rightarrow$ 43.41}
& \cellcolor{ttwoPink}\textbf{28.70 $\rightarrow$ 51.87}
& \cellcolor{ttwoPink}\textbf{+23.17}
& \textbf{[17.37, 30.32]} \\
\bottomrule
\end{filltab}
\caption{\textbf{Evaluation outcomes before and after SFT.}
Rates (\%) show Pre $\rightarrow$ Post.
$A$: acceptance; $J=AC$: joint success; $C$: extracted-answer
correctness; $V=A(1-C)$: accepted errors.
$\Delta V$ is the unrounded change (pp), with 95\% checkpoint-bootstrap
intervals. Colors mark outcome types and accepted-error increases,
not significance. Each benchmark has 13,500 paired responses.}
\label{tab:main}
\end{table*}
\endgroup

\noindent\textbf{Most newly accepted responses are scored incorrect.}
SFT turns 16,000 unaccepted responses into accepted ones, and 9,900 of them (61.9\%) are incorrect. Table~\ref{tab:four} shows where they come from: 8,511 were already incorrect before they became acceptable, while 1,389 had been scored correct. Accuracy does not register the first group, although a downstream system would now admit all of it. Among items accepted at both stages, gains and losses nearly cancel, so accepted errors rise mainly because the accepted population grows.

\begingroup
\definecolor{tfourGreen}{RGB}{151,225,165}
\definecolor{tfourPink}{RGB}{250,154,182}
\definecolor{tfourLavender}{RGB}{210,182,245}
\definecolor{tfourBand}{RGB}{235,239,244}
\begin{table}[!t]
\centering
\small
\setlength{\tabcolsep}{3pt}
\renewcommand{\arraystretch}{1.21}
\begin{filltab}{\columnwidth}{12}{lrrrrr}
\toprule
\hdr & \multicolumn{4}{c}{\textbf{After SFT}} & \\
\cmidrule(lr){2-5}
\hdr \textbf{Before} & $\boldsymbol{E_1}$ & $\boldsymbol{E_2}$ & $\boldsymbol{E_3}$ & $\boldsymbol{E_4}$ & \textbf{Total} \\
\midrule
$E_1$ & 1,418 & \cellcolor{tfourPink}\textbf{8,511} & 80 & \cellcolor{tfourGreen}\textbf{4,461} & 14,470 \\
$E_2$ & 344 & 8,302 & 14 & \cellcolor{tfourGreen}2,963 & 11,623 \\
$E_3$ & 62 & \cellcolor{tfourLavender}\textbf{1,389} & 7 & \cellcolor{tfourGreen}\textbf{1,639} & 3,097 \\
$E_4$ & 87 & \cellcolor{tfourLavender}\textbf{2,806} & 17 & 8,400 & 11,310 \\
\midrule
\textbf{Total} & \textbf{1,911} & \textbf{21,008} & \textbf{118} & \textbf{17,463} & \textbf{40,500} \\
\bottomrule
\end{filltab}
\caption{\textbf{Paired acceptance--correctness transitions.}
States are $E_1=(0,0)$, $E_2=(1,0)$, $E_3=(0,1)$, and $E_4=(1,1)$,
where each pair is $(A,C)$. Green denotes transitions into accepted-correct
outcomes; pink marks previously incorrect outputs newly accepted as incorrect;
lavender marks correctness regressions into accepted-incorrect outcomes.
Rows are before SFT, columns after SFT.}
\label{tab:four}
\end{table}
\endgroup

\noindent\textbf{Net accuracy gains hide individual losses.}
The net gain combines 7,518 responses that become correct with 4,344 extractor-flagged regressions, or 4,344/14,407 (30.2\%) of the initially correct responses. Counted on joint success, regressions number 2,910: the metric determines how many flips an update appears to cause. Section~\ref{sec:reliability} separates these counts by decoding mode, because sampled responses also vary without an update.

\noindent\textbf{Accuracy among accepted responses falls because the population changes.}
Correctness among all accepted responses falls by $3.92\pp$ $[-7.77,-0.31]$, whereas on the 22,471 pairs accepted at both stages it changes by $+0.70\pp$ $[-1.57,3.07]$ (Table~\ref{tab:conditional}). Newly accepted responses are less often correct than those accepted from the start. GSM8K is an exception: its fixed-subset estimate also falls, with an interval that includes zero (Appendix~\ref{app:flows}).

\begingroup
\definecolor{tsixGreen}{RGB}{151,225,165}
\definecolor{tsixPink}{RGB}{250,154,182}
\definecolor{tsixYellow}{RGB}{255,218,112}
\definecolor{tsixBand}{RGB}{235,239,244}
\begin{table}[!t]
\centering
\small
\setlength{\tabcolsep}{3.2pt}
\renewcommand{\arraystretch}{1.20}
\begin{filltab}{\columnwidth}{12}{lrrrrr}
\toprule
\hdr & \multicolumn{2}{c}{\textbf{Each stage ($Q$)}} & \multicolumn{3}{c}{\textbf{Both stages ($B$)}} \\
\cmidrule(lr){2-3}\cmidrule(l){4-6}
\hdr \textbf{Benchmark} & Pre & Post & Pairs & Pre & Post \\
\midrule
GSM8K & 43.01 & \cellcolor{tsixPink}\textbf{32.31} & 5,146 & 44.87 & \cellcolor{tsixPink}\textbf{38.11} \\
LogiQA & 39.95 & \cellcolor{tsixYellow}38.26 & 7,200 & 39.96 & 40.25 \\
StrategyQA & 59.46 & \cellcolor{tsixGreen}\textbf{63.65} & 10,125 & 59.46 & \cellcolor{tsixGreen}\textbf{64.24} \\
\midrule
\textbf{Primary} & \textbf{49.32} & \cellcolor{tsixPink}\textbf{45.39} & \textbf{22,471} & \textbf{49.87} & \cellcolor{tsixGreen}\textbf{50.57} \\
\bottomrule
\end{filltab}
\caption{\textbf{Correctness among accepted responses (\%).}
$Q$ uses stage-specific accepted sets; $B$ uses pairs accepted
at both stages (\emph{Pairs}).
Green marks increases, pink large decreases, and yellow smaller
decreases. Colors do not indicate significance.}
\label{tab:conditional}
\end{table}
\endgroup

\begin{keyfindings}[pacaA]{RQ1 key findings: what SFT changes}
\item SFT mainly improves how models format their answers. Acceptance rises by 38.4 points, while answer accuracy rises by only 7.8 points.
\item Of the 16,000 responses that become acceptable after SFT, 9,900 (61.9\%) are still scored as incorrect. This means many newly accepted answers do not contain the correct answer.
\item Overall gains do not mean every item improves: 4,344 responses that were correct before SFT become incorrect after training.
\item Accuracy among accepted responses drops because more incorrect responses now meet the output requirements, not because the same responses become less accurate.
\end{keyfindings}

\subsection{RQ2: When Does the Metric Change the Conclusion?}
\label{sec:results_rq2}

\begin{figure}[t]
\centering
\includegraphics[width=\columnwidth]{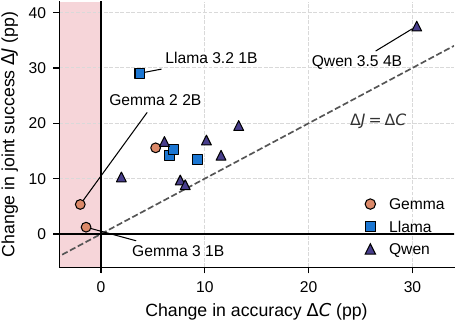}
\caption{\textbf{For every checkpoint, joint success gives a more favorable view of SFT than accuracy.}
Each point is one checkpoint's change after SFT, averaged over the three answer benchmarks and nine inference configurations (2,700 pairs).
All 15 points lie above the dashed line $\Delta J=\Delta C$.
In the shaded region accuracy falls: Gemma 2 2B and Gemma 3 1B gain joint success while losing accuracy.}
\label{fig:delta_c_vs_delta_j}
\end{figure}

\noindent\textbf{The choice of metric can reverse the verdict on SFT.}
On GSM8K, Gemma 2 2B gains $9.11\pp$ in joint success $[5.22,13.33]$ but loses $10.89\pp$ in accuracy $[-15.67,-6.22]$. Llama 3.2 1B shows the same pattern, with both intervals again excluding zero (Table~\ref{tab:opposite}). Averaged across the three benchmarks, every checkpoint shows a positive joint-success gain, but Gemma 2 2B and Gemma 3 1B show declines in accuracy (Figure~\ref{fig:delta_c_vs_delta_j}). All 15 checkpoints lie above the diagonal, meaning joint success gives a more favorable view of SFT in every case. However, the outcome also varies within a model family: Gemma 3 270M gains accuracy, while the two larger Gemma checkpoints do not. This means that the apparent success of SFT can depend as much on what we measure as on what the model actually learns.

\begin{figure*}[t]
\centering
{%
\begingroup
\pgfplotsset{
  colormap={pacaRdBu}{
    rgb255(0cm)=(103,0,31);
    rgb255(1cm)=(178,24,43);
    rgb255(2cm)=(214,96,77);
    rgb255(3cm)=(244,165,130);
    rgb255(4cm)=(253,219,199);
    rgb255(5cm)=(247,247,247);
    rgb255(6cm)=(209,229,240);
    rgb255(7cm)=(146,197,222);
    rgb255(8cm)=(67,147,195);
    rgb255(9cm)=(33,102,172);
    rgb255(10cm)=(5,48,97)
  },
  paca reference/.style={
    width=4.4cm,height=4.4cm,scale only axis,
    xmin=0.3,xmax=15.7,ymin=0.3,ymax=15.7,
    xtick={1,3,5,7,9,11,13,15},ytick={1,3,5,7,9,11,13,15},
    tick label style={font=\footnotesize},
    label style={font=\small},title style={font=\small},
    xlabel={Extracted-answer accuracy rank},ylabel={Joint success rank},
    grid=major,grid style={gray!17,line width=0.3pt},
    axis line style={black,line width=0.5pt},
    tick align=outside,tick pos=left,tick style={black!60},
    clip marker paths=true,
    colormap name=pacaRdBu,point meta min=-4,point meta max=4,
    colorbar,
    colorbar style={
      colormap name=pacaRdBu,
      at={(1.09,0.5)},anchor=west,
      width=0.36cm,height=6.4cm,
      ytick={-4,-3,-2,-1,0,1,2,3,4},
      yticklabel style={font=\scriptsize,
        /pgf/number format/fixed,/pgf/number format/precision=0,
        /pgf/number format/fixed zerofill},
      ylabel={Rank difference $(r_J-r_C)$},
      ylabel style={font=\small},
      tick style={draw=none},axis line style={black,line width=0.5pt}
    }
  }
}
\begin{tikzpicture}
\begin{groupplot}[
  group style={group size=2 by 1,horizontal sep=3.25cm,vertical sep=3.4cm},
  paca reference]
\nextgroupplot[title={Before SFT ($\rho=0.921$)}]
\addplot[gray,dashed,line width=0.8pt,forget plot] coordinates {(0.5,0.5) (15.5,15.5)};
\addplot[only marks,scatter,scatter src=explicit,
  mark=*,mark size=2.05mm,
  colormap name=pacaRdBu,point meta min=-4,point meta max=4,
  scatter/use mapped color={draw=black,fill=mapped color},
  mark options={line width=0.45pt}]
table[x=C,y=J,meta=delta,row sep=\\]{
C J delta\\
1 1 0\\
2 4 2\\
3 3 0\\
4 2 -2\\
5 5 0\\
6 7 1\\
7 8 1\\
8 6 -2\\
9 10 1\\
10 9 -1\\
11 15 4\\
12 13 1\\
13 12 -1\\
14 11 -3\\
15 14 -1\\
};
\node[font=\fontsize{7}{7}\selectfont,text=black,inner sep=0pt] at (axis cs:5,5) {1};
\node[font=\fontsize{7}{7}\selectfont,text=black,inner sep=0pt] at (axis cs:10,9) {2};
\node[font=\fontsize{7}{7}\selectfont,text=black,inner sep=0pt] at (axis cs:15,14) {3};
\node[font=\fontsize{7}{7}\selectfont,text=black,inner sep=0pt] at (axis cs:1,1) {4};
\node[font=\fontsize{7}{7}\selectfont,text=black,inner sep=0pt] at (axis cs:3,3) {5};
\node[font=\fontsize{7}{7}\selectfont,text=white,inner sep=0pt] at (axis cs:11,15) {6};
\node[font=\fontsize{7}{7}\selectfont,text=black,inner sep=0pt] at (axis cs:2,4) {7};
\node[font=\fontsize{7}{7}\selectfont,text=black,inner sep=0pt] at (axis cs:12,13) {8};
\node[font=\fontsize{7}{7}\selectfont,text=black,inner sep=0pt] at (axis cs:8,6) {9};
\node[font=\fontsize{7}{7}\selectfont,text=black,inner sep=0pt] at (axis cs:4,2) {10};
\node[font=\fontsize{7}{7}\selectfont,text=white,inner sep=0pt] at (axis cs:14,11) {11};
\node[font=\fontsize{7}{7}\selectfont,text=black,inner sep=0pt] at (axis cs:6,7) {12};
\node[font=\fontsize{7}{7}\selectfont,text=black,inner sep=0pt] at (axis cs:13,12) {13};
\node[font=\fontsize{7}{7}\selectfont,text=black,inner sep=0pt] at (axis cs:7,8) {14};
\node[font=\fontsize{7}{7}\selectfont,text=black,inner sep=0pt] at (axis cs:9,10) {15};
\nextgroupplot[title={After SFT ($\rho=1.000$)}]
\addplot[gray,dashed,line width=0.8pt,forget plot] coordinates {(0.5,0.5) (15.5,15.5)};
\addplot[only marks,scatter,scatter src=explicit,
  mark=*,mark size=2.05mm,
  colormap name=pacaRdBu,point meta min=-4,point meta max=4,
  scatter/use mapped color={draw=black,fill=mapped color},
  mark options={line width=0.45pt}]
table[x=C,y=J,meta=delta,row sep=\\]{
C J delta\\
1 1 0\\
2 2 0\\
3 3 0\\
4 4 0\\
5 5 0\\
6 6 0\\
7 7 0\\
8 8 0\\
9 9 0\\
10 10 0\\
11 11 0\\
12 12 0\\
13 13 0\\
14 14 0\\
15 15 0\\
};
\node[font=\fontsize{7}{7}\selectfont,text=black,inner sep=0pt] at (axis cs:8,8) {1};
\node[font=\fontsize{7}{7}\selectfont,text=black,inner sep=0pt] at (axis cs:14,14) {2};
\node[font=\fontsize{7}{7}\selectfont,text=black,inner sep=0pt] at (axis cs:15,15) {3};
\node[font=\fontsize{7}{7}\selectfont,text=black,inner sep=0pt] at (axis cs:2,2) {4};
\node[font=\fontsize{7}{7}\selectfont,text=black,inner sep=0pt] at (axis cs:4,4) {5};
\node[font=\fontsize{7}{7}\selectfont,text=black,inner sep=0pt] at (axis cs:11,11) {6};
\node[font=\fontsize{7}{7}\selectfont,text=black,inner sep=0pt] at (axis cs:5,5) {7};
\node[font=\fontsize{7}{7}\selectfont,text=black,inner sep=0pt] at (axis cs:13,13) {8};
\node[font=\fontsize{7}{7}\selectfont,text=black,inner sep=0pt] at (axis cs:7,7) {9};
\node[font=\fontsize{7}{7}\selectfont,text=black,inner sep=0pt] at (axis cs:3,3) {10};
\node[font=\fontsize{7}{7}\selectfont,text=black,inner sep=0pt] at (axis cs:12,12) {11};
\node[font=\fontsize{7}{7}\selectfont,text=black,inner sep=0pt] at (axis cs:9,9) {12};
\node[font=\fontsize{7}{7}\selectfont,text=black,inner sep=0pt] at (axis cs:10,10) {13};
\node[font=\fontsize{7}{7}\selectfont,text=black,inner sep=0pt] at (axis cs:6,6) {14};
\node[font=\fontsize{7}{7}\selectfont,text=black,inner sep=0pt] at (axis cs:1,1) {15};
\end{groupplot}
\end{tikzpicture}
\endgroup
}
\par\vspace{3pt}
{\fontsize{8}{10}\selectfont
\setlength{\tabcolsep}{0pt}
\begin{filltab}{\textwidth}{9}{lllll@{}}
\textbf{1} Gemma 2 2B & \textbf{4} Llama 3 8B & \textbf{7} Llama 3.2 3B & \textbf{10} Qwen 2.5 7B & \textbf{13} Qwen 3.5 0.8B \\
\textbf{2} Gemma 3 1B & \textbf{5} Llama 3.1 8B & \textbf{8} Qwen 2.5 0.5B & \textbf{11} Qwen 3 0.6B & \textbf{14} Qwen 3.5 2B \\
\textbf{3} Gemma 3 270M & \textbf{6} Llama 3.2 1B & \textbf{9} Qwen 2.5 1.5B & \textbf{12} Qwen 3 1.7B & \textbf{15} Qwen 3.5 4B \\
\end{filltab}}
\par\vspace{2pt}
\caption{\textbf{Before SFT the two metrics rank checkpoints differently; after SFT they agree.}
Each number marks one checkpoint at its accuracy ($C$) rank and its joint-success ($J$) rank,
averaged over nine configurations and the three answer benchmarks (MBPP excluded).
Rank 1 is best, and points on the diagonal have equal ranks.
Color shows $r_J-r_C$ (positive means a worse $J$ rank).
Titles give Spearman's $\rho$; pairwise reversals drop from 13 of 105 before SFT to none after.}
\label{fig:ranking_primary}
\end{figure*}
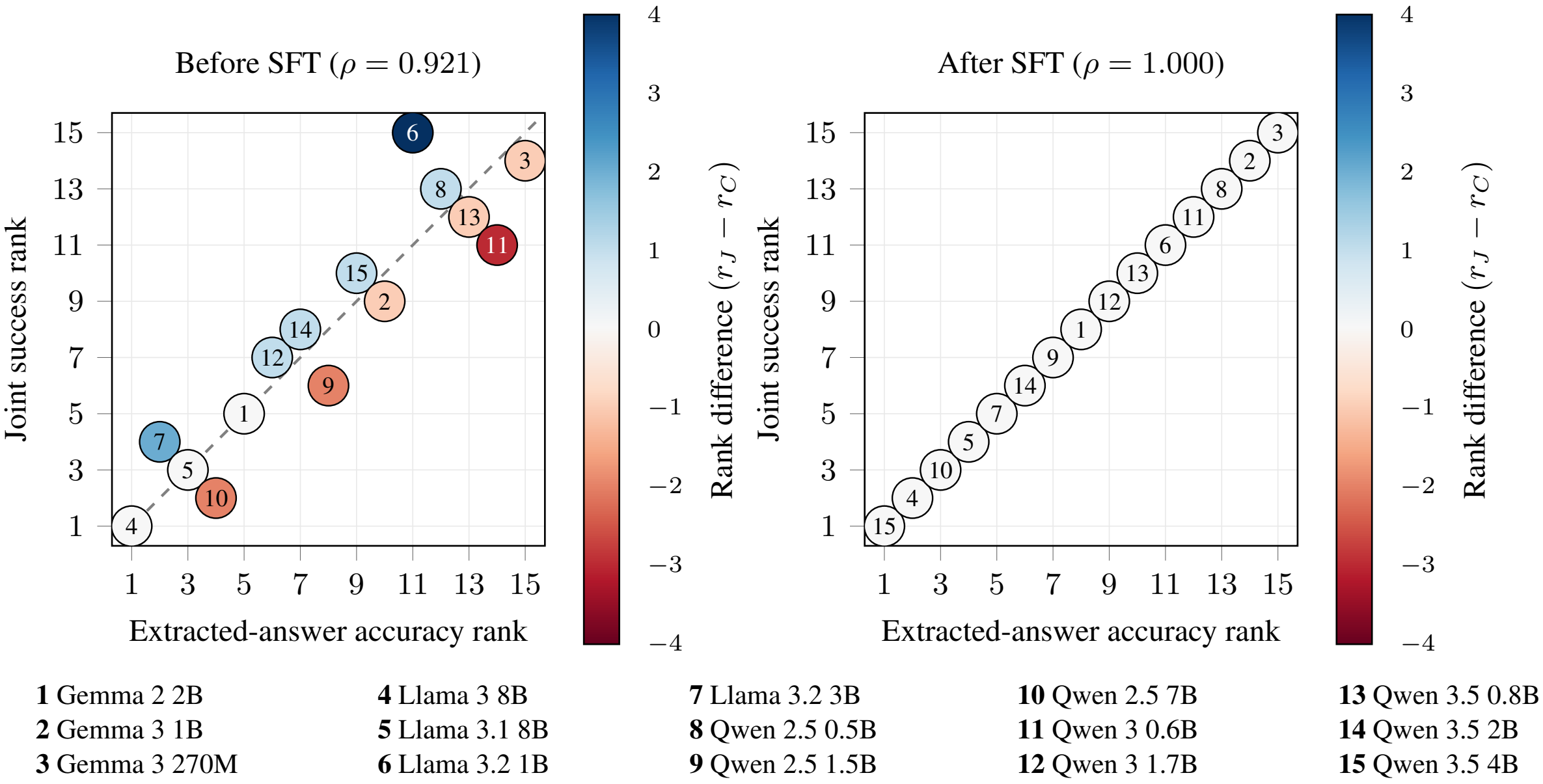

\noindent\textbf{The metric also affects which checkpoint looks best.}
Before SFT, joint success and accuracy reverse 13 of 105 pairwise checkpoint comparisons; afterward they reverse none (Figure~\ref{fig:ranking_primary}). Agreement in the aggregate does not carry over to each task. Before SFT, the two measures select different top checkpoints on StrategyQA. After SFT, joint success selects Llama 3 8B on GSM8K, while accuracy selects Qwen 3.5 4B. High acceptance after SFT is consistent with the closer agreement but does not guarantee it. This shows that the choice of metric can also change which model we consider the best.

\begin{keyfindings}[pacaOrange]{RQ2 key findings: when the metric matters}
\item The same responses can support opposite verdicts: for Gemma 2 2B on GSM8K, joint success rises by 9.1 points while accuracy falls by 10.9.
\item Joint success shows a larger gain from SFT than accuracy for all 15 checkpoints.
\item Before SFT, the metrics order 13 of 105 checkpoint pairs differently; after SFT, none, although the best checkpoint per task can still differ.
\end{keyfindings}

\subsection{RQ3: Controls and Robustness}
\label{sec:reliability}

Accepted errors are the more stable result; accuracy gains and sampled regressions need qualification. Table~\ref{tab:controls} shows three of the follow-up tests beside the original study.

\begin{table*}[!t]
\centering

\small
\setlength{\tabcolsep}{4pt}
\begin{filltab}{\textwidth}{14}{lrrlrrl}
\toprule
\hdr & \multicolumn{1}{c}{$\Delta A$} & \multicolumn{2}{c}{$\Delta C$ [95\% CI]} & \multicolumn{1}{c}{$\Delta J$} & \multicolumn{2}{c}{$\Delta V$ [95\% CI]} \\
\midrule
\rowcolor{pacaPanelA}\multicolumn{7}{l}{\textit{Original study: 15 checkpoints, three benchmarks, 300 questions}} \\
All primary pairs & $+$38.4 & $+$7.8 & [4.5, 12.0] & $+$15.2 & $+$23.2 & [17.4, 30.3] \\
\midrule
\rowcolor{pacaPanelB}\multicolumn{7}{l}{\textit{Supervision controls: five checkpoints, LogiQA and StrategyQA, 200 original questions}} \\
Marker + correct label (original) & $+$39.8 & $+$13.4 & [5.3, 21.7] & $+$21.7 & $+$18.0 & [6.5, 34.8] \\
Marker + permuted label & $+$39.9 & $-$0.9 & [$-$6.1, 4.4] & $+$7.4 & $+$32.5 & [19.8, 45.1] \\
Label, no marker & $-$60.1 & $+$12.8 & [3.8, 21.9] & $-$32.7 & $-$27.5 & [$-$40.0, $-$14.9] \\
Marker tokens only & $+$29.2 & $+$5.7 & [$-$2.9, 13.9] & $+$14.0 & $+$15.2 & [$-$4.7, 35.7] \\
\midrule
\rowcolor{pacaPanelC}\multicolumn{7}{l}{\textit{Generation limits: five checkpoints, GSM8K and LogiQA, 200 original questions}} \\
Original limits (160, 96 tokens) & $+$50.2 & $+$6.6 & [$-$3.9, 19.7] & $+$15.2 & $+$35.0 & [22.9, 53.5] \\
Longer limits (512, 384 tokens) & $+$34.4 & $-$7.0 & [$-$12.4, $-$1.6] & $+$2.6 & $+$31.8 & [20.4, 51.8] \\
\midrule
\rowcolor{pacaPanelD}\multicolumn{7}{l}{\textit{Fresh questions: five checkpoints, 200 new questions per benchmark}} \\
GSM8K & $+$50.9 & $+$1.5 & [$-$11.5, 18.7] & $+$13.0 & $+$37.9 & [23.5, 56.6] \\
LogiQA & $+$44.5 & $+$10.3 & [$-$0.4, 20.4] & $+$16.2 & $+$28.4 & [15.6, 48.1] \\
StrategyQA & $+$34.8 & $+$14.4 & [6.4, 23.3] & $+$24.7 & $+$10.0 & [$-$0.2, 23.1] \\
\bottomrule
\end{filltab}
% HOLD-X2: extraction-audit row.
\caption{\textbf{Controls and robustness tests beside the original study.}
Changes after SFT in acceptance ($A$), correctness ($C$), joint success ($J$), and accepted errors ($V$), in percentage points with 95\% checkpoint-bootstrap intervals. Each panel uses its own checkpoints, benchmarks, and questions; panels are shown side by side and are never pooled. Fresh-question results were planned per benchmark, so no combined row is given.}
\label{tab:controls}

\end{table*}

\noindent\textbf{Greedy regressions exceed the no-update baseline; sampled ones do not clearly do so.}
Of the 4,344 flagged regressions, 2,791 occur in 27,000 greedy pairs (10.3\%) and 1,553 in 13,500 sampled pairs (11.5\%). On the five checkpoints, rerunning an unchanged base model with greedy decoding flips 0 of 3,479 initially correct responses, whereas SFT flips 1,001 (28.8\%). The zero baseline reflects deterministic decoding and is measured only for these reruns. With sampling, an unchanged model flips 414 of 1,547 correct responses (26.8\%) under new seeds, close to the 449 (29.0\%) after SFT. Sampled regressions therefore mix update effects with run-to-run variation.

\noindent\textbf{Acceptance follows the marker, and accuracy follows the label, in this design.}
With the marker and permuted labels, acceptance rises as much as with correct labels, accuracy does not improve, and accepted errors rise more. With the label but no marker, the accuracy gain is similar to the original, while acceptance falls sharply. This association offers one account of the transitions in RQ1: learning the answer convention admits responses whether or not their content improves. It rests on two benchmarks, one training seed, and five checkpoints. Supervising the marker tokens alone gives a positive but imprecise acceptance estimate, with an interval that includes zero.

\noindent\textbf{The accuracy gain depends on the generation limit.}
With longer limits on GSM8K and LogiQA, $\Delta C$ changes sign, $\Delta J$ shrinks to an interval that includes zero, and $\Delta V$ is stable. $\Delta C$ moves from $+6.6\pp$ to $-7.0\pp$ $[-12.4,-1.6]$. The extra tokens help the base checkpoints most: pre-SFT accuracy rises from $30.0\%$ to $45.2\%$, while post-SFT accuracy changes from $36.5\%$ to $38.2\%$. The sign change comes from GSM8K, where accuracy falls by $21.7\pp$ at the longer limit; on LogiQA the gain remains positive ($+7.7\pp$). The pooled accuracy gain on these checkpoints thus depends on the short limit. The change in pooled $\Delta V$ between limits is $-3.2\pp$ $[-7.9,0.8]$; by benchmark, $\Delta V$ is unchanged on GSM8K and shrinks but stays positive on LogiQA. The Gemma 2 2B reversal on GSM8K persists at the longer limit (Appendix~\ref{app:budget}).

\noindent\textbf{Accepted errors also rise on fresh questions, least clearly on StrategyQA.}
The increase keeps its sign and its ordering across benchmarks. The GSM8K and LogiQA intervals exclude zero, whereas the StrategyQA interval touches it ($[-0.2,23.1]$), in line with its small original effect. Accuracy changes are less certain: only the StrategyQA interval excludes zero.

% HOLD-X2: short main-text audit summary (design in one sentence; agreement; human vs automatic accepted errors on the same sample; confirmation rate; agreement by acceptance).

\noindent\textbf{Other sensitivity checks.}
In the original data, mean accepted-error changes are positive in all nine configurations and in 303 of 405 cells, and no single checkpoint or benchmark drives the aggregate (Appendix~\ref{app:stats}). On LogiQA, the fallback search can read the article ``a'' as option A. This affects only unaccepted responses, so $V$ is unchanged; an exploratory rescoring raises the original accuracy gain slightly (Appendix~\ref{app:article_a}). On MBPP, prompts omit the function names that the tests call, so recorded passes cannot be read as functional correctness (Appendix~\ref{app:mbpp}).

\begin{keyfindings}[pacaC]{RQ3 key findings: what holds up}
\item The rise in accepted errors holds with longer generation limits and on 600 fresh questions, least clearly on StrategyQA.
\item The accuracy gain does not hold: on five checkpoints with longer limits, the pooled change moves from $+6.6$ to $-7.0$ points, driven by GSM8K.
\item Training on permuted labels still teaches the answer format but does not raise accuracy.
\item On the same five checkpoints, greedy regressions exceed what an unchanged model shows (28.8\% against 0\%); sampled regressions are close to it (29.0\% against 26.8\%).
\end{keyfindings}

\section{Discussion}
\label{sec:discussion}
A higher joint-success score after SFT does not necessarily mean better answers. It can also reflect improved output compliance, or both. This distinction matters when interpreting post-training gains. We recommend reporting acceptance, extracted-answer accuracy, joint success, and paired transitions, alongside the generation limit and a no-update baseline for sampled decoding.

PACA is useful when a response must satisfy two independent requirements: getting the content right and following the required format. A correct number without the answer marker, a correct answer in invalid JSON \citep{galeone2026correct,ray2026constrainttax}, or code that does not expose the tested function can all fail despite containing the right answer. When the constraint is itself the task, as in IFEval-style evaluations \citep{zhou2023ifeval}, acceptance and correctness coincide ($A=J$), and PACA reduces to an acceptance rate.

The rise in accepted errors is concentrated where models initially struggle with the output requirement (Table~\ref{tab:headroom_main}). In the lowest-acceptance cells, accepted errors rise by more than half of all responses. In the highest quartile, the direction reverses: acceptance has little room to grow, and accepted errors fall by $4.60\pp$ while accuracy rises. These quartiles are descriptive, since low-acceptance cells have more room to change.

\begin{table}[!t]
\centering

\small
\setlength{\tabcolsep}{4pt}
\begin{filltab}{\columnwidth}{10}{lrrrr}
\toprule
\hdr Quartile & $A_0$ (\%) & $\Delta A$ & $\Delta C$ & $\Delta V$ \\
\midrule
Q1 (lowest) & 7.76 & $+$85.19 & $+$15.15 & $+$53.86 \\
Q2 & 40.82 & $+$49.12 & $+$7.15 & $+$32.83 \\
Q3 & 78.64 & $+$18.63 & $+$4.34 & $+$10.30 \\
Q4 (highest) & 99.75 & $+$0.06 & $+$4.64 & $-$4.60 \\
\bottomrule
\end{filltab}
\caption{\textbf{Outcomes by initial acceptance.}
The 405 primary cells are grouped into quartiles of pre-SFT acceptance $A_0$. Changes are in percentage points. The grouping is descriptive; Table~\ref{tab:headroom} gives further stratifications.}
\label{tab:headroom_main}
\end{table}

Our findings show why aggregate post-training scores can be misleading: output compliance and answer quality can improve independently. PACA makes these changes visible without requiring a new benchmark or changing the evaluation task.

\section{Conclusion}
\label{sec:conclusion}
We introduce PACA to track benchmark outcomes through SFT using paired responses. In our audit, most joint-success gains come from acceptance, many newly accepted responses are incorrect, and net scores hide regressions. The rise in accepted errors survives longer generation limits, while the pooled accuracy gain on retested checkpoints does not. A single post-training score cannot ensure improvement; reporting acceptance, correctness, and their transitions shows which changes occurred.

% ================= Limitations, Ethics, AI Use (page 9) =================
\clearpage
\section*{Limitations}
\noindent\textbf{Training and replication.}
Each adapter uses one training seed and one data partition, and we ran no seed replicate, so our intervals do not cover variation across training runs. The follow-up tests use five checkpoints, chosen to include the GSM8K reversal cases, and their checkpoint-bootstrap intervals are coarse. The supervision controls cover two benchmarks, and permuted labels still equal the reference for part of the training set.

\noindent\textbf{Scope.}
All benchmarks are in English, no checkpoint exceeds 8B parameters, and we do not assess benchmark contamination. The 40,500 pairs reuse 300 questions and are not independent samples.
The evidence covers checkpoints from 270M to 8B, a range that permitted one adapter per checkpoint and benchmark under nine matched configurations. Within it, pre-SFT acceptance shows no clear association with parameter count: Spearman's $\rho$ is $0.377$ $[-0.149,0.739]$ on GSM8K, $0.342$ $[-0.159,0.713]$ on LogiQA, and $-0.029$ $[-0.703,0.512]$ on StrategyQA. Size, architecture, and prior training also vary together. We therefore make no prediction for models above 8B, for other languages, or for free-form tasks.

\noindent\textbf{Generation limits.}
The original limits are short, and many pre-SFT responses reach them. On the five checkpoints retested on GSM8K and LogiQA, longer limits turn the pooled accuracy gain into a loss, driven by GSM8K, and reduce the joint-success gain. StrategyQA was not retested. The 15-checkpoint accuracy and joint-success gains should be read as conditional on the original limits.

\noindent\textbf{Correctness measurement.}
$C$ measures agreement with benchmark references under our extractor. Numerical extraction may mishandle fractions, units, or intermediate values, and categorical extraction may select incidental labels.
% HOLD-X2: validation sample size; annotators' relation to the authors; adjudicator; blinding-guess check not run.

\noindent\textbf{Availability.}
The artifact contains paired outcome records for the original study but no raw completions, adapter weights, or follow-up records. MBPP results use stored executions from prompts without callable specifications.

\section*{Ethical Considerations}
Benchmark acceptance and extracted-answer correctness do not establish reliability for consequential applications, and evaluator uncertainty should accompany reported scores. The study uses public benchmarks and model-generated responses and collects no personal information.
% HOLD-X2: statement on who annotated the model outputs.
Released artifacts must respect dataset and model licenses and exclude identifying paths or records. Generated Python programs are untrusted, and execution restrictions do not guarantee complete security isolation. GPU time for the follow-up experiments is reported in Appendix~\ref{app:repro}; the available records do not support a reliable estimate of total energy use.

\section*{AI Use Statement}
We used generative AI tools for coding assistance, language editing, manuscript organization, and LaTeX formatting. Writing assistance focused on improving the clarity and concision of author-provided content. The authors retain full responsibility for the correctness and originality of the manuscript, including its methods, analyses, results, citations, code, and research artifacts.

% ================= References =================
\bibliography{references}

% ================= Appendix =================
\appendix
% Float placement for appendix material
\renewcommand{\topfraction}{0.9}\renewcommand{\bottomfraction}{0.8}
\renewcommand{\textfraction}{0.07}\renewcommand{\floatpagefraction}{0.75}
\renewcommand{\dbltopfraction}{0.9}\renewcommand{\dblfloatpagefraction}{0.75}
\setcounter{topnumber}{4}\setcounter{dbltopnumber}{3}\setcounter{totalnumber}{6}

\twocolumn[{%
\begin{tcolorbox}[enhanced, colback=pacaHead!45!white, colframe=pacaA!80!black, boxrule=0.5pt, leftrule=2.5pt, arc=1.5pt,
  title={\textbf{Appendix contents}}, fonttitle=\small, coltitle=white, colbacktitle=pacaA!80!black, fontupper=\small]
\begin{minipage}[t]{0.49\textwidth}
\begin{tabular}[t]{@{}l@{\hspace{0.6em}}l@{\hspace{1.2em}}r@{}}
\ref{app:related} & \hyperref[app:related]{Extended Related Work} & \pageref{app:related} \\
\ref{app:protocol} & \hyperref[app:protocol]{Experimental Setup} & \pageref{app:protocol} \\
\ref{app:implementation} & \hyperref[app:implementation]{Training and Inference} & \pageref{app:implementation} \\
\ref{app:instruments} & \hyperref[app:instruments]{Evaluation Procedures} & \pageref{app:instruments} \\
\ref{app:stats} & \hyperref[app:stats]{Statistical Procedures} & \pageref{app:stats} \\
\ref{app:flows} & \hyperref[app:flows]{Paired Outcome Analysis} & \pageref{app:flows} \\
\ref{app:decisions} & \hyperref[app:decisions]{Ranking and Decision Sensitivity} & \pageref{app:decisions} \\
\ref{app:mbpp} & \hyperref[app:mbpp]{MBPP Execution Diagnostics} & \pageref{app:mbpp} \\
\ref{app:reruns} & \hyperref[app:reruns]{No-Update Reruns} & \pageref{app:reruns} \\
\ref{app:supervision} & \hyperref[app:supervision]{Supervision Controls} & \pageref{app:supervision} \\
\ref{app:budget} & \hyperref[app:budget]{Longer Generation Limits} & \pageref{app:budget} \\
\end{tabular}
\end{minipage}\hfill
\begin{minipage}[t]{0.49\textwidth}
\begin{tabular}[t]{@{}l@{\hspace{0.6em}}l@{\hspace{1.2em}}r@{}}
\ref{app:fresh} & \hyperref[app:fresh]{Fresh Questions} & \pageref{app:fresh} \\
\ref{app:robustness} & \hyperref[app:robustness]{Sensitivity Analyses} & \pageref{app:robustness} \\
\ref{app:repro} & \hyperref[app:repro]{Reproducibility and Compute} & \pageref{app:repro} \\
\ref{app:missing} & \hyperref[app:missing]{Outstanding Measurements} & \pageref{app:missing} \\
\ref{app:supplementary} & \hyperref[app:supplementary]{Additional Performance Analyses} & \pageref{app:supplementary} \\
\ref{app:oracle_configuration_selection} & \hyperref[app:oracle_configuration_selection]{Oracle Configuration Selection} & \pageref{app:oracle_configuration_selection} \\
\ref{app:mbpp_variation} & \hyperref[app:mbpp_variation]{MBPP Execution Outcomes and Variation} & \pageref{app:mbpp_variation} \\
\ref{app:full} & \hyperref[app:full]{Complete-Grid Results} & \pageref{app:full} \\
\ref{app:robustness_extra} & \hyperref[app:robustness_extra]{Generation Limits, Weighting and Headroom} & \pageref{app:robustness_extra} \\
\ref{app:churn} & \hyperref[app:churn]{Additional Paired-Outcome Tables} & \pageref{app:churn} \\
\end{tabular}
\end{minipage}
\end{tcolorbox}\vspace{0.6em}}]

% ---- Appendices A-O (former ACL appendix) ----
\section{Extended Related Work}
\label{app:related}

Format-sensitive evaluation already distinguishes adherence from task performance. \citet{long-etal-2025-llms} compare performance with and without format requirements; \citet{bunn-etal-2025-fine} examine format-oriented multiple-choice tuning; and \citet{erkan2026softprompttuningfairefficient} compare format-following, knowledge-related measures, and checkpoint rankings under soft-prompt and LoRA adaptation.

Related inference-time work studies format-aware decoding \citep{deng-etal-2026-decoupling}, mathematical correctness with JSON validity \citep{galeone2026correct}, and accuracy versus executable tool-call outcomes \citep{ray2026constrainttax}. EvalPlus addresses code-test coverage \citep{liu2023evalplus}; our MBPP diagnostic concerns the prior requirement that the tested callable interface be specified.

Work on model updates studies negative flips, predictions that an update turns from correct to incorrect. \citet{xie-etal-2021-regression} measure and reduce them in NLP classification and parsing updates, and \citet{echterhoff-etal-2024-muscle} propose a training strategy for more compatible updates of large language models. These studies track one correctness outcome per item; PACA tracks correctness jointly with acceptance, so the same update can show different flips under $C$ and $J$.

Table~\ref{tab:related} compares settings, pairing, replication, and correctness evidence. ``NE'' indicates that a property was not established from the consulted evidence, not that it is absent. The studies are not direct numerical baselines.

\begin{table*}[!tbp]
\centering
\footnotesize
\setlength{\tabcolsep}{3pt}
\renewcommand{\arraystretch}{1.02}
\begin{tabularx}{\textwidth}
{@{}>{\raggedright\arraybackslash}p{2.0cm}
>{\raggedright\arraybackslash}p{2.45cm}
>{\raggedright\arraybackslash}p{3.25cm}
>{\raggedright\arraybackslash}p{3.25cm}
Y@{}}
\toprule
\hdr Study
& Intervention or setting
& Paired design and replication
& Correctness and validation instrument
& Relation to PACA \\
\midrule
\citet{long-etal-2025-llms}
& Prompting and tuning with synthesized format data
& Performance compared with and without format constraints; complete pre/post state matrices, training-seed replication, output reuse, and unseen-contract transfer are NE
& Task metrics under adherence-constrained and unconstrained scoring; functional execution and human validation are NE
& Establishes the adherence--performance distinction; PACA adds matched post-SFT state transitions \\
\addlinespace[3pt]
\citet{bunn-etal-2025-fine}
& Auxiliary multiple-choice format tuning
& Checkpoint evaluation; complete state matrices, training-seed replication, output reuse, and unseen-contract transfer are NE
& Multiple-choice task performance; functional execution and human validation are NE
& Shows that answer-label production can affect checkpoint evaluation \\
\addlinespace[3pt]
\citet{erkan2026softprompttuningfairefficient}
& Soft-prompt and LoRA benchmark adaptation
& Base/post-adaptation ranking comparison; three seeds reported; complete state matrices, output reuse, and unseen-contract transfer are NE
& Format-following and knowledge-related measures, including task-dependent log-likelihood and LLM-judge assessment; executable-code testing is NE
& Provides the closest adaptation and ranking comparison; PACA focuses on item-paired outcome accounting \\
\addlinespace[3pt]
\citet{deng-etal-2026-decoupling}
& Format-aware decoding
& Inference-time intervention; post-SFT state transitions, SFT-seed replication, output reuse, and contract transfer are NE
& Mathematical reasoning, extraction, and judge-based task evaluation; functional and human validation are NE
& Separates solving from formatting during generation rather than auditing task-specific SFT \\
\addlinespace[3pt]
\citet{galeone2026correct}
& Structured-output prompting and iterative prompt optimization
& No task-specific SFT in the reported setting; post-SFT state transitions, output reuse, and contract transfer are NE
& Mathematical correctness and JSON validity; executable-code and human validation are NE
& Evaluates correctness and structural usability jointly \\
\addlinespace[3pt]
\citet{ray2026constrainttax}
& Prompted and constrained output interfaces
& Paired inference comparisons using recorded outputs; no SFT-seed analysis; post-SFT contract transfer is NE
& Answer accuracy and executable calendar tool-call outcomes; human validation is NE
& Demonstrates that structurally valid outputs can encode incorrect decisions \\
\addlinespace[3pt]
\citet{liu2023evalplus}
& Augmented code-test suites
& No PACA-style post-SFT state audit; training-seed and contract-transfer dimensions are NE
& Functional execution under stronger tests; human validation is NE
& Establishes test coverage as a separate threat after the callable interface is defined \\
\addlinespace[3pt]
\citet{xie-etal-2021-regression}
& Model updates in NLP tasks
& Item-level comparison of old and new models; acceptance states are NE
& Task correctness; an output-format requirement is NE
& Defines regressions between model versions; PACA conditions them on acceptance \\
\addlinespace[3pt]
\citet{echterhoff-etal-2024-muscle}
& Updates of large language models with a compatibility-oriented training strategy
& Item-level comparison of model versions; acceptance states are NE
& Task correctness; an output-format requirement is NE
& Reduces negative flips; PACA measures how the metric changes which flips are counted \\
\midrule
\textbf{PACA (this work)}
& Task-specific SFT, with supervision, generation-limit, and no-update controls
& Complete pre/post state matrices on 15 checkpoints; follow-up tests on five; one training seed; unseen-contract transfer not evaluated
% HOLD-X2: validation instrument.
& Extracted-answer agreement with benchmark references; stored MBPP assertions
& Connects paired transitions to accepted-population composition, checkpoint decisions, and interface diagnosis \\
\bottomrule
\end{tabularx}
\caption{\textbf{Consolidated comparison with closely related work.}
The studies differ in tasks, interventions, and correctness instruments and
are therefore not direct numerical baselines. ``NE'' means that a property was
not established from the consulted evidence, not that it is known to be
absent. PACA uses extracted-answer labels and recorded MBPP assertions.}
\label{tab:related}
\end{table*}

PACA contributes a matched post-SFT audit that links response transitions to accepted-population composition and evaluation-dependent checkpoint decisions. It is not a new adaptation method. Its evidence is limited to one training seed, the trained output convention, and automatic extraction.

\section{Experimental Setup}
\label{app:protocol}

The Paired Acceptance-Correctness Audit (PACA) compares matched responses before and after supervised fine-tuning (SFT). The primary analysis covers GSM8K, LogiQA, and StrategyQA. MBPP is reported separately because its prompts omit required callable specifications (Appendix~\ref{app:mbpp}). Rates are percentages; changes are percentage points (pp), computed before rounding.

\subsection{Checkpoints and Data Partitions}

We evaluate 15 checkpoints from the Gemma, Llama, and Qwen families, spanning approximately 270M--8B parameters. Each checkpoint is fine-tuned separately on four benchmarks, yielding 60 adapters. Table~\ref{tab:checkpoints} lists the loading repositories.

\begin{table}[!htb]
\centering

\footnotesize
\setlength{\tabcolsep}{4pt}
\resizebox{\columnwidth}{!}{%
\begin{tabular}{@{}ll@{}}
\toprule
\hdr Checkpoint & Repository (\texttt{unsloth/}\ldots) \\
\midrule
Gemma 2 2B & \path{gemma-2-2b-it-bnb-4bit} \\
Gemma 3 270M & \path{gemma-3-270m-it-bnb-4bit} \\
Gemma 3 1B & \path{gemma-3-1b-it-bnb-4bit} \\
\addlinespace[2pt]
Llama 3 8B & \path{llama-3-8b-Instruct-bnb-4bit} \\
Llama 3.1 8B & \path{Meta-Llama-3.1-8B-Instruct-bnb-4bit} \\
Llama 3.2 1B & \path{Llama-3.2-1B-Instruct-bnb-4bit} \\
Llama 3.2 3B & \path{Llama-3.2-3B-Instruct-bnb-4bit} \\
\addlinespace[2pt]
Qwen 2.5 0.5B & \path{Qwen2.5-0.5B-Instruct-bnb-4bit} \\
Qwen 2.5 1.5B & \path{Qwen2.5-1.5B-Instruct-bnb-4bit} \\
Qwen 2.5 7B & \path{Qwen2.5-7B-Instruct-bnb-4bit} \\
Qwen 3 0.6B & \path{Qwen3-0.6B-unsloth-bnb-4bit} \\
Qwen 3 1.7B & \path{Qwen3-1.7B-unsloth-bnb-4bit} \\
Qwen 3.5 0.8B & \path{Qwen3.5-0.8B} \\
Qwen 3.5 2B & \path{Qwen3.5-2B} \\
Qwen 3.5 4B & \path{Qwen3.5-4B} \\
\bottomrule
\end{tabular}}
\caption{\textbf{Checkpoints and their loading repositories.}
All repositories are in the \texttt{unsloth} namespace. Each checkpoint is evaluated before and after task-specific SFT on four benchmarks, giving 60 adapters. Identifiers name the loaded model assets, not a uniform execution backend; resolved revisions and hashes are kept in the experimental records.}
\label{tab:checkpoints}
\end{table}

Datasets are loaded from \nolinkurl{openai/gsm8k} (\texttt{main}), \nolinkurl{lucasmccabe/logiqa}, \nolinkurl{ChilleD/StrategyQA}, and \nolinkurl{google-research-datasets/mbpp} (\texttt{full}). We use their declared training and evaluation splits and record dataset revisions. The StrategyQA mirror's evaluation split is not assumed to match the original hidden test set.

Dataset-specific seeds derived from seed 42 select 300 training examples, five held-out demonstrations, and 100 evaluation questions per benchmark. Question identifiers are disjoint across these partitions and fixed across checkpoints. Few-shot settings use prefixes of the same demonstration pool.

\subsection{Evaluation Grid and Pairing}

Each checkpoint is evaluated under nine inference configurations, yielding 135 cells per benchmark. Each cell contains 100 matched pre/post responses, paired by question identifier and content hash. The complete grid comprises 540 cells and 54,000 pairs over 400 unique questions; the primary analysis comprises 405 cells and 40,500 pairs over 300 unique questions.

Questions recur across checkpoints and configurations, and configurations share task-specific adapters. Response pairs are therefore not independent evaluation samples, and configurations are not independent training replications. Appendix~\ref{app:stats} specifies the resampling units used for uncertainty estimates.

\section{Training and Inference}
\label{app:implementation}

\subsection{Objective and Optimization}

Task-specific SFT updates low-rank adaptation (LoRA) parameters while freezing the starting checkpoint \citep{hu2022lora,dettmers2023qlora}. For prompt $x$, assistant target $y$, frozen parameters $\theta_0$, and adapter parameters $\alpha$, the objective is
\begin{equation}
\mathcal{L}(\alpha)
=-\sum_{(x,y)\in\mathcal{D}}\sum_{j\in\mathcal{T}(x,y)}
\log p_{\theta_0,\alpha}(y_j\mid x,y_{<j}),
\label{eq:training_objective}
\end{equation}
where $\mathcal{T}(x,y)$ contains supervised assistant-token positions, excluding prompt and padding tokens.

LoRA uses rank 16, scaling factor 16, and dropout 0.05, targeting \texttt{q\_proj}, \texttt{k\_proj}, \texttt{v\_proj}, \texttt{o\_proj}, \texttt{gate\_proj}, \texttt{up\_proj}, and \texttt{down\_proj}. All runs use 8-bit AdamW with learning rate $10^{-4}$, three epochs, batch size one, and 16-step gradient accumulation. Additional settings are cosine scheduling, warmup ratio 0.03, zero weight decay, gradient clipping at 1.0, seed 42, and a maximum sequence length of 2,048 tokens.

All 60 training audits record 57 optimizer steps. Partial accumulation groups mean that this count multiplied by 16 does not recover the number of examples processed. The implementation retains the suffix of overlength inputs, but no recorded training example required truncation.

Each run records one NVIDIA Tesla T4 GPU. Four-bit model loading is used for adaptation; the Trainer's explicit fp16 and bf16 flags are disabled. Actual arithmetic precision depends on the loading implementation and is not assumed identical across checkpoints.

\subsection{Training Targets and Token Exposure}

All targets use the evaluated \texttt{Final Answer:} convention. GSM8K targets include a \texttt{Reasoning:} segment containing the reference rationale and a final numerical answer. LogiQA and StrategyQA targets contain categorical labels; MBPP targets contain reference Python code in a fenced block.

Table~\ref{tab:tokens} reports supervised-token exposure across tokenizers. Equal example counts and epochs do not imply equal token exposure. These targets supervise task content and output conventions together; Appendix~\ref{app:supervision} varies them separately.

\begin{table}[!htb]
\centering

\small
\setlength{\tabcolsep}{3pt}
\begin{filltab}{\columnwidth}{6}{lrr}
\toprule
\hdr Benchmark & Tokens/epoch & Tokens/example \\
\midrule
GSM8K & 31,400--38,889 & 104.7--129.6 \\
LogiQA & 1,500--1,800 & 5.0--6.0 \\
StrategyQA & 1,500--1,800 & 5.0--6.0 \\
MBPP & 19,610--25,583 & 65.4--85.3 \\
\bottomrule
\end{filltab}
\caption{\textbf{Supervised-token exposure across
benchmarks.} Values represent ranges across the
15 checkpoint tokenizers, including retained
assistant-template suffixes.
Each training epoch uses the same 300 examples
per benchmark. Equal numbers of training
examples and epochs do not imply equal
token exposure across tasks or checkpoints.}
\label{tab:tokens}
\end{table}

\subsection{Prompts and Decoding}

The nine configurations are Zero, CoT, FS0, FS1, FS3, FS5, SC1, SC3, and SC5. Zero requests only the final result; CoT and self-consistency request brief reasoning followed by the answer. Few-shot prompts use \texttt{Examples:} and \texttt{Now solve:} with zero, one, three, or five answer-only demonstrations. FS0 retains this scaffold without demonstrations and is therefore distinct from Zero.

Inference uses batch size eight and a 2,048-token input limit. Output limits are 160 tokens for GSM8K, 96 for LogiQA, 40 for StrategyQA, and 384 for MBPP. No evaluation input was truncated, and all selected completions were nonempty. Output-limit hits are inferred from token counts; native finish reasons were not retained.

Zero, CoT, and few-shot configurations use greedy decoding. SC1, SC3, and SC5 sample one, three, or five candidates \citep{wang2023selfconsistency}, using temperature 1.0, top-$p=0.95$, and top-$k=20$. Seeds match between pre- and post-SFT evaluations within each configuration. Seeds depend on configuration identity, so the three SC settings do not use nested candidate pools.

\subsection{Self-Consistency Selection}

For the answer benchmarks, candidates are grouped by extracted answer key. MBPP uses abstract-syntax-tree (AST) serialization for parseable code and normalized source text otherwise; these representations do not establish functional equivalence. The modal group wins, with ties resolved by the earliest supporting candidate. Within that group, the earliest accepted response is selected; if none is accepted, the earliest response is used.

Both acceptance ($A$) and correctness ($C$) are assigned to this same selected response. Only the selected MBPP program is executed. The rule is identical before and after SFT. SC results characterize the complete sampling, grouping, voting, and selection procedure, rather than conventional single-sample pass@1.

\section{Evaluation Procedures}
\label{app:instruments}

\subsection{Answer Extraction and Acceptance}

For GSM8K, LogiQA, and StrategyQA, acceptance requires a recognizable final-answer region with an extractable answer. The case-insensitive, multiline pattern is
\begin{flushleft}
\small\verb|^\s*Final\s+Answer\s*:\s*(.*?)\s*$|
\end{flushleft}
The final match is used. Whitespace can span line boundaries, so the region need not occupy one physical line.

GSM8K uses the last numeric match in the selected region:
\begin{flushleft}
\small\verb|-?\d+(?:,\d{3})*(?:\.\d+)?|
\end{flushleft}
Commas are removed and decimal values normalized, making \texttt{2} and \texttt{2.0} equivalent. Fractions, scientific notation, and units are not fully interpreted. StrategyQA requires one distinct standalone Yes/No label; LogiQA requires one distinct case-insensitive A--D label. Multiple distinct labels are not accepted.

If the final-answer region is absent or invalid, $A=0$ and the same benchmark-specific extractor is applied to the full completion. This fallback can recover a correct answer without acceptance, but may also recover an intermediate number, a fraction's denominator, or an incidental label such as the article ``a'' (Appendix~\ref{app:article_a}). Reference answers are used only for comparison, never for span selection. Unextractable responses receive $C=0$ and remain in the denominator; this convention does not establish semantic incorrectness.

\subsection{Code Extraction and Execution Labels}

For MBPP, code is extracted after the final \texttt{Final Answer:} boundary, or from the full completion if the boundary is absent. The last eligible complete fenced block is selected, optionally marked as Python; otherwise surrounding fences are removed where applicable. Acceptance requires the boundary and nonempty code, not syntactic validity.

Correctness is the stored assertion outcome for the selected program. No function renaming, import repair, reference substitution, or algorithm modification is applied. Code extraction, syntax parseability, and execution success are reported separately. Execution conditions and the missing-interface limitation are detailed in Appendix~\ref{app:mbpp}.

\subsection{Scoring Rules and Coverage}

All results use one parser and one response-selection rule. Table~\ref{tab:instruments} summarizes the rules and their known limitations.

\begin{table*}[!tbp]
\centering

\small
\setlength{\tabcolsep}{5pt}
\renewcommand{\arraystretch}{1.12}
\begin{tabularx}{\textwidth}{@{}>{\raggedright\arraybackslash}p{2.2cm}YY@{}}
\toprule
\hdr Component & Rule & Known limitation \\
\midrule
GSM8K & Last numeric match, with comma removal and decimal normalization & Fractions, exponents, and units are not fully interpreted \\
\addlinespace[3pt]
LogiQA & One distinct case-insensitive A--D token & Incidental tokens, including the article ``a'', may be read as options \\
\addlinespace[3pt]
StrategyQA & One distinct Yes/No token; otherwise unextractable & Responses naming both labels receive no credit \\
\addlinespace[3pt]
MBPP & Recorded assertion outcome of the selected program & Prompts omit the required callable signatures \\
\addlinespace[3pt]
Self-consistency & Earliest modal answer, preferring an accepted supporting response & Agreement between code representations does not establish functional equivalence \\
\bottomrule
\end{tabularx}
\caption{\textbf{Scoring rules by component.}
The same rules apply before and after SFT. For the answer benchmarks, each rule is applied to the \texttt{Final Answer:} region and, if that fails, to the full completion.}
\label{tab:instruments}
\end{table*}

Table~\ref{tab:extraction} reports extraction diagnostics. Failures decrease from 487 to 10 on GSM8K, 3,421 to three on LogiQA, and 863 to one on StrategyQA. MBPP also shows improved code extraction and syntax parseability. These changes measure recoverability under the implemented parser, not an equivalent increase in correctness.

\begin{table*}[!tbp]
\centering

\small
\setlength{\tabcolsep}{4pt}
\begin{filltab}{\textwidth}{14}{lrrrrrr}
\toprule
\hdr & \multicolumn{2}{c}{No answer extracted}
& \multicolumn{2}{c}{Nonempty code}
& \multicolumn{2}{c}{Syntax-parseable code} \\
\cmidrule(lr){2-3}
\cmidrule(lr){4-5}
\cmidrule(l){6-7}
\hdr Benchmark
& Pre & Post
& Pre & Post
& Pre & Post \\
\midrule
GSM8K
& 487 & 10
& -- & --
& -- & -- \\
LogiQA
& 3,421 & 3
& -- & --
& -- & -- \\
StrategyQA
& 863 & 1
& -- & --
& -- & -- \\
MBPP
& 84 & 5
& 13,416 & 13,495
& 11,659 & 12,937 \\
\bottomrule
\end{filltab}
\caption{\textbf{Answer-extraction and code
diagnostics before and after SFT.}
Each benchmark contains 13,500 selected
responses per evaluation stage.
For the answer benchmarks, no extraction
indicates that the implemented procedure
could not recover an answer.
For MBPP, it indicates empty extracted code.
Dashes denote inapplicable measurements.
All benchmarks have zero question-mapping
failures and zero empty selected completions.
Syntax parseability does not establish
functional correctness.}
\label{tab:extraction}
\end{table*}

\subsection{Correctness Interpretation}

Throughout this appendix, $C$ denotes extracted-answer agreement for the answer benchmarks and recorded assertion success for MBPP. Joint success is
\begin{equation}
J_{i,t}=A_{i,t}C_{i,t},
\label{eq:paca_recorded_success}
\end{equation}
where $t\in\{0,1\}$ indexes pre/post SFT. Results describe instrument-assigned outcomes, not semantic correctness or changes in underlying knowledge.
% HOLD-X2: human-validated labels C* and pointer to the audit appendix.

\section{Statistical Procedures}
\label{app:stats}

\subsection{Aggregation and Bootstrap Intervals}

The complete grid contains 100 pairs per cell, so equal pair, cell, and checkpoint weighting gives the same aggregate. The primary aggregate weights the three answer benchmarks equally. Unless stated otherwise, rate and robustness intervals use 10,000 percentile-bootstrap draws with NumPy seed 20260930. Each draw samples 15 checkpoint identities with replacement and retains their complete benchmark--configuration--item blocks, including pre/post pairing. Benchmarks and configurations remain fixed.

A crossed checkpoint--item sensitivity analysis also resamples 100 question identifiers within each benchmark, sharing question weights across checkpoints and configurations. Its 95\% interval for the primary accepted-but-incorrect increase is $[17.08,30.40]\pp$. Leave-one-checkpoint estimates range from $20.68$ to $24.21\pp$; leave-one-benchmark estimates range from $17.79$ to $31.80\pp$.

Conditional-correctness and checkpoint-selection analyses use 10,000 draws with seed 20261001. Conditional intervals resample checkpoint-level numerator and denominator counts and recompute ratios. Ranking, top-set, and per-checkpoint change intervals resample shared question identifiers within each primary benchmark, retaining all associated checkpoints and configurations.

These intervals characterize sensitivity to the observed checkpoints or questions. They do not measure training-seed variability. Related checkpoints are not independent draws from a defined model population, so checkpoint-bootstrap intervals are descriptive rather than population-wide guarantees.

\subsection{Paired Tests and Multiple Comparisons}

Within each cell, exact McNemar tests compare discordant pre/post binary outcomes \citep{mcnemar1947note}. Benjamini--Hochberg (BH) adjustment \citep{benjamini1995controlling} is applied across 540 cells separately for each outcome, with $q<0.05$. Table~\ref{tab:tests} reports detected increases and decreases. These counts concern local changes, not tests of differences between metric-change magnitudes.

BH adjustment does not remove dependence from shared questions and adapters. Benjamini--Yekutieli-adjusted values are retained in the records. Several supplementary figures use other procedures, identified in their captions: within-benchmark Holm adjustment, nominal correlation tests, or exploratory Nemenyi comparisons. Their annotations are not interchangeable with the complete-grid BH results.

Exploratory interval classifications label changes as increases or decreases when their marginal 95\% interval excludes zero; otherwise the direction is unresolved. These classifications are not multiplicity-adjusted, and unresolved does not imply equivalence. Neither local tests nor bootstrap intervals establish reproducibility across independently trained adapters \citep{dror2018significance}.

\section{Paired Outcome Analysis}
\label{app:flows}

\subsection{States and Accounting Identities}

PACA distinguishes four response states:
\begin{equation}
\begin{aligned}
E_1&=(A,C)=(0,0),& E_2&=(1,0),\\
E_3&=(A,C)=(0,1),& E_4&=(1,1).
\end{aligned}
\label{eq:paca_four_states}
\end{equation}
The three-state representation combines $E_1$ and $E_3$ as not accepted ($Z_1$); $Z_2=E_2$ is accepted but incorrect, and $Z_3=E_4$ is accepted and correct. Unlike the four-state representation, it does not require fallback correctness labels for unaccepted responses.

Let $\Delta A_i=A_{i,1}-A_{i,0}$ and $\Delta C_i=C_{i,1}-C_{i,0}$. Since $J=AC$,
\begin{equation}
\begin{aligned}
\Delta J_i={}&A_{i,0}\Delta C_i+C_{i,0}\Delta A_i\\
&+\Delta A_i\Delta C_i.
\end{aligned}
\label{eq:item_product}
\end{equation}
Averaging recovers the aggregate change. This is an accounting identity, not a causal decomposition of SFT. We also use $V=A-J$ for the accepted-but-incorrect indicator.

\subsection{Retention, Gains, and Regressions}

Table~\ref{tab:retention} reports the four binary transitions for $C$ and $J$. Across the primary evaluation, 7,518 responses gain correctness and 4,344 lose it. Correctness retention is 58.20\% on GSM8K, 68.80\% on LogiQA, and 75.65\% on StrategyQA. Aggregate gains thus coexist with substantial regressions. Figure~\ref{fig:iclr_churn} reports the corresponding joint-success transitions.

\begin{table*}[!tbp]
\centering

\small
\setlength{\tabcolsep}{3pt}
\begin{filltab}{\textwidth}{18}{llrrrrrrr}
\toprule
\hdr & & \multicolumn{4}{c}{Paired transitions}
& \multicolumn{2}{c}{Conditional rates (\%)}
& \\
\cmidrule(lr){3-6}
\cmidrule(lr){7-8}
\hdr Benchmark & Outcome
& $0\to0$ & $0\to1$ & $1\to0$ & $1\to1$
& Retention & $0\to1$ rate & $\Delta$ \\
\midrule
GSM8K & $J$
& 8,918 & 2,172 & 871 & 1,539
& 63.86 & 19.59 & +9.64 \\
GSM8K & $C$
& 8,277 & 1,881 & 1,397 & 1,945
& 58.20 & 18.52 & +3.59 \\
\addlinespace[3pt]
LogiQA & $J$
& 7,611 & 3,012 & 727 & 2,150
& 74.73 & 28.35 & +16.93 \\
LogiQA & $C$
& 7,185 & 2,623 & 1,152 & 2,540
& 68.80 & 26.74 & +10.90 \\
\addlinespace[3pt]
StrategyQA & $J$
& 3,598 & 3,879 & 1,312 & 4,711
& 78.22 & 51.88 & +19.01 \\
StrategyQA & $C$
& 3,113 & 3,014 & 1,795 & 5,578
& 75.65 & 49.19 & +9.03 \\
\addlinespace[3pt]
\textbf{Primary} & $J$
& 20,127 & 9,063 & 2,910 & 8,400
& 74.27 & 31.05 & +15.19 \\
\textbf{Primary} & $C$
& 18,575 & 7,518 & 4,344 & 10,063
& 69.85 & 28.81 & +7.84 \\
\addlinespace[3pt]
MBPP & $J$
& 12,875 & 386 & 155 & 84
& 35.15 & 2.91 & +1.71 \\
MBPP & $C$
& 12,736 & 314 & 273 & 177
& 39.33 & 2.41 & +0.30 \\
\bottomrule
\end{filltab}
\caption{\textbf{Paired outcome retention,
gains, and regressions.}
Each benchmark contains 13,500 matched
response pairs, while the primary aggregate
contains 40,500 pairs.
$J$ denotes joint success and $C$ denotes
extracted-answer correctness for the three
answer benchmarks.
For MBPP, $C$ represents the recorded
execution-test outcome.
Retention is calculated as
$n_{11}/(n_{10}+n_{11})$, while the
$0\to1$ transition rate is
$n_{01}/(n_{00}+n_{01})$.
Changes ($\Delta$) are reported in
percentage points.}
\label{tab:retention}
\end{table*}

\subsection{Three- and Four-State Transitions}

Tables~\ref{tab:benchmarkZ} and~\ref{tab:benchmarkE} report benchmark-level transition matrices. On GSM8K, 4,589 initially unaccepted responses become accepted but incorrect, versus 1,750 that become accepted and correct. The former includes 4,106 responses that remain incorrect and 483 that lose correctness while gaining acceptance.

Conversely, 383 GSM8K responses gain acceptance while retaining correctness ($E_3\to E_4$); the corresponding counts are 390 for LogiQA and 866 for StrategyQA. These transitions distinguish changes in evaluation credit from changes in extracted-answer correctness without assuming that either represents a formatting-only edit.

\begin{table*}[!tbp]
\centering
\small
\setlength{\tabcolsep}{3pt}
\begin{minipage}[t]{0.48\textwidth}
\centering
\textbf{GSM8K}\\[3pt]
\begin{filltab}{\linewidth}{10}{lrrrr}
\toprule
\hdr & \multicolumn{3}{c}{Post-SFT} & \\
\cmidrule(lr){2-4}
\hdr Pre-SFT & $Z_1$ & $Z_2$ & $Z_3$ & Total \\
\midrule
$Z_1$ & 1,558 & 4,589 & 1,750 & 7,897 \\
$Z_2$ & 356 & 2,415 & 422 & 3,193 \\
$Z_3$ & 101 & 770 & 1,539 & 2,410 \\
\midrule
Total & 2,015 & 7,774 & 3,711 & 13,500 \\
\bottomrule
\end{filltab}
\end{minipage}
\hfill
\begin{minipage}[t]{0.48\textwidth}
\centering
\textbf{LogiQA}\\[3pt]
\begin{filltab}{\linewidth}{10}{lrrrr}
\toprule
\hdr & \multicolumn{3}{c}{Post-SFT} & \\
\cmidrule(lr){2-4}
\hdr Pre-SFT & $Z_1$ & $Z_2$ & $Z_3$ & Total \\
\midrule
$Z_1$ & 8 & 4,027 & 2,264 & 6,299 \\
$Z_2$ & 1 & 3,575 & 748 & 4,324 \\
$Z_3$ & 0 & 727 & 2,150 & 2,877 \\
\midrule
Total & 9 & 8,329 & 5,162 & 13,500 \\
\bottomrule
\end{filltab}
\end{minipage}

\par\medskip

\begin{minipage}[t]{0.48\textwidth}
\centering

\textbf{StrategyQA}\\[3pt]
\begin{filltab}{\linewidth}{10}{lrrrr}
\toprule
\hdr & \multicolumn{3}{c}{Post-SFT} & \\
\cmidrule(lr){2-4}
\hdr Pre-SFT & $Z_1$ & $Z_2$ & $Z_3$ & Total \\
\midrule
$Z_1$ & 1 & 1,284 & 2,086 & 3,371 \\
$Z_2$ & 1 & 2,312 & 1,793 & 4,106 \\
$Z_3$ & 3 & 1,309 & 4,711 & 6,023 \\
\midrule
Total & 5 & 4,905 & 8,590 & 13,500 \\
\bottomrule
\end{filltab}
\end{minipage}
\hfill
\begin{minipage}[t]{0.48\textwidth}
\centering
\textbf{MBPP}\\[3pt]
\begin{filltab}{\linewidth}{10}{lrrrr}
\toprule
\hdr & \multicolumn{3}{c}{Post-SFT} & \\
\cmidrule(lr){2-4}
\hdr Pre-SFT & $Z_1$ & $Z_2$ & $Z_3$ & Total \\
\midrule
$Z_1$ & 487 & 6,427 & 241 & 7,155 \\
$Z_2$ & 109 & 5,852 & 145 & 6,106 \\
$Z_3$ & 1 & 154 & 84 & 239 \\
\midrule
Total & 597 & 12,433 & 470 & 13,500 \\
\bottomrule
\end{filltab}
\end{minipage}
\caption{\textbf{Three-category outcome
transitions by benchmark.}
Rows represent pre-SFT outcomes and columns
represent post-SFT outcomes.
$Z_1$ denotes not accepted,
$Z_2$ accepted but incorrect, and
$Z_3$ accepted and correct.
Each benchmark contains 13,500 matched
response pairs.
Unaccepted responses may still contain
correct extracted answers.
For MBPP, correctness is determined by
the recorded benchmark assertions.}
\label{tab:benchmarkZ}
\end{table*}

\subsection{Composition of the Accepted Population}

Primary accepted-response counts rise from 22,933 to 38,471: 16,000 responses enter the accepted population and 462 leave it. Among entrants, 6,100 are correct (38.13\%), compared with 49.32\% correctness in the initially accepted population.

Let $Q_t$ denote correctness among responses accepted at stage $t$, and $B_t$ correctness within the fixed subset accepted at both stages. Table~\ref{tab:conditionalCI} reports their changes. The changing population has $\Delta Q=-3.92\pp$ (95\% interval $[-7.77,-0.31]$). The 22,471 pairs accepted at both stages contain 2,963 correctness gains and 2,806 regressions, giving $\Delta B=+0.70\pp$ ($[-1.57,3.07]$).

Population composition therefore matters when interpreting conditional correctness. The fixed-subset estimate neither establishes equivalence nor estimates the effect of experimentally enforcing acceptance.

\begin{table*}[!tbp]
\centering

\small
\setlength{\tabcolsep}{3pt}
\begin{filltab}{\textwidth}{16}{lrrrrrrr}
\toprule
\hdr & \multicolumn{2}{c}{Accepted responses}
& \multicolumn{2}{c}{Changing population $Q$}
& \multicolumn{3}{c}{Fixed subset $B$} \\
\cmidrule(lr){2-3}
\cmidrule(lr){4-5}
\cmidrule(l){6-8}
\hdr Benchmark & Pre & Post
& $\Delta Q$ & 95\% CI
& Pairs & $\Delta B$ & 95\% CI \\
\midrule
GSM8K
& 5,603 & 11,485
& -10.70 & [-22.08,-0.47]
& 5,146 & -6.76 & [-15.13,0.51] \\
LogiQA
& 7,201 & 13,491
& -1.69 & [-4.28,0.92]
& 7,200 & +0.29 & [-2.79,3.34] \\
StrategyQA
& 10,129 & 13,495
& +4.19 & [1.92,6.59]
& 10,125 & +4.78 & [2.89,6.69] \\
\midrule
\textbf{Primary}
& 22,933 & 38,471
& -3.92 & [-7.77,-0.31]
& 22,471 & +0.70 & [-1.57,3.07] \\
\midrule
MBPP
& 6,345 & 12,903
& -0.12 & [-0.90,0.74]
& 6,235 & -0.14 & [-0.71,0.37] \\
\bottomrule
\end{filltab}
\caption{\textbf{Changes in correctness among
accepted responses.}
$Q$ measures extracted-answer correctness
within each stage's accepted population,
while $B$ uses the fixed subset of responses
accepted both before and after SFT.
Changes and 95\% bootstrap intervals are
expressed in percentage points.
Intervals are obtained by resampling
checkpoint-level numerator and denominator
counts and recomputing the corresponding
ratios. MBPP values use recorded
execution-test outcomes.}
\label{tab:conditionalCI}
\end{table*}

\subsection{Illustrative Response Pairs}

Table~\ref{tab:examples} shows four Zero-configuration pairs that do not reach their output limits. They illustrate transitions rather than estimate prevalence.

\begingroup
\definecolor{tfiveGreen}{RGB}{151,225,165}
\definecolor{tfivePink}{RGB}{250,154,182}
\definecolor{tfiveLavender}{RGB}{210,182,245}

\setlength{\fboxsep}{1.5pt}
\renewcommand{\arraystretch}{1.05}
\setlength{\tabcolsep}{4pt}

\newcommand{\tfiveIcon}[1]{\raisebox{-0.22\height}{#1}}
\newcommand{\tfiveAnswer}[2]{%
    \begingroup
    \setlength{\fboxsep}{0pt}%
    \colorbox{#1}{\texttt{#2}}%
    \endgroup
}

\begin{table*}[!t]
\centering

\small
\setlength{\tabcolsep}{5pt}
\renewcommand{\arraystretch}{1.18}
\begin{filltab}{\textwidth}{8}{llll}
\toprule
\hdr \textbf{Benchmark} & \textbf{Model}
& \textbf{Response: Pre $\rightarrow$ Post}
& \textbf{Transition} \\
\midrule
StrategyQA
& \tfiveIcon{\includegraphics[width=1.55ex,height=1.55ex,keepaspectratio]{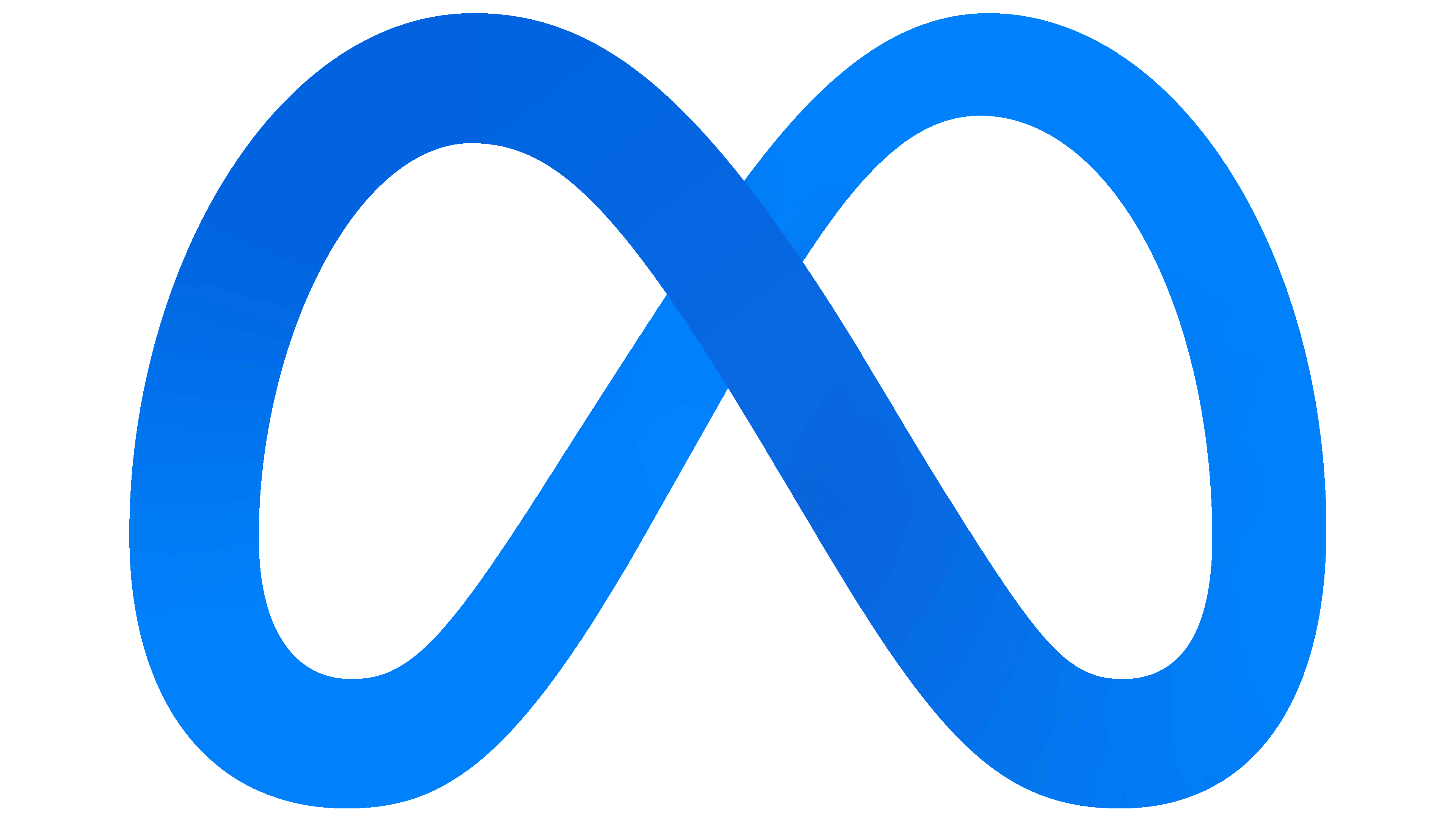}} Llama 3.2 1B
& \texttt{No} $\rightarrow$
\tfiveAnswer{tfiveGreen}{Final Answer: No}
& $E_3\to E_4$: Credit recovered \\
\addlinespace[3pt]
GSM8K
& \tfiveIcon{\includegraphics[width=1.55ex,height=1.55ex,keepaspectratio]{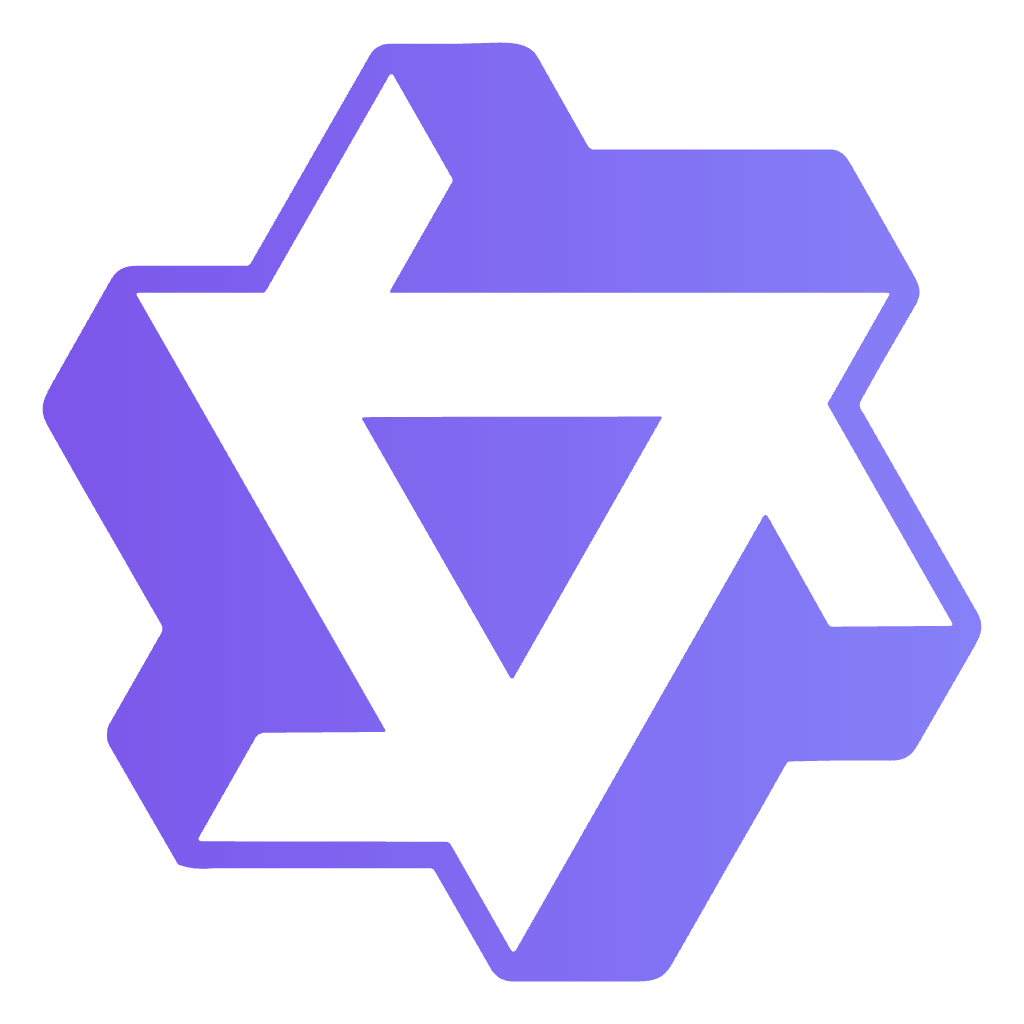}} Qwen 2.5 0.5B
& \texttt{15} $\rightarrow$
\tfiveAnswer{tfivePink}{Final Answer: 9}
& $E_1\to E_2$: Incorrect, accepted \\
\addlinespace[3pt]
LogiQA
& \tfiveIcon{\includegraphics[width=1.55ex,height=1.55ex,keepaspectratio]{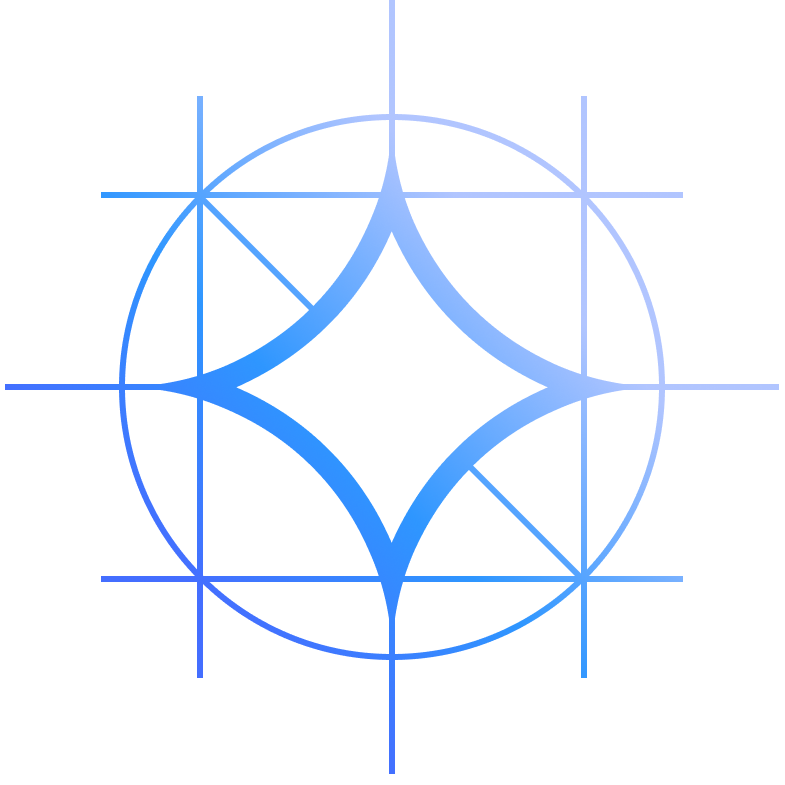}} Gemma 3 1B
& \texttt{Final Answer: A} $\rightarrow$
\tfiveAnswer{tfiveGreen}{Final Answer: D}
& $E_2\to E_4$: Correctness gained \\
\addlinespace[3pt]
LogiQA
& \tfiveIcon{\includegraphics[width=1.55ex,height=1.55ex,keepaspectratio]{figures/Gemma_icon.png}} Gemma 3 1B
& \texttt{Final Answer: A} $\rightarrow$
\tfiveAnswer{tfiveLavender}{Final Answer: D}
& $E_4\to E_2$: Correctness lost \\
\bottomrule
\end{filltab}
\caption{\textbf{Selected direct-answer transitions.}
Responses show Pre $\rightarrow$ Post SFT.
Green: accepted-correct; pink: accepted-incorrect;
lavender: correctness regression.
Examples are illustrative; LogiQA rows use different questions.}
\label{tab:examples}
\end{table*}
\endgroup

\begin{itemize}
\item \textbf{Credit gained with correctness retained.} On StrategyQA, Llama 3.2 1B changes \texttt{No} to \texttt{Final Answer: No}, matching the reference at both stages ($E_3\to E_4$; item suffix \texttt{70af1f1b}).
\item \textbf{Acceptance gained with both answers incorrect.} On GSM8K, Qwen 2.5 0.5B changes \texttt{15} to \texttt{Final Answer: 9} ($E_1\to E_2$; \texttt{6e9d9036}). Content also changes, so this is not a formatting-only edit.
\item \textbf{The same label change with opposite outcomes.} On two LogiQA items, Gemma 3 1B changes \texttt{Final Answer: A} to \texttt{Final Answer: D}. One gains correctness and the other loses it because their references differ (\texttt{579838ed} and \texttt{b52ff984}).
\end{itemize}

\section{Ranking and Decision Sensitivity}
\label{app:decisions}

\subsection{Ranking Definitions}

We rank checkpoints by their mean score across nine configurations, separately by benchmark, and by their equally weighted three-benchmark primary mean. Comparing $J$ with $C$ changes whether acceptance is required for credit; both retain the same correctness instrument.

Among the 105 unordered checkpoint pairs, a reversal requires strictly opposite orderings under $J$ and $C$. Pairs tied under exactly one measure are counted separately. Agreement is summarized using Spearman correlation with average ranks and Kendall's $\tau_b$. Pairwise differences are rounded to ten decimal places before sign comparisons. Top sets use an absolute tolerance of $10^{-9}$ pp, without name-based tie-breaking.

\subsection{Ranking Stability}

Figure~\ref{fig:ranking_primary} compares checkpoint ranks under the two measures.

Table~\ref{tab:rankfull} reports shared-item bootstrap intervals and the frequency with which $J$ and $C$ select disjoint top sets. Before SFT, the primary aggregate has 13 reversals (95\% interval $[10,16]$; $\tau_b=0.752$); afterward, it has none ($[0,2]$). StrategyQA has the largest pre-SFT disagreement: 24 reversals and disjoint top sets in 91.77\% of draws.

The observed primary top checkpoint agrees under both measures at both stages, but top sets are disjoint in 21.53\% of pre-SFT draws and 0.18\% afterward. These are resampling frequencies, not probabilities that a particular model-selection decision is wrong. Post-SFT GSM8K retains two observed reversals and 15.31\% disjoint top sets; LogiQA has neither in the reported draws.

\begin{table*}[!tbp]
\centering

\small
\setlength{\tabcolsep}{3pt}
\begin{filltab}{\textwidth}{16}{llrrrrrr}
\toprule
\hdr & & &
\multicolumn{2}{c}{Reversed pairs}
& & & \\
\cmidrule(lr){4-5}
\hdr Benchmark & Stage & $\tau_b$
& Count & 95\% CI
& Concordant & Ties$^*$
& Disjoint tops (\%) \\
\midrule
GSM8K & Pre
& 0.766 & 12 & [10,16] & 92 & 1 & 5.01 \\
& Post
& 0.962 & 2 & [0,3] & 103 & 0 & 15.31 \\
\addlinespace[3pt]
LogiQA & Pre
& 0.848 & 8 & [3,15] & 97 & 0 & 9.96 \\
& Post
& 1.000 & 0 & [0,0] & 105 & 0 & 0.00 \\
\addlinespace[3pt]
StrategyQA & Pre
& 0.543 & 24 & [15,33] & 81 & 0 & 91.77 \\
& Post
& 1.000 & 0 & [0,1] & 105 & 0 & 0.00 \\
\midrule
\textbf{Primary} & Pre
& 0.752 & 13 & [10,16] & 92 & 0 & 21.53 \\
& Post
& 1.000 & 0 & [0,2] & 105 & 0 & 0.18 \\
\bottomrule
\end{filltab}
\caption{\textbf{Checkpoint ranking stability
under joint success and extracted-answer
accuracy.}
Kendall's $\tau_b$ measures observed
ranking agreement between $J$ and $C$.
Reversal-count intervals are 95\%
bootstrap percentile intervals obtained
through shared-item resampling.
Ties$^*$ counts checkpoint pairs tied
under exactly one evaluation measure;
no observed pair is tied under both.
Disjoint tops denotes the percentage
of bootstrap samples in which $J$
and $C$ produce nonoverlapping sets
of highest-ranked checkpoints.
These percentages are conditional
resampling frequencies, not posterior
probabilities or significance tests.}
\label{tab:rankfull}
\end{table*}

\subsection{Assessments of Fine-Tuning}

Table~\ref{tab:interventions} compares checkpoint-level $\Delta J$ and $\Delta C$. Gemma 2 2B and Gemma 3 1B have opposite primary point-estimate directions, but neither has intervals excluding zero in opposite directions. Interval classifications differ for Gemma 2 2B and Qwen 3 1.7B: $J$ increases while the direction of $C$ remains unresolved.

Table~\ref{tab:opposite} lists the three benchmark--checkpoint cases with opposite point-estimate directions, all on GSM8K. Gemma 2 2B has $\Delta J=+9.11\pp$ and $\Delta C=-10.89\pp$; Llama 3.2 1B has $+16.22\pp$ and $-11.22\pp$, respectively. Both pairs of intervals exclude zero in opposite directions. Qwen 3 1.7B also has opposite estimates, but its $\Delta J$ interval includes zero.

No opposite point-estimate directions occur on LogiQA or StrategyQA, although interval classifications differ for one and four checkpoints, respectively. Ranking reversals, disjoint top sets, and change classifications are distinct forms of sensitivity and should be interpreted separately.

\begin{table*}[!tbp]
\centering

\small
\setlength{\tabcolsep}{3pt}
\begin{filltab}{\textwidth}{12}{llrrrr}
\toprule
\hdr & & \multicolumn{2}{c}{Joint success $J$}
& \multicolumn{2}{c}{Extracted-answer accuracy $C$} \\
\cmidrule(lr){3-4}
\cmidrule(l){5-6}
\hdr Benchmark & Checkpoint
& $\Delta J$ & 95\% CI
& $\Delta C$ & 95\% CI \\
\midrule
GSM8K & Gemma 2 2B
& +9.11 & [5.22,13.33]
& -10.89 & [-15.67,-6.22] \\
GSM8K & Llama 3.2 1B
& +16.22 & [12.11,20.56]
& -11.22 & [-16.22,-6.22] \\
GSM8K & Qwen 3 1.7B
& +4.11 & [-0.78,9.00]
& -9.00 & [-14.56,-3.56] \\
\bottomrule
\end{filltab}
\caption{\textbf{Benchmark--checkpoint combinations
with opposite observed pre/post changes.}
All three cases occur on GSM8K.
Changes and 95\% shared-item bootstrap
intervals are expressed in percentage
points. Joint success ($J$) and
extracted-answer accuracy ($C$)
are computed from the same matched
responses. These differences describe
evaluation-dependent assessments
rather than causal mechanisms of SFT.}
\label{tab:opposite}
\end{table*}

\section{MBPP Execution Diagnostics}
\label{app:mbpp}

\subsection{Tasks and Execution Conditions}

MBPP uses 100 manifest tasks with no mapping exclusions, yielding 13,500 matched pairs over 15 checkpoints and nine configurations. The manifest retains descriptions, reference programs, setup code, assertions, and content hashes.

The harness concatenates setup code, extracted code, and assertions, then invokes Python with \texttt{-I}. A zero return code is recorded as a pass. Setup and import failures remain in the denominator. Execution limits are five seconds of wall time and, where supported, POSIX limits of 1,024 MiB address space, ten seconds CPU time, 10 MiB file size, and 64 file descriptors. These limits do not constitute a complete security sandbox.

This analysis checks stored execution statuses against recorded correctness labels. It does not independently rerun programs or validate the reference harness.

\subsection{Missing Callable Specifications}

Table~\ref{tab:mbpperrors} reports recorded outcomes. Passes increase from 450 to 491: 314 failure-to-pass transitions minus 273 regressions, or $+0.30\pp$. Meanwhile, \texttt{NameError} increases from 10,248 to 11,615, despite fewer syntax, indentation, empty-code, and timeout failures.

The current-task prompt supplies the description without the required callable signature or an assertion naming the expected function. Few-shot examples do not necessarily specify that interface. A static comparison of undefined names in traces with reference-program AST definitions identifies 10,005 pre-SFT and 11,584 post-SFT missing-reference-name cases. In 9,714 and 11,297 cases, respectively, the name is absent from the current task description.

For task 263, a post-SFT Llama 3 8B Zero response defines \texttt{merge\_dictionaries}, but the first assertion calls \texttt{merge\_dict}. For task 508, generated code defines \texttt{check\_order}, whereas assertions call \texttt{same\_order}. These failures occur before the intended function is tested. They do not establish that renaming would produce correct programs; additional interface, import, setup, or algorithmic errors may remain.

Table~\ref{tab:mbppconfigs} and Table~\ref{tab:mbppmodels} report each configuration and checkpoint.

\subsection{Interpretation}

The results establish improved code extraction and parseability under the recorded interface, not independently validated functional gains. Corrected evaluation requires explicit callable signatures, matched pre/post generations, verified reference execution, and complete traces. Augmented suites such as MBPP+ \citep{liu2023evalplus} would additionally assess test coverage. Alternative extraction or retrospective aliasing may diagnose failures but cannot replace generation with a fully specified interface.

\section{No-Update Reruns}
\label{app:reruns}

\noindent\textbf{Design.}
To estimate how often correctness changes without a parameter update, we regenerated responses from the unchanged base and fine-tuned checkpoints of the five-checkpoint subset on all three benchmarks and nine configurations, with the original prompts, token limits, and batch size. One pass reused the original sampling seeds and served as a reproduction check. The other used independent seeds. The analysis compares each rerun with the original records on identical questions. Before analysis, every job had to reproduce at least 95\% of the stored greedy completions in the first greedy configuration of each stage and reload the stored adapter without missing or unexpected parameters.

\noindent\textbf{Results.}
Table~\ref{tab:reruns} reports the pooled rates. Greedy reruns are near-exact duplicates, so the greedy baseline of 0/3,479 (base) and 0/4,092 (fine-tuned) shows that decoding is reproducible, not that the models are insensitive to small perturbations such as prompt changes. Under sampling, the share of initially correct responses lost is similar with and without an update, although the share of pairs changing in either direction is higher after SFT (35.8\% against 19.6\% for the base checkpoint).

\begin{table*}[!tbp]
\centering

\small
\begin{filltab}{\textwidth}{8}{lrll}
\toprule
\hdr Comparison & $C$: $1\to0$ / initially correct & 95\% CI & Any change in $C$, \% of pairs [95\% CI] \\
\midrule
\multicolumn{4}{@{}l}{\textit{Greedy decoding (9,000 pairs)}} \\
Base, rerun & 0/3,479 (0.0\%) & [0.0, 0.0] & 0.0 [0.0, 0.0] \\
Fine-tuned, rerun & 0/4,092 (0.0\%) & [0.0, 0.0] & 0.0 [0.0, 0.0] \\
Base to fine-tuned & 1,001/3,479 (28.8\%) & [17.8, 40.8] & 29.1 [22.9, 33.9] \\
\midrule
\multicolumn{4}{@{}l}{\textit{Sampled decoding (4,500 pairs)}} \\
Base, new seeds & 414/1,547 (26.8\%) & [21.2, 31.8] & 19.6 [17.0, 22.5] \\
Fine-tuned, new seeds & 568/2,258 (25.2\%) & [15.2, 37.7] & 25.1 [18.7, 30.2] \\
Base to fine-tuned & 449/1,547 (29.0\%) & [15.7, 40.9] & 35.8 [27.3, 43.2] \\
\bottomrule
\end{filltab}
\caption{\textbf{Correctness changes with and without a parameter update.}
Five checkpoints, three benchmarks, original questions and generation limits. Intervals resample the five checkpoints. The two counts of \emph{initially correct} differ between base and fine-tuned rows because each uses its own first run.}
\label{tab:reruns}
\end{table*}

\noindent\textbf{Decoding split in the original study.}
Table~\ref{tab:greedysampled} divides the 4,344 flagged regressions of the 15-checkpoint study by decoding mode. The original records allow a second, single-draw estimate: SC1, SC3, and SC5 use independent candidate pools with the same prompt, so their first candidates are independent draws. Between two such draws from the same base checkpoint, $C$ changes in 1,901/9,000 pairs (21.1\%, $[18.5,23.5]$); between single draws before and after SFT, it changes in 1,522/4,500 (33.8\%, $[30.1,37.5]$). These estimates concern single draws, not the voted SC3 and SC5 outputs.

\begin{table}[!htb]
\centering

\small
\setlength{\tabcolsep}{3pt}
\begin{filltab}{\columnwidth}{10}{lrrrr}
\toprule
\hdr Decoding & Pairs & $C$: $1\to0$ & $C$: $0\to1$ & Loss (\%) \\
\midrule
Greedy & 27,000 & 2,791 (10.3\%) & 4,668 (17.3\%) & 28.8 \\
Sampled & 13,500 & 1,553 (11.5\%) & 2,850 (21.1\%) & 33.0 \\
\bottomrule
\end{filltab}
\caption{\textbf{Flagged regressions and gains by decoding mode.}
All 15 checkpoints. Percentages in parentheses are shares of all pairs in the row; \emph{Loss} is $C$: $1\to0$ as a share of the initially correct responses.}
\label{tab:greedysampled}
\end{table}

\section{Supervision Controls}
\label{app:supervision}

\noindent\textbf{Design.}
The original targets on LogiQA and StrategyQA have the form \texttt{Final Answer: <label>}, so SFT supervises the marker and the label together. We trained 40 further adapters (five checkpoints, two benchmarks, four conditions) with the original examples, example order, optimizer settings, and seed 42, and changed only the supervised content:
\begin{itemize}
\item \textbf{Marker + permuted label:} the original format, with the 300 training labels permuted across examples once.
\item \textbf{Label, no marker:} the target is the bare label.
\item \textbf{Marker tokens only:} the full target is shown, but only the marker tokens enter the loss.
\item \textbf{Label tokens only, marker shown:} the full target is shown, but only the label tokens enter the loss.
\end{itemize}
The end-of-turn suffix is supervised in every condition. Pre-SFT responses are those of the original study, and the original condition uses the original adapters. As a check on the training code, one retrained original adapter (Llama 3.2 1B, StrategyQA) matched the stored adapter exactly in all 224 tensors and reproduced all greedy completions.

\noindent\textbf{Masks and permutation.}
Table~\ref{tab:masks} lists supervised tokens per example. No token overlapped both the marker and the label for any tokenizer. Because the permutation preserves label frequencies, some permuted labels equal the reference: 65/300 (21.7\%) on LogiQA and 156/300 (52.0\%) on StrategyQA. The permuted condition is therefore uninformative about the individual example but not free of correct labels.

\begin{table}[!htb]
\centering

\small
\setlength{\tabcolsep}{3pt}
\begin{filltab}{\columnwidth}{12}{lrrrrr}
\toprule
\hdr Checkpoint & Original & \shortstack[r]{Perm.\\label} & \shortstack[r]{No\\marker} & \shortstack[r]{Marker\\tokens} & \shortstack[r]{Label\\tokens} \\
\midrule
Gemma 2 2B & 6 & 6 & 3 & 5 & 3 \\
Llama 3.2 1B & 5 & 5 & 2 & 4 & 2 \\
Llama 3.1 8B & 5 & 5 & 2 & 4 & 2 \\
Qwen 2.5 1.5B & 6 & 6 & 3 & 5 & 3 \\
Qwen 3.5 4B & 6 & 6 & 3 & 5 & 3 \\
\bottomrule
\end{filltab}
\caption{\textbf{Supervised tokens per training example.}
Counts are identical for all 300 examples on both benchmarks and include the end-of-turn suffix, which is supervised in every condition.}
\label{tab:masks}
\end{table}

\noindent\textbf{Results.}
Table~\ref{tab:supervision} gives all conditions by benchmark. Permuted labels reproduce the acceptance gain on both benchmarks with a larger accepted-error increase, and the accuracy interval includes zero on each. Without the marker, accuracy rises on both benchmarks by 95.8\% of the original pooled gain, and acceptance falls. Flagged regressions are 1,731/9,000 (19.2\%) with permuted labels, against 836/9,000 (9.3\%) with correct labels. Supervising only the marker or only the label tokens gives wide intervals, and the two benchmarks differ, so we draw no conclusion from these conditions. All comparisons are associations across five checkpoints and one seed.

\begin{table*}[!tbp]
\centering

\footnotesize
\setlength{\tabcolsep}{2.5pt}
\begin{filltab}{\textwidth}{16}{lrrlrrlr}
\toprule
\hdr Supervised target & $\Delta A$ & \multicolumn{2}{c}{$\Delta C$ [95\% CI]} & $\Delta J$ & \multicolumn{2}{c}{$\Delta V$ [95\% CI]} & $C$: $1\to0$ \\
\midrule
\multicolumn{8}{@{}l}{\textit{Both benchmarks}} \\
Marker + correct label (original) & $+$39.8 & $+$13.4 & [5.3, 21.7] & $+$21.7 & $+$18.0 & [6.5, 34.8] & 836 (9.3\%) \\
Marker + permuted label & $+$39.9 & $-$0.9 & [$-$6.1, 4.4] & $+$7.4 & $+$32.5 & [19.8, 45.1] & 1,731 (19.2\%) \\
Label, no marker & $-$60.1 & $+$12.8 & [3.8, 21.9] & $-$32.7 & $-$27.5 & [$-$40.0, $-$14.9] & 920 (10.2\%) \\
Marker tokens only & $+$29.2 & $+$5.7 & [$-$2.9, 13.9] & $+$14.0 & $+$15.2 & [$-$4.7, 35.7] & 988 (11.0\%) \\
Label tokens only, marker shown & $-$13.4 & $+$1.5 & [$-$6.8, 8.5] & $-$5.9 & $-$7.6 & [$-$21.8, 8.2] & 1,283 (14.3\%) \\
\midrule
\multicolumn{8}{@{}l}{\textit{LogiQA}} \\
Marker + correct label (original) & $+$45.7 & $+$10.5 & [0.2, 20.0] & $+$16.9 & $+$28.9 & [15.0, 49.5] & 399 (8.9\%) \\
Marker + permuted label & $+$45.9 & $-$5.9 & [$-$13.2, 4.6] & $+$0.4 & $+$45.4 & [29.0, 62.0] & 978 (21.7\%) \\
Label, no marker & $-$54.1 & $+$10.8 & [1.2, 20.1] & $-$24.0 & $-$30.2 & [$-$46.6, $-$13.7] & 410 (9.1\%) \\
Marker tokens only & $+$30.4 & $+$4.0 & [$-$14.0, 17.9] & $+$10.4 & $+$19.9 & [$-$12.1, 49.9] & 507 (11.3\%) \\
Label tokens only, marker shown & $-$13.6 & $-$1.6 & [$-$11.0, 9.3] & $-$7.9 & $-$5.7 & [$-$29.2, 22.0] & 594 (13.2\%) \\
\midrule
\multicolumn{8}{@{}l}{\textit{StrategyQA}} \\
Marker + correct label (original) & $+$33.8 & $+$16.3 & [6.6, 26.0] & $+$26.6 & $+$7.2 & [$-$3.1, 21.2] & 437 (9.7\%) \\
Marker + permuted label & $+$33.9 & $+$4.0 & [$-$1.2, 9.2] & $+$14.4 & $+$19.5 & [9.5, 29.6] & 753 (16.7\%) \\
Label, no marker & $-$66.1 & $+$14.9 & [4.6, 25.2] & $-$41.4 & $-$24.7 & [$-$34.6, $-$14.9] & 510 (11.3\%) \\
Marker tokens only & $+$28.1 & $+$7.3 & [2.8, 11.9] & $+$17.7 & $+$10.4 & [1.0, 20.4] & 481 (10.7\%) \\
Label tokens only, marker shown & $-$13.3 & $+$4.6 & [$-$10.9, 17.1] & $-$3.8 & $-$9.4 & [$-$16.4, $-$3.8] & 689 (15.3\%) \\
\bottomrule
\end{filltab}
\caption{\textbf{Supervision controls on five checkpoints.}
Changes in percentage points from the same base checkpoints. Each benchmark row covers 4,500 pairs. The last column gives flagged regressions and their share of all pairs. Intervals resample the five checkpoints.}
\label{tab:supervision}
\end{table*}

\section{Longer Generation Limits}
\label{app:budget}

\noindent\textbf{Design.}
Excluding responses that reach the token limit selects on an outcome of the pre-SFT model (Appendix~\ref{app:robustness}). A matched design avoids this: we regenerated both stages for the same questions on GSM8K and LogiQA with 512 and 384 tokens instead of 160 and 96, and changed nothing else. StrategyQA was not included. At its original limit of 40 tokens, 23.6\% of selected pre-SFT responses and no selected post-SFT response reach the limit, so its accuracy gain may also depend on the limit; we did not test this. A longer limit also changes the random stream, so sampled draws differ beyond the limit itself. The two limits are compared but never pooled.

\noindent\textbf{Results.}
Table~\ref{tab:budget} shows that the benchmarks behave differently. On GSM8K, base checkpoints gain most from completing their reasoning: pre-SFT accuracy rises from 29.6\% to 57.2\%, against 32.2\% to 35.5\% after SFT. The accuracy change after SFT is therefore $-21.7\pp$ $[-29.1,-17.2]$ at the longer limit, and flagged regressions double to 1,226/4,500 (27.2\%). The accepted-error increase does not move. On LogiQA, accuracy and joint-success gains shrink but remain positive, and the accepted-error increase falls from $+28.9$ to $+22.6\pp$ with an interval for the difference that excludes zero. The original limits thus favor fine-tuned checkpoints, which answer briefly.

\begin{table*}[!tbp]
\centering

\small
\begin{filltab}{\textwidth}{8}{llll}
\toprule
\hdr Outcome & Original limit & Longer limit & Longer minus original \\
\midrule
\multicolumn{4}{@{}l}{\textit{Both benchmarks (9,000 pairs)}} \\
$\Delta A$ & $+$50.2 [31.1, 73.0] & $+$34.4 [14.6, 64.8] & $-$15.8 [$-$30.7, $-$1.0] \\
$\Delta C$ & $+$6.6 [$-$3.9, 19.7] & $-$7.0 [$-$12.4, $-$1.6] & $-$13.5 [$-$23.1, $-$4.8] \\
$\Delta J$ & $+$15.2 [4.6, 26.9] & $+$2.6 [$-$8.1, 14.0] & $-$12.6 [$-$24.5, $-$1.8] \\
$\Delta V$ & $+$35.0 [22.9, 53.5] & $+$31.8 [20.4, 51.8] & $-$3.2 [$-$7.9, 0.8] \\
$C$: $1\to0$ & 1,013/9,000 (11.3\%) & 1,644/9,000 (18.3\%) & $+$7.0 [3.6, 10.5] \\
Limit hits (\%), pre $\rightarrow$ post & 55.4 $\rightarrow$ 6.5 & 7.4 $\rightarrow$ 0.6 & -- \\
\midrule
\multicolumn{4}{@{}l}{\textit{GSM8K (4,500 pairs)}} \\
$\Delta A$ & $+$54.6 [40.2, 72.7] & $+$35.0 [8.2, 66.7] & $-$19.7 [$-$40.2, 0.9] \\
$\Delta C$ & $+$2.6 [$-$12.0, 21.8] & $-$21.7 [$-$29.1, $-$17.2] & $-$24.3 [$-$39.2, $-$10.3] \\
$\Delta J$ & $+$13.6 [0.2, 27.4] & $-$6.0 [$-$22.2, 10.0] & $-$19.5 [$-$37.0, $-$3.1] \\
$\Delta V$ & $+$41.1 [27.5, 57.5] & $+$40.9 [26.4, 60.5] & $-$0.1 [$-$4.3, 4.6] \\
$C$: $1\to0$ & 614/4,500 (13.6\%) & 1,226/4,500 (27.2\%) & $+$13.6 [8.0, 19.2] \\
Limit hits (\%), pre $\rightarrow$ post & 53.2 $\rightarrow$ 12.9 & 2.5 $\rightarrow$ 1.2 & -- \\
\midrule
\multicolumn{4}{@{}l}{\textit{LogiQA (4,500 pairs)}} \\
$\Delta A$ & $+$45.7 [19.8, 74.0] & $+$33.8 [10.3, 66.5] & $-$12.0 [$-$22.5, $-$2.8] \\
$\Delta C$ & $+$10.5 [0.0, 20.0] & $+$7.7 [0.1, 14.8] & $-$2.8 [$-$8.5, 2.0] \\
$\Delta J$ & $+$16.9 [4.4, 29.0] & $+$11.1 [1.6, 20.8] & $-$5.7 [$-$11.9, $-$0.4] \\
$\Delta V$ & $+$28.9 [14.8, 48.4] & $+$22.6 [7.3, 44.8] & $-$6.2 [$-$12.4, $-$2.4] \\
$C$: $1\to0$ & 399/4,500 (8.9\%) & 418/4,500 (9.3\%) & $+$0.4 [$-$1.6, 2.4] \\
Limit hits (\%), pre $\rightarrow$ post & 57.6 $\rightarrow$ 0.1 & 12.2 $\rightarrow$ 0.0 & -- \\
\bottomrule
\end{filltab}
\caption{\textbf{Outcomes under original and longer generation limits.}
Five checkpoints on identical questions. Limits are 160 and 512 tokens (GSM8K) and 96 and 384 tokens (LogiQA). Changes are in percentage points with 95\% checkpoint-bootstrap intervals. Limit hits refer to the selected response.}
\label{tab:budget}
\end{table*}

\noindent\textbf{The Gemma 2 2B case.}
At the longer limit, Gemma 2 2B on GSM8K gains $11.67\pp$ in joint success $[7.22,16.44]$ and loses $17.78\pp$ in accuracy $[-23.33,-12.44]$ (question bootstrap). This per-checkpoint check is exploratory.

\section{Fresh Questions}
\label{app:fresh}

\noindent\textbf{Design.}
For each benchmark we drew 200 further questions at random from the evaluation split, after excluding every question used for training, demonstration, or evaluation. The fresh questions share no identifier, content hash, or exact question text with the original ones. The five checkpoints and their original adapters were evaluated without retraining, with the original prompts and token limits, giving 9,000 pairs per benchmark. Only per-benchmark results were planned. The checks cover exact duplicates, not paraphrases, and do not address pretraining contamination.

\noindent\textbf{Results.}
Table~\ref{tab:fresh} places the fresh questions beside the original ones for the same five checkpoints. Accepted errors rise on every benchmark in both sets, with the same ordering. The StrategyQA intervals include zero in both sets. Flagged regressions occur in 1,236/9,000 GSM8K pairs (13.7\%), 898/9,000 LogiQA pairs (10.0\%), and 873/9,000 StrategyQA pairs (9.7\%). In an exploratory check, Gemma 2 2B again shows opposite point estimates on GSM8K ($\Delta J=+9.22\pp$, $\Delta C=-9.78\pp$).

\begin{table*}[!tbp]
\centering

\small
\setlength{\tabcolsep}{4pt}
\begin{filltab}{\textwidth}{18}{llrrrlrrl}
\toprule
\hdr Benchmark & Questions & $n$ & $\Delta A$ & \multicolumn{2}{c}{$\Delta C$ [95\% CI]} & $\Delta J$ & \multicolumn{2}{c}{$\Delta V$ [95\% CI]} \\
\midrule
GSM8K & Original & 100 & $+$54.6 & $+$2.6 & [$-$12.0, 21.8] & $+$13.6 & $+$41.1 & [27.5, 57.5] \\
 & Fresh & 200 & $+$50.9 & $+$1.5 & [$-$11.5, 18.7] & $+$13.0 & $+$37.9 & [23.5, 56.6] \\
\midrule
LogiQA & Original & 100 & $+$45.7 & $+$10.5 & [0.0, 20.0] & $+$16.9 & $+$28.9 & [14.8, 48.4] \\
 & Fresh & 200 & $+$44.5 & $+$10.3 & [$-$0.4, 20.4] & $+$16.2 & $+$28.4 & [15.6, 48.1] \\
\midrule
StrategyQA & Original & 100 & $+$33.8 & $+$16.3 & [6.6, 26.0] & $+$26.6 & $+$7.2 & [$-$3.1, 21.2] \\
 & Fresh & 200 & $+$34.8 & $+$14.4 & [6.4, 23.3] & $+$24.7 & $+$10.0 & [$-$0.2, 23.1] \\
\bottomrule
\end{filltab}
\caption{\textbf{Original and fresh questions on the same five checkpoints.}
$n$ is the number of distinct questions; each is evaluated under five checkpoints and nine configurations. Changes are in percentage points with 95\% checkpoint-bootstrap intervals. The two question sets are never pooled. Intervals for the original questions can differ by up to $1.1\pp$ between tables because each analysis draws its own resamples.}
\label{tab:fresh}
\end{table*}

% HOLD-X2: new section "Human Extraction Audit" (label app:audit) goes here.

\section{Sensitivity Analyses}
\label{app:robustness}

\subsection{Generation-Budget Sensitivity}

Table~\ref{tab:robustness} reports changes in $A$, $J$, and $V=A-J$. The primary $\Delta V$ is $+23.17\pp$ (95\% interval $[17.37,30.32]$), versus $+20.26\pp$ for greedy configurations and $+29.01\pp$ for sampled configurations. These subsets differ in prompts, generation, and selection, so their difference is not an isolated sampling effect.

Excluding pairs with any candidate at its output limit at either stage removes 19,057 pairs, retaining 21,443 pairs in 387 cells. The resulting $\Delta V$ is $+14.47\pp$ ($[6.43,23.76]$). Filtering only selected-response limit hits retains 23,710 pairs in 398 cells and gives $+14.24\pp$ ($[6.67,23.11]$). Both restrictions preserve the direction but reduce the magnitude of the primary estimate.

\begin{table*}[!tbp]
\centering

\small
\setlength{\tabcolsep}{3pt}
\begin{filltab}{\textwidth}{14}{lrrrrrr}
\toprule
\hdr Analysis
& Pairs & Cells
& $\Delta A$
& $\Delta J$
& $\Delta V$
& 95\% CI for $\Delta V$ \\
\midrule
All primary pairs
& 40,500 & 405
& +38.37 & +15.19 & +23.17
& [17.37,30.32] \\
\addlinespace[3pt]
Greedy only
& 27,000 & 270
& +33.59 & +13.33 & +20.26
& [13.03,28.68] \\
Sampled only
& 13,500 & 135
& +47.93 & +18.92 & +29.01
& [23.86,34.62] \\
\addlinespace[3pt]
No candidate at ceiling
& 21,443 & 387
& +18.63 & +4.16 & +14.47
& [6.43,23.76] \\
Selected output below ceiling
& 23,710 & 398
& +19.07 & +4.83 & +14.24
& [6.67,23.11] \\
\bottomrule
\end{filltab}
\caption{\textbf{Sensitivity of primary evaluation
outcomes to inference settings and generation
limits.}
Changes and 95\% checkpoint-bootstrap
intervals are expressed in percentage points.
$\Delta V=\Delta A-\Delta J$ represents
the change in the accepted-but-incorrect
rate.
Generation-limit filters exclude matched
pairs with a qualifying limit hit at either
evaluation stage and omit cells containing
no remaining pairs.
Within each retained population, cell means
are averaged within checkpoints before
assigning equal weight to checkpoints.
Filtering changes both the evaluated
population and the corresponding weights.}
\label{tab:robustness}
\end{table*}

\begin{figure*}[!tp]
\centering
\includegraphics[width=\textwidth]{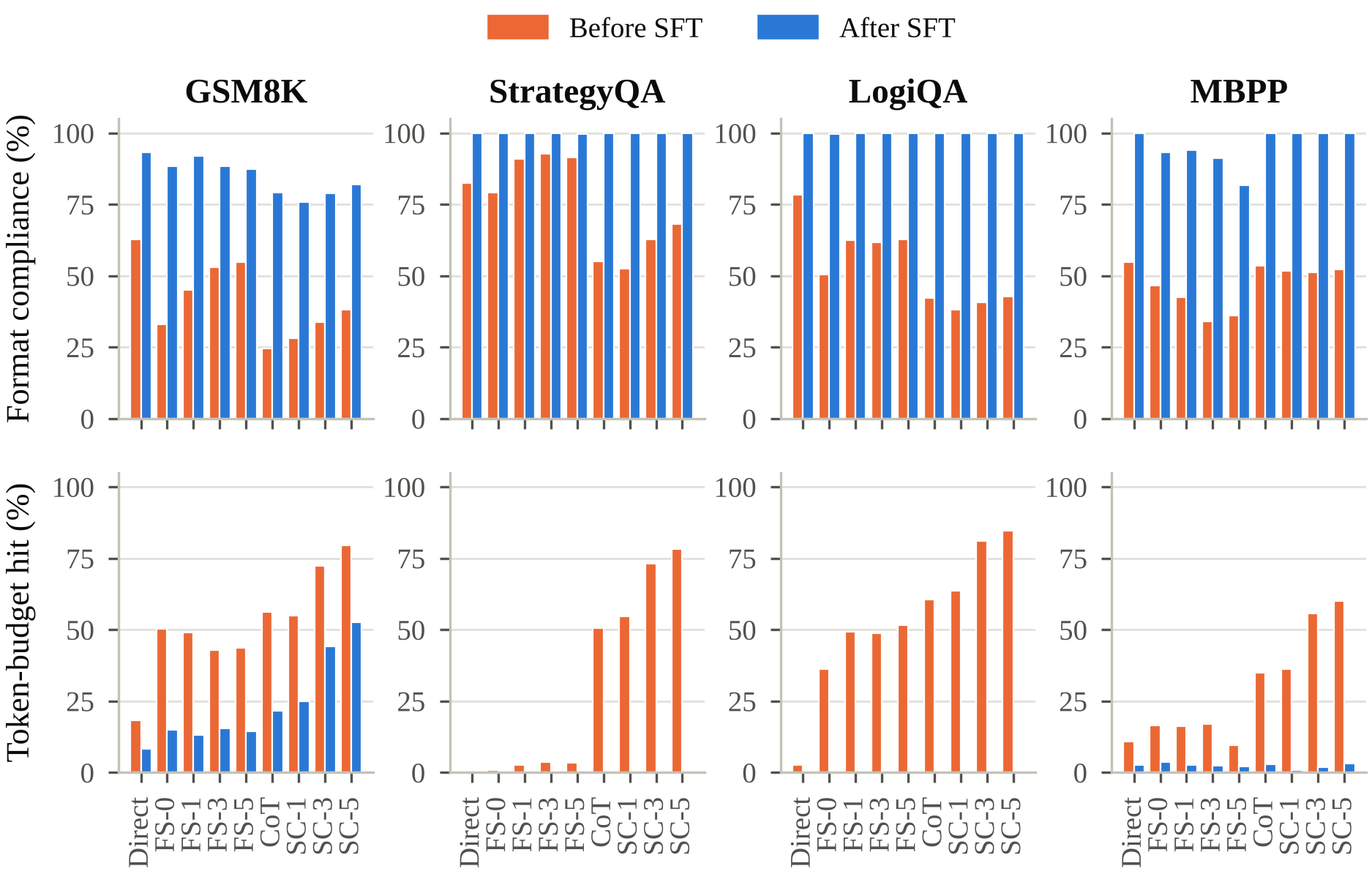}
\caption{\textbf{Evaluator acceptance and generation-budget
hits by inference configuration.}
Top panels report evaluator acceptance before and after
SFT; bottom panels report recorded generation-budget
hit rates. In the figure, ``format compliance''
denotes acceptance under the implemented evaluator.
A budget hit indicates reaching the configured token
limit and does not establish that an unrestricted
continuation would have been correct.}
\label{fig:iclr_format_ceiling}
\end{figure*}

Table~\ref{tab:lengths} and Figure~\ref{fig:iclr_format_ceiling} report limit-hit frequencies. Any-candidate hits decrease from 51.96\% to 23.30\% on GSM8K, 53.18\% to 0.05\% on LogiQA, and 29.76\% to zero on StrategyQA. Multiple-candidate settings provide more opportunities for a hit. Without native finish reasons, a limit hit does not establish incompleteness. Appendix~\ref{app:budget} reports matched runs with longer limits.

\subsection{Fallback-Extraction Sensitivity}

Consider alternative correctness labels $\widetilde C$ that agree with $C$ on accepted responses. Their mean satisfies
\begin{equation}
\overline{\widetilde C}_t=\bar J_t+\widetilde R_t,
\qquad 0\leq\widetilde R_t\leq1-\bar A_t,
\end{equation}
where $\widetilde R_t$ is correctness credit assigned to unaccepted responses. Since $V=A-J$,
\begin{equation}
\begin{aligned}
\Delta\bar V-(1-\bar A_1)
&\leq\Delta\bar A-\Delta\overline{\widetilde C}\\
&\leq\Delta\bar V+(1-\bar A_0).
\end{aligned}
\label{eq:bound}
\end{equation}
For the primary analysis, the lower bound is $18.16\pp$. The implemented extractor gives $\Delta\bar A-\Delta\bar C=30.53\pp$; assigning no correctness credit to unaccepted responses gives $\Delta\bar A-\Delta\bar J=23.17\pp$. Assigning credit to all unaccepted responses at both stages is one admissible assignment, not a general extremum.

Correct-but-unaccepted responses decline from 7.65\% to 0.29\%, explaining why $J$ improves more than $C$. Under fixed accepted-response labels, fallback assignments alone cannot eliminate the acceptance--correctness change gap. The bound does not validate accepted-response labels or the extractor itself.

\subsection{The Article ``a'' in the LogiQA Fallback}
\label{app:article_a}

The LogiQA rule accepts one distinct letter A--D without regard to case. When the fallback search is applied to an unaccepted completion that names no option, the English article ``a'' can be the only match and is read as option A. Among the 8,855 LogiQA responses scored correct in the original study, 383 (4.3\%) depend on this reading. All 383 are unaccepted, and 382 of them precede SFT.

As an exploratory sensitivity analysis, not planned in advance, we set these records to $C=0$ and left the extractor unchanged. Because each has $A=0$, $A$, $J$, $V$, and $Q$ are identical by construction, and the primary accepted-error increase stays at $+23.17\pp$. The primary accuracy gain moves from $+7.84$ to $+8.78\pp$ $[5.27,12.91]$, and the LogiQA gain from $+10.90$ to $+13.72\pp$ $[8.56,18.76]$. The rule thus understates the accuracy gain at the original limits. All other results in this paper use the unmodified scoring.
% HOLD-X2: human labels for the flagged records in the audit sample.

\section{Reproducibility and Compute}
\label{app:repro}

\subsection{Artifact}

The anonymous artifact at \url{https://anonymous.4open.science/r/paca-artifact-714A} contains the 40,500 paired outcome records of the primary analysis, identifier-only manifests, the configuration of each of the 45 runs, model revisions, and analysis code. It contains no raw completions, adapter weights, benchmark text, or records of the follow-up experiments. \texttt{make tables} regenerates the tables below from the paired records, and \texttt{make check} compares them with reference values: 82/82 counts and 99/99 rates match. Bootstrap interval endpoints differ from those printed here by at most $0.23\pp$, because the artifact draws its resamples independently.

The artifact numbers its tables independently of this paper. Its Tables 2, 3, 5, 12, 15, and 31 correspond to Tables~\ref{tab:main}, \ref{tab:four}, \ref{tab:conditional}, \ref{tab:retention}, \ref{tab:conditionalCI}, and \ref{tab:robustness} here. For Table~\ref{tab:robustness}, it covers all rows except the selected-output filter. It also recomputes the crossed checkpoint--question interval of Appendix~\ref{app:stats}.

\subsection{Records and Integrity Checks}

Records identify the checkpoint, adapter, benchmark, configuration, stage, and question, and store prompt hashes, candidates, extracted answers, voting keys, token counts, and sampling seeds. Pairing uses checkpoint, benchmark, configuration, and question identifier. Checks cover hashes, manifest membership, disjoint data partitions, matched prompts and seeds, candidate selection, $J=AC$, and transition totals. Extraction and execution failures remain in denominators. MBPP checks verify stored-label consistency rather than independent execution.

The core target-construction, prompting, extraction, selection, and training functions match across all runs. Gemma 2 nevertheless uses a separate Transformers/PEFT loading and stopping path, while the other checkpoints use Unsloth. These checks do not establish numerical equivalence across checkpoints, and cross-checkpoint comparisons are descriptive. Follow-up runs reuse each original run's own evaluation code, package versions, and model revisions.

\subsection{Compute}

All follow-up jobs ran on one NVIDIA Tesla T4 GPU each. Table~\ref{tab:compute} reports elapsed time.

\begin{table}[!htb]
\centering

\small
\begin{filltab}{\columnwidth}{6}{lrr}
\toprule
\hdr Experiment & Jobs & GPU hours \\
\midrule
No-update reruns & 24 & 39.3 \\
Supervision controls & 41 & 20.7 \\
Longer limits & 13 & 34.4 \\
Fresh questions & 27 & 40.5 \\
\midrule
Total & 105 & 134.9 \\
\bottomrule
\end{filltab}
\caption{\textbf{Compute for the follow-up experiments.}
Elapsed time of each job on one NVIDIA Tesla T4, including model loading and setup. The count includes six no-update jobs that stopped early and were rerun.}
\label{tab:compute}
\end{table}

\section{Outstanding Measurements}
\label{app:missing}

The following would support stronger claims and were not done: training-seed replication; a checkpoint above 8B; longer generation limits for the remaining checkpoints; fraction- and unit-aware rescoring of numerical answers; transfer to an unseen answer marker or a minimal JSON format; and MBPP generation with explicit callable signatures, verified reference execution, and augmented tests.
% HOLD-X2: blinding-guess check, if reported as outstanding.

\FloatBarrier
% ---- Appendices P-U (former supplementary document) ----
\section{Additional Performance Analyses}
\label{app:supplementary}

\subsection{Checkpoint, Family, and Configuration Summaries}

\begin{figure}[!htbp]
\centering
\includegraphics[width=\linewidth]{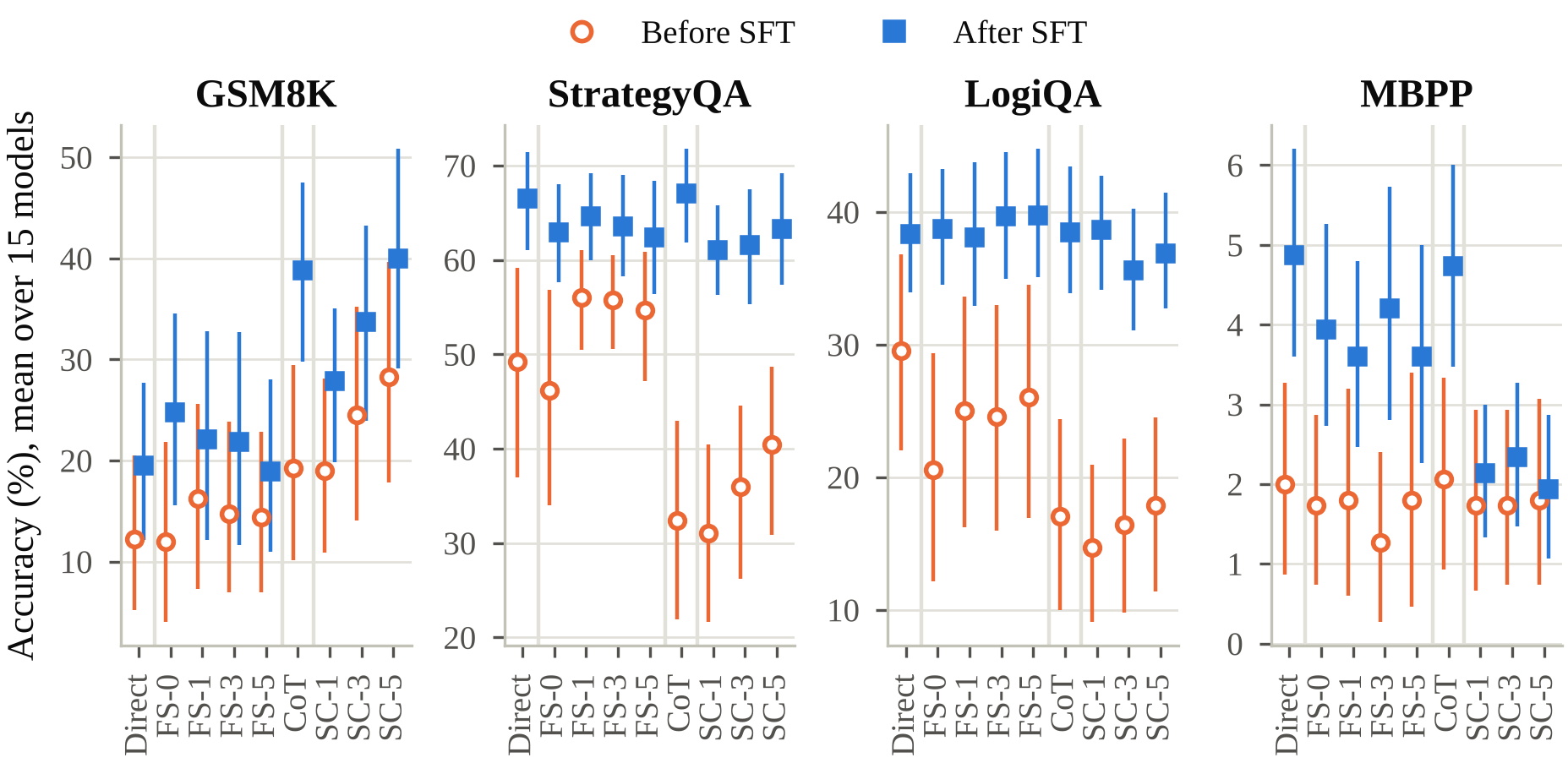}
\caption{\textbf{Joint success across inference configurations before and after SFT.}
Values are averaged over 15 checkpoints; error bars show 95\% bootstrap intervals from checkpoint resampling. In the figure, ``strict accuracy'' denotes joint success $J$. MBPP reports recorded execution-test outcomes and is interpreted separately.}
\label{fig:iclr_configs}
\end{figure}

\begin{figure*}[!tp]
\centering
\includegraphics[width=\textwidth]{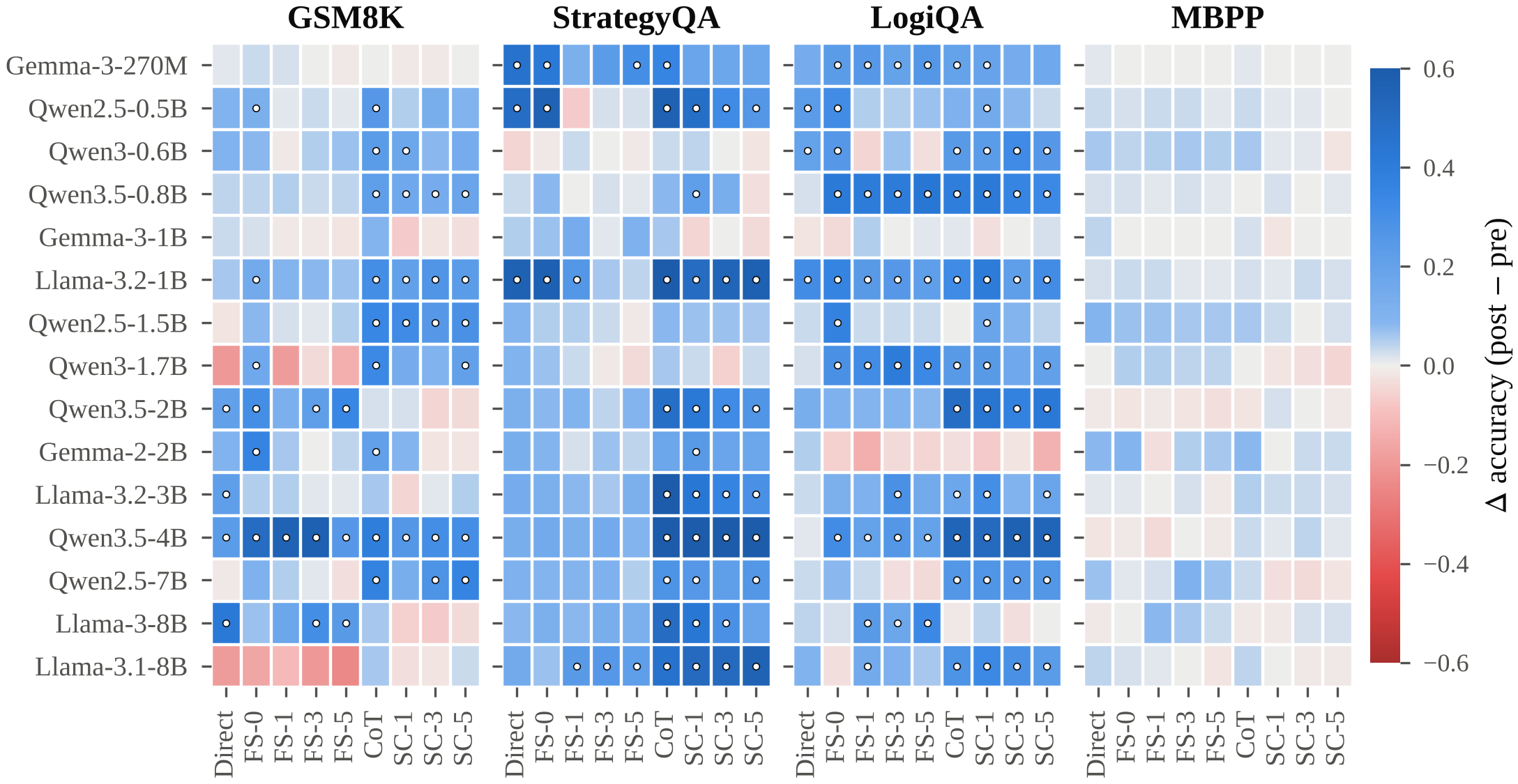}
\caption{\textbf{Changes in joint success across checkpoints
and inference configurations.}
Cell colors show post-SFT minus pre-SFT joint success
in percentage points. Dots mark exact
McNemar tests with Holm correction over the 135
checkpoint--configuration comparisons within each benchmark.
These annotations use a different correction family from
the complete-grid statistical analysis reported elsewhere.
MBPP is retained as a separate diagnostic.}
\label{fig:iclr_heatmap}
\end{figure*}

\begin{figure*}[!tp]
\centering
\includegraphics[width=\textwidth]{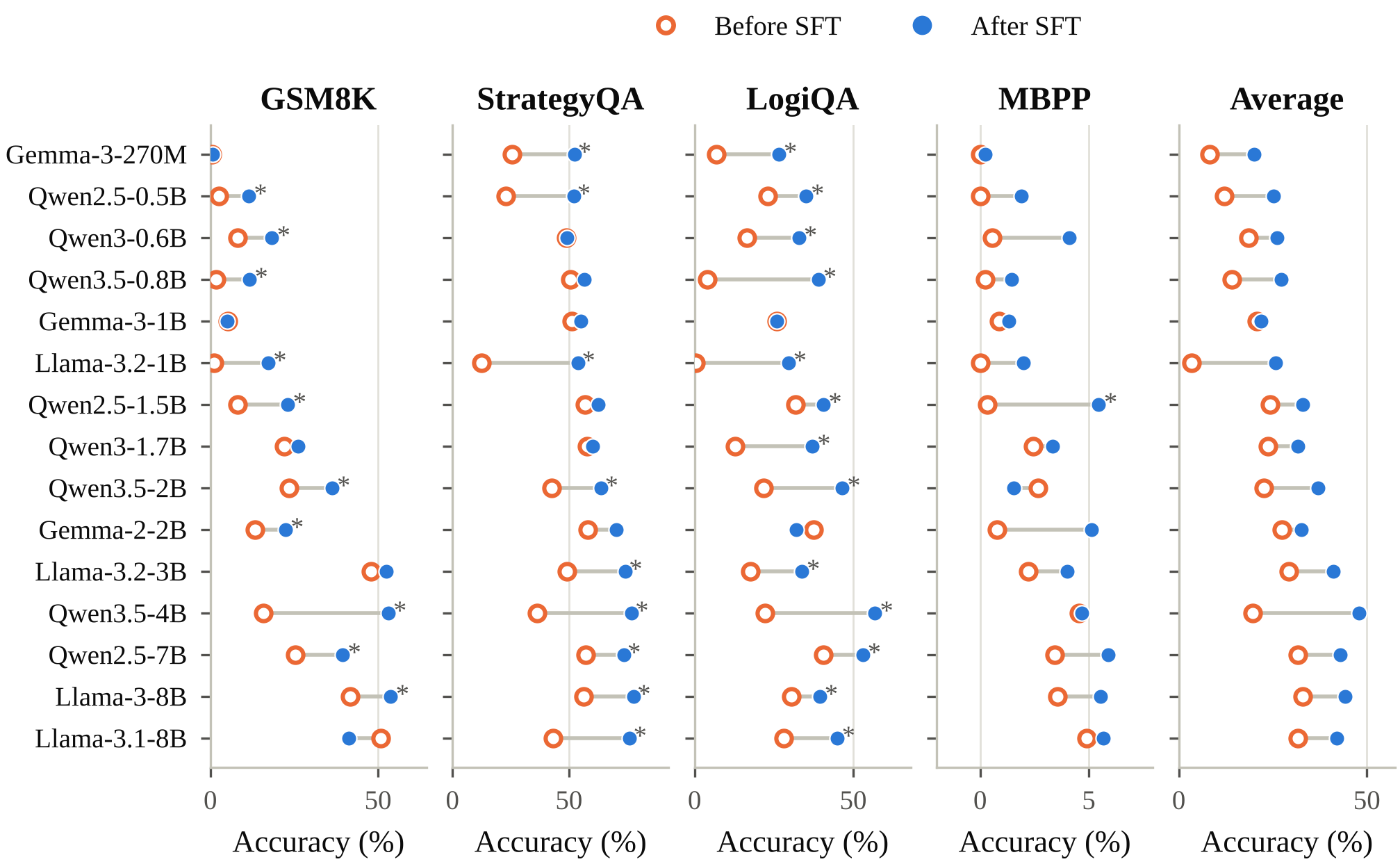}
\caption{\textbf{Checkpoint-level joint success before
and after SFT.}
Scores are averaged over the nine inference configurations,
with checkpoints ordered by parameter count.
Connecting segments indicate the observed pre/post change.
Asterisks mark Holm-adjusted paired tests. The MBPP panel uses a different horizontal
scale and represents an execution-interface diagnostic;
aggregates including MBPP combine distinct correctness
instruments.}
\label{fig:iclr_dumbbell}
\end{figure*}

Tables~\ref{tab:models}--\ref{tab:configs} report primary-benchmark changes by checkpoint, family, and inference configuration. Figure~\ref{fig:iclr_heatmap} disaggregates joint-success changes by checkpoint and configuration; Figure~\ref{fig:iclr_dumbbell} averages over configurations. Figure~\ref{fig:iclr_configs} shows joint success by configuration. These are descriptive comparisons: families differ in checkpoint coverage, and configurations share adapters and questions. They do not isolate the effects of reasoning prompts, demonstrations, or candidate sampling.

\begin{table*}[!tp]
\centering
\small
\setlength{\tabcolsep}{4pt}
\begin{filltab}{\textwidth}{12}{lrrrrr}
\toprule
\hdr Checkpoint
& $\Delta A$
& $\Delta J$
& $\Delta C$
& $\Delta V$
& $\Delta A-\Delta C$ \\
\midrule
Gemma 2 2B
& +19.26 & +5.33 & -2.00 & +13.93 & +21.26 \\
Gemma 3 270M
& +49.04 & +15.56 & +5.26 & +33.48 & +43.78 \\
Gemma 3 1B
& +19.15 & +1.22 & -1.44 & +17.93 & +20.59 \\
\addlinespace[3pt]
Llama 3 8B
& +25.22 & +14.15 & +6.59 & +11.07 & +18.63 \\
Llama 3.1 8B
& +39.44 & +13.41 & +9.26 & +26.04 & +30.19 \\
Llama 3.2 1B
& +87.15 & +29.04 & +3.74 & +58.11 & +83.41 \\
Llama 3.2 3B
& +31.93 & +15.22 & +6.96 & +16.70 & +24.96 \\
\addlinespace[3pt]
Qwen 2.5 0.5B
& +37.70 & +16.70 & +6.11 & +21.00 & +31.59 \\
Qwen 2.5 1.5B
& +22.78 & +9.74 & +7.63 & +13.04 & +15.15 \\
Qwen 2.5 7B
& +30.78 & +14.22 & +11.56 & +16.56 & +19.22 \\
Qwen 3 0.6B
& +31.04 & +8.89 & +8.11 & +22.15 & +22.93 \\
Qwen 3 1.7B
& +38.44 & +10.30 & +1.96 & +28.15 & +36.48 \\
Qwen 3.5 0.8B
& +60.30 & +16.96 & +10.15 & +43.33 & +50.15 \\
Qwen 3.5 2B
& +28.30 & +19.59 & +13.26 & +8.70 & +15.04 \\
Qwen 3.5 4B
& +54.96 & +37.56 & +30.41 & +17.41 & +24.56 \\
\bottomrule
\end{filltab}
\caption{\textbf{Changes in evaluation outcomes
across model checkpoints.}
Each checkpoint contributes 2,700 matched pre/post
response pairs across 27 benchmark--configuration
cells. All values are percentage-point changes.
$A$ denotes evaluator acceptance, $J$ joint
success, and $C$ extracted-answer correctness.
$\Delta V=\Delta A-\Delta J$ measures the change
in the accepted-but-incorrect rate, whereas
$\Delta A-\Delta C$ compares changes in acceptance
and extracted-answer accuracy. These quantities
have different interpretations.}
\label{tab:models}
\end{table*}
\begin{table}[!htbp]
\centering
\small
\setlength{\tabcolsep}{2.5pt}
\begin{filltab}{\columnwidth}{12}{lrrrrr}
\toprule
\hdr Family & $M$ & $\Delta A$ & $\Delta J$
& $\Delta C$ & $\Delta V$ \\
\midrule
Gemma
& 3 & +29.15 & +7.37 & +0.60 & +21.78 \\
Llama
& 4 & +45.94 & +17.95 & +6.64 & +27.98 \\
Qwen
& 8 & +38.04 & +16.75 & +11.15 & +21.29 \\
\bottomrule
\end{filltab}
\caption{\textbf{Average evaluation changes
by model family.}
$M$ denotes the number of evaluated checkpoints
within each family. All changes are reported
in percentage points, with equal weighting
across checkpoints within a family.
$\Delta V$ represents the change in the
accepted-but-incorrect rate.
The selected families differ in their
checkpoint coverage and do not constitute
independent replications of general
family-level SFT effectiveness.}
\label{tab:families}
\end{table}
\begin{table}[!htbp]
\centering
\small
\setlength{\tabcolsep}{2.5pt}
\begin{filltab}{\columnwidth}{12}{lrrrrr}
\toprule
\hdr Config.
& $\Delta A$
& $\Delta J$
& $\Delta C$
& $\Delta V$
& $\Delta A-\Delta C$ \\
\midrule
Zero
& +23.24 & +11.13 & +5.53 & +12.11 & +17.71 \\
CoT
& +52.40 & +25.18 & +13.80 & +27.22 & +38.60 \\
\addlinespace[3pt]
FS0
& +41.82 & +15.91 & +8.47 & +25.91 & +33.36 \\
FS1
& +31.16 & +9.16 & +3.82 & +22.00 & +27.33 \\
FS3
& +26.89 & +9.98 & +5.56 & +16.91 & +21.33 \\
FS5
& +26.00 & +8.62 & +4.53 & +17.38 & +21.47 \\
\addlinespace[3pt]
SC1
& +52.33 & +20.93 & +8.49 & +31.40 & +43.84 \\
SC3
& +47.11 & +17.96 & +9.56 & +29.16 & +37.56 \\
SC5
& +44.33 & +17.87 & +10.78 & +26.47 & +33.56 \\
\bottomrule
\end{filltab}
\caption{\textbf{Changes in evaluation outcomes
across inference configurations.}
Each configuration contributes 4,500 matched
pre/post response pairs across 45
checkpoint--benchmark cells.
All values are percentage-point changes.
$\Delta V$ represents the change in the
accepted-but-incorrect rate, while
$\Delta A-\Delta C$ compares acceptance
and extracted-answer accuracy changes.
Configurations reuse evaluation questions
and task-specific adapters, and therefore
do not represent independent training
experiments.}
\label{tab:configs}
\end{table}

Table~\ref{tab:coupling} summarizes within-benchmark associations between $\Delta A$ and $\Delta C$. Acceptance increases without a correctness increase in 55/135 GSM8K cells, 23/135 LogiQA cells, and 10/135 StrategyQA cells. The shared design precludes treating these cells as independent observations.

\begin{table}[!htbp]
\centering
\small
\setlength{\tabcolsep}{2.5pt}
\begin{filltab}{\columnwidth}{8}{lrrr}
\toprule
\hdr Benchmark
& $r$
& $\rho$
& $\Delta A>0,\ \Delta C\leq0$ \\
\midrule
GSM8K & 0.01 & 0.09 & 55/135 \\
LogiQA & 0.78 & 0.77 & 23/135 \\
StrategyQA & 0.43 & 0.30 & 10/135 \\
\bottomrule
\end{filltab}
\caption{\textbf{Within-benchmark associations
between acceptance and correctness changes.}
Pearson correlation ($r$) and Spearman
correlation ($\rho$) are calculated across
135 checkpoint--configuration cells per
benchmark.
The final column counts cells where
evaluator acceptance increases but
extracted-answer accuracy does not.
Because cells share checkpoints,
adapters, and evaluation questions,
these correlations are interpreted
descriptively without treating the
cells as independent observations.}
\label{tab:coupling}
\end{table}

\subsection{Few-Shot Prompts and Configuration Ranks}
\label{app:fewshot_demonstrations}
\label{app:prompting_ranks}

\begin{figure*}[!tp]
\centering
\includegraphics[width=\textwidth]{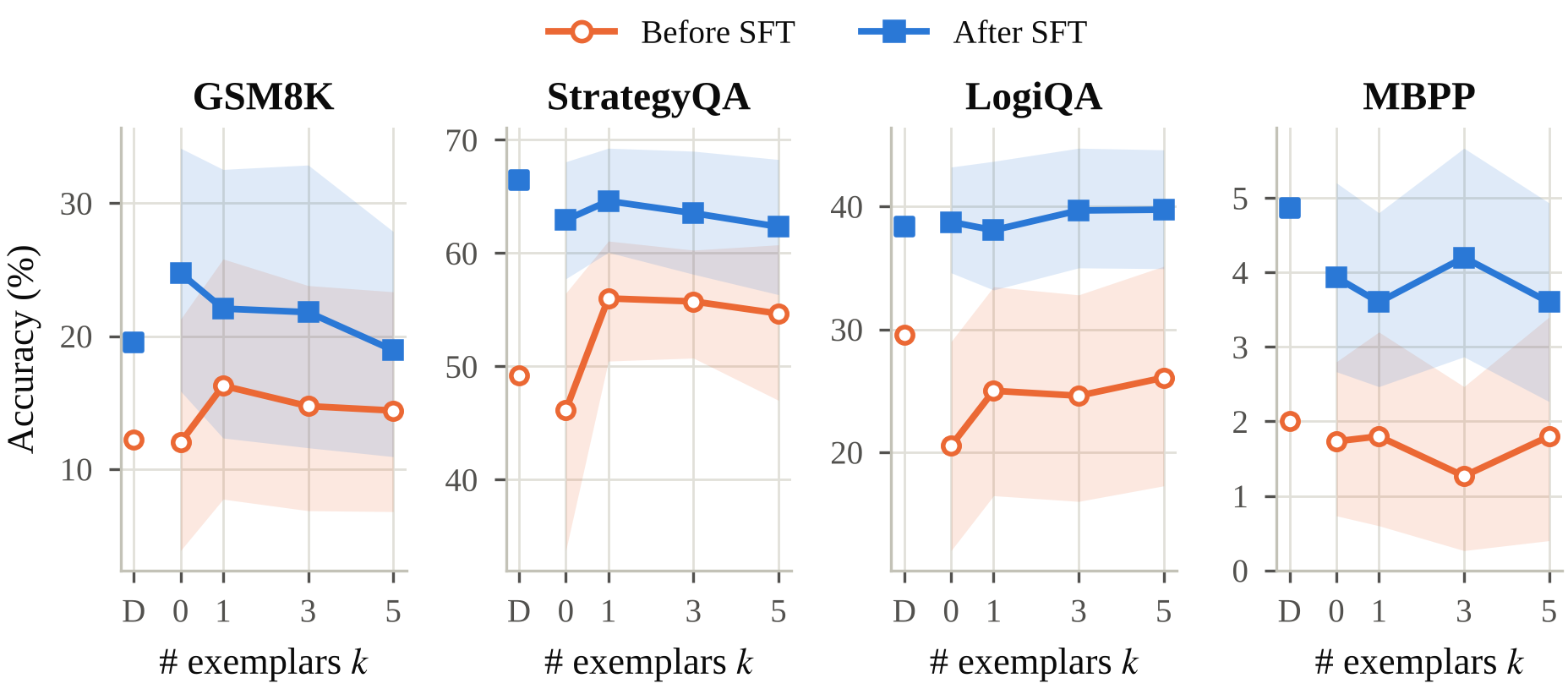}
\caption{\textbf{Joint success across few-shot settings.}
Curves show mean joint success over 15 checkpoints before
and after SFT; shaded regions are 95\% checkpoint-bootstrap
intervals. D denotes the Direct template, while the
numbered settings denote the number of answer-only
demonstrations in the few-shot template.
Differences between D and FS-0 reflect template changes,
rather than the addition of demonstrations.
MBPP results are interpreted as execution diagnostics.}
\label{fig:iclr_fewshot}
\end{figure*}

\begin{figure*}[!tp]
\centering
\includegraphics[width=0.85\textwidth]{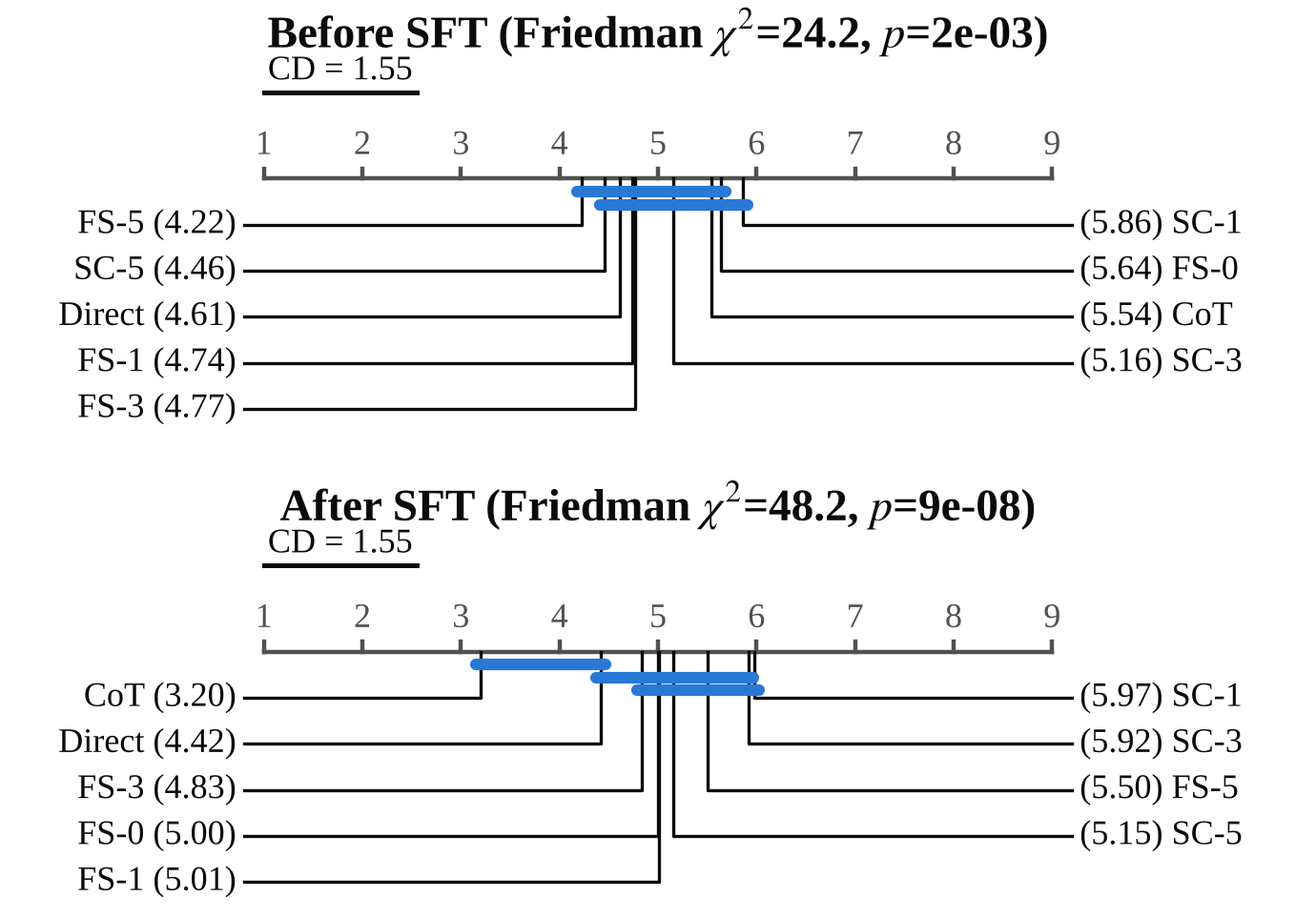}
\caption{\textbf{Average ranks of inference configurations
before and after SFT.}
Ranks are calculated from joint success across 60
checkpoint--benchmark blocks; lower ranks indicate
stronger performance. Connecting bars show comparisons
not rejected by the Nemenyi procedure at
$\alpha=0.05$. Because blocks share checkpoints and
evaluation items, the diagram is interpreted as an
exploratory comparison rather than independent evidence
of general superiority.}
\label{fig:iclr_cd}
\end{figure*}

Figure~\ref{fig:iclr_fewshot} compares Zero (labeled Direct or D in the figure) with the few-shot settings. Zero and FS0 differ in template, not demonstration count. Figure~\ref{fig:iclr_cd} reports exploratory configuration ranks over all 60 checkpoint--benchmark blocks, including MBPP.


\subsection{Self-Consistency and Model Size}
\label{app:sc_diagnostics}

Table~\ref{tab:iclr_sc_diagnostics} separates selected-answer correctness from the presence of any correct answer in the SC5 pool and reports vote-based confidence diagnostics. The latter pool statistic is not the success rate of the voting rule. Because SC1, SC3, and SC5 use separate pools, their differences do not isolate the effect of adding votes.

\begin{table*}[!tp]
\centering
\footnotesize
\setlength{\tabcolsep}{3pt}
\begin{tabular}{@{}llrrrrrrrr@{}}
\toprule
\hdr & & \multicolumn{3}{c}{Selected-answer correctness (\%)}
& \multicolumn{2}{c}{Any correct among five (\%)}
& \multicolumn{3}{c}{SC5 vote diagnostics} \\
\cmidrule(lr){3-5}
\cmidrule(lr){6-7}
\cmidrule(lr){8-10}
\hdr Benchmark & Stage
& SC1 & SC3 & SC5
& Observed & Chance
& AUROC & ECE & Unanimous (\%) \\
\midrule
GSM8K & Pre
& 28.6 & 30.3 & 34.2
& 48.9 & --
& 0.84 & 0.165 & 13.3 \\
& Post
& 29.1 & 34.0 & 40.5
& 56.7 & --
& 0.91 & 0.112 & 10.1 \\
\addlinespace[3pt]
StrategyQA & Pre
& 51.5 & 49.6 & 50.1
& 76.9 & 96.9
& 0.54 & 0.263 & 43.7 \\
& Post
& 61.0 & 61.5 & 63.3
& 93.4 & 96.9
& 0.61 & 0.137 & 28.6 \\
\addlinespace[3pt]
LogiQA & Pre
& 23.2 & 22.6 & 24.0
& 46.4 & 76.3
& 0.56 & 0.347 & 26.5 \\
& Post
& 38.7 & 35.6 & 36.9
& 73.9 & 76.3
& 0.65 & 0.267 & 15.2 \\
\bottomrule
\end{tabular}
\caption{\textbf{Self-consistency correctness and vote diagnostics.}
Selected-answer correctness is $C$ rather than joint success $J$.
Observed five-candidate success records whether at least
one candidate is correct; it does not represent the success
of the deployed voting rule. Chance is
$1-(1-1/m)^5$ for five independent uniform guesses over
$m$ labels. AUROC and expected calibration error (ECE)
use the SC5 winning answer's vote share as confidence.
Unanimous reports the proportion of five-candidate pools
with full answer agreement. Rates aggregate the 15 checkpoints.}
\label{tab:iclr_sc_diagnostics}
\end{table*}

Table~\ref{tab:iclr_scaling} reports associations between parameter count and joint success. Architecture, prior training, and loading implementation also differ across checkpoints; these associations do not isolate the effect of scale.

\begin{table*}[!tp]
\centering
\footnotesize
\setlength{\tabcolsep}{4pt}
\begin{tabular}{@{}lrrrrrrrr@{}}
\toprule
\hdr & \multicolumn{3}{c}{Before SFT}
& \multicolumn{3}{c}{After SFT}
& \multicolumn{2}{c}{Gain versus size} \\
\cmidrule(lr){2-4}
\cmidrule(lr){5-7}
\cmidrule(lr){8-9}
\hdr Benchmark
& $\rho$ & Slope & 95\% CI
& $\rho$ & Slope & 95\% CI
& $\rho$ & $p$ \\
\midrule
GSM8K
& $0.88^{**}$ & 30.3 & [19.1, 43.6]
& $0.91^{**}$ & 33.5 & [25.9, 44.9]
& 0.18 & 0.52 \\
StrategyQA
& 0.37 & 14.2 & [$-0.7$, 25.8]
& $0.95^{**}$ & 21.1 & [17.4, 27.5]
& 0.24 & 0.39 \\
LogiQA
& $0.56^{*}$ & 15.7 & [6.9, 25.6]
& $0.63^{*}$ & 12.8 & [5.6, 20.8]
& $-0.11$ & 0.71 \\
MBPP
& $0.88^{**}$ & 3.2 & [2.3, 4.4]
& $0.77^{**}$ & 3.3 & [2.0, 4.3]
& 0.04 & 0.90 \\
\midrule
Four-benchmark average
& $0.85^{**}$ & 15.9 & [11.7, 20.2]
& $0.92^{**}$ & 17.7 & [15.2, 22.9]
& 0.01 & 0.96 \\
\bottomrule
\end{tabular}
\caption{\textbf{Descriptive associations between parameter
count and joint success.}
Scores average over the nine inference configurations
for each of 15 checkpoints.
$\rho$ denotes Spearman correlation with parameter count.
Slopes measure percentage-point differences in joint
success per decade of parameter count, with 95\%
checkpoint-bootstrap intervals.
Asterisks mark nominal correlation-test thresholds: $^{*}p<0.05$ and $^{**}p<0.01$,
without multiplicity adjustment.
The final columns relate the observed SFT gain to size.
These associations do not isolate causal effects of scale.
The four-benchmark average includes MBPP execution diagnostics.}
\label{tab:iclr_scaling}
\end{table*}

\subsection{Label Baselines and Shared Outcomes}
\label{app:label_shared_outcomes}
\label{app:reference_label_baselines}

Table~\ref{tab:iclr_baselines} compares joint success with majority-label and uniform baselines. Baselines use the evaluated reference labels; detection rates come from within-cell binomial tests, not paired comparisons with baseline-generated responses.

\begin{table*}[!tp]
\centering
\small
\setlength{\tabcolsep}{5pt}
\begin{tabular}{@{}llrrrr@{}}
\toprule
\hdr & & \multicolumn{2}{c}{Mean joint success (\%)}
& \multicolumn{2}{c}{Cells exceeding baseline (\%)} \\
\cmidrule(lr){3-4}
\cmidrule(lr){5-6}
\hdr Benchmark & Baseline & Pre & Post & Pre & Post \\
\midrule
StrategyQA
& Majority: No (57.0\%)
& 44.6 & 63.6 & 8.9 & 43.7 \\
LogiQA
& Majority: option C (29.0\%)
& 21.3 & 38.2 & 17.0 & 51.9 \\
LogiQA
& Uniform (25.0\%)
& 21.3 & 38.2 & 32.6 & 71.1 \\
\bottomrule
\end{tabular}
\smallskip
\begin{minipage}{0.95\textwidth}
\footnotesize
After Holm correction over 135 cells within each
benchmark and stage, the percentages exceeding the
majority baseline are 0.0\% and 26.7\% for StrategyQA,
and 5.2\% and 19.3\% for LogiQA, before and after SFT,
respectively.
\end{minipage}
\caption{\textbf{Joint success relative to reference-label baselines.}
Mean scores average 15 checkpoints and nine inference
configurations. The final two columns report the
percentage of 135 cells whose joint-success score
exceeds the stated baseline under a one-sided
exact binomial test at nominal $\alpha=0.05$.
Holm-adjusted majority-baseline results are reported
below the table. Cells share evaluation items and
adapters and are not independent training replications.
The LogiQA majority label ``C'' denotes an answer option,
rather than the correctness indicator $C$.}
\label{tab:iclr_baselines}
\end{table*}

\begin{figure*}[!tp]
\centering
\includegraphics[width=\textwidth]{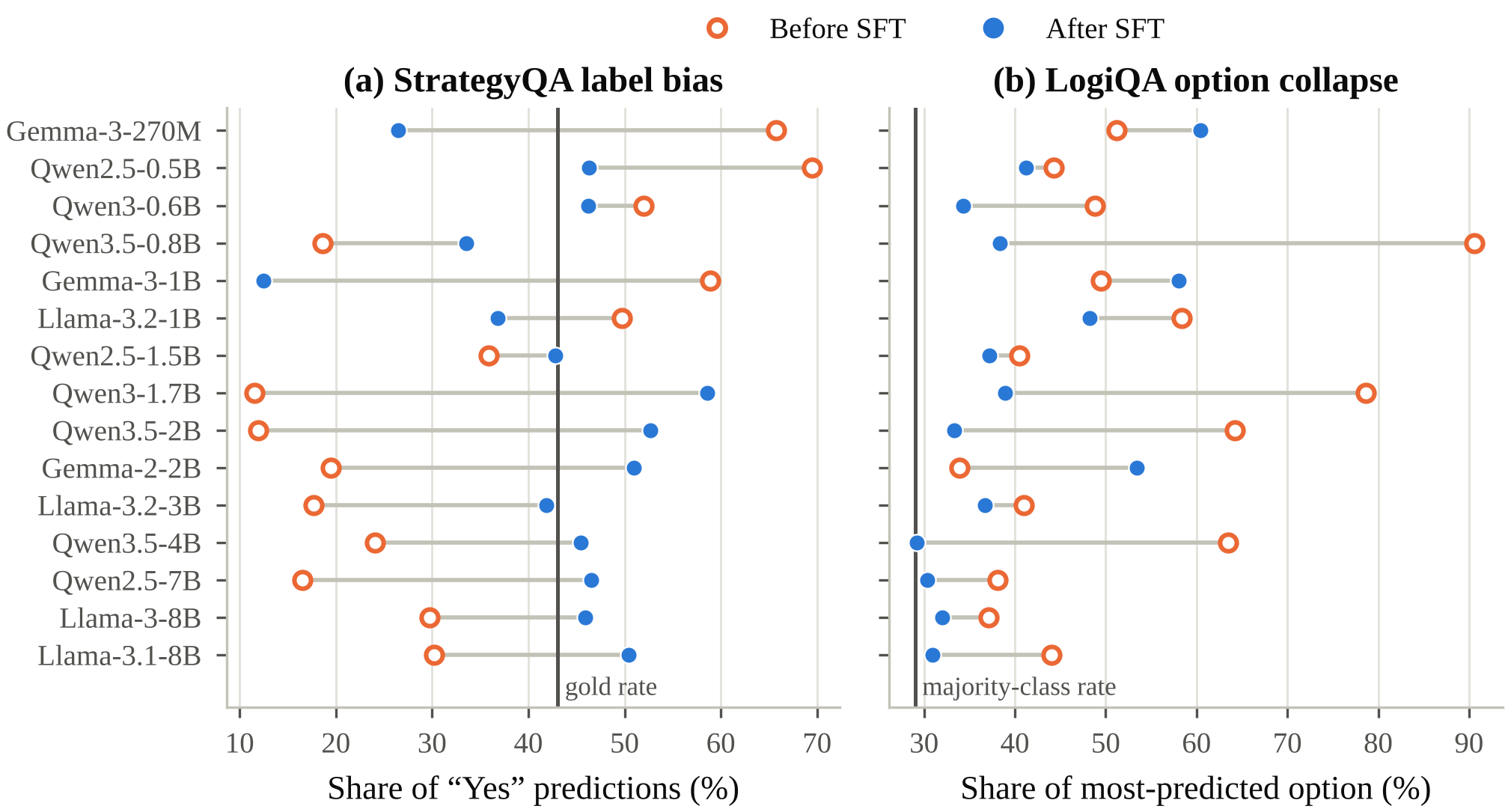}
\caption{\textbf{Prediction-label distributions before
and after SFT.}
The StrategyQA panel reports the share of extracted
predictions labeled Yes; the LogiQA panel reports the
share assigned to each checkpoint's most frequently
predicted option. Dashed lines indicate the reference
frequencies in the evaluated sample.
These distributions summarize valid extracted predictions
and should be distinguished from correctness rates and
extraction coverage.}
\label{fig:iclr_bias}
\end{figure*}

\paragraph{Prediction labels.}
\label{app:prediction_labels}
Figure~\ref{fig:iclr_bias} reports extracted-label frequencies. Matching reference frequencies does not establish item-level correctness.

\begin{figure*}[!tp]
\centering
\includegraphics[width=\textwidth]{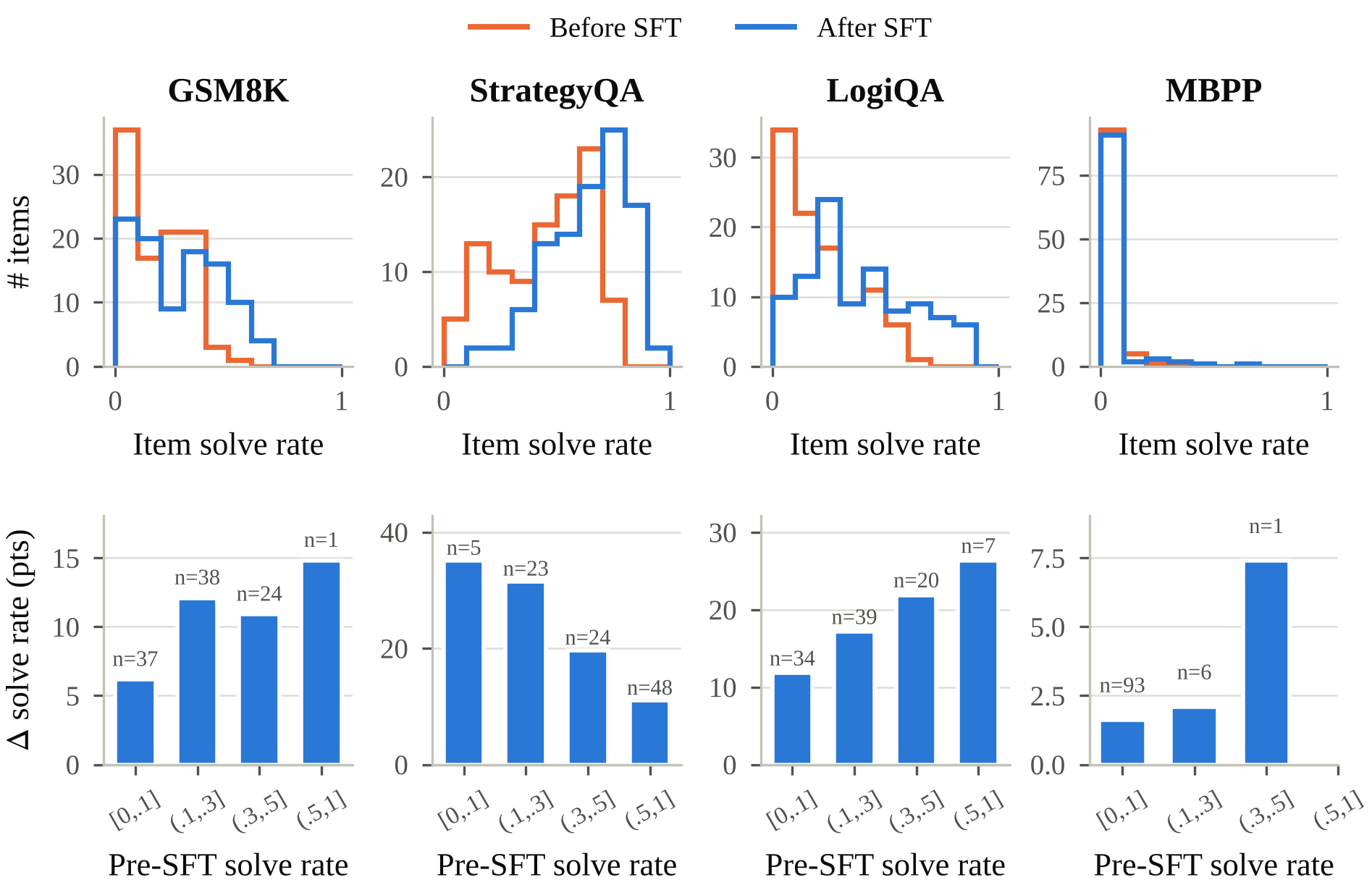}
\caption{\textbf{Item-level joint-success distributions
and changes following SFT.}
Top panels show per-item joint-success rates across
15 checkpoints and nine inference configurations.
Bottom panels show mean changes grouped by pre-SFT
joint-success rate; $n$ denotes the number of items
in each bin. Grouping on the pre-SFT outcome can
introduce regression-to-the-mean effects, so these
patterns are interpreted descriptively. MBPP retains
its execution-interface caveat.}
\label{fig:iclr_difficulty}
\end{figure*}

\paragraph{Item-level outcomes.}
\label{app:item_solve_rates}
Figure~\ref{fig:iclr_difficulty} reports each item's joint-success rate over checkpoint--configuration evaluations. Binning by pre-SFT performance may introduce regression to the mean.

\begin{figure*}[!tp]
\centering
\includegraphics[width=\textwidth]{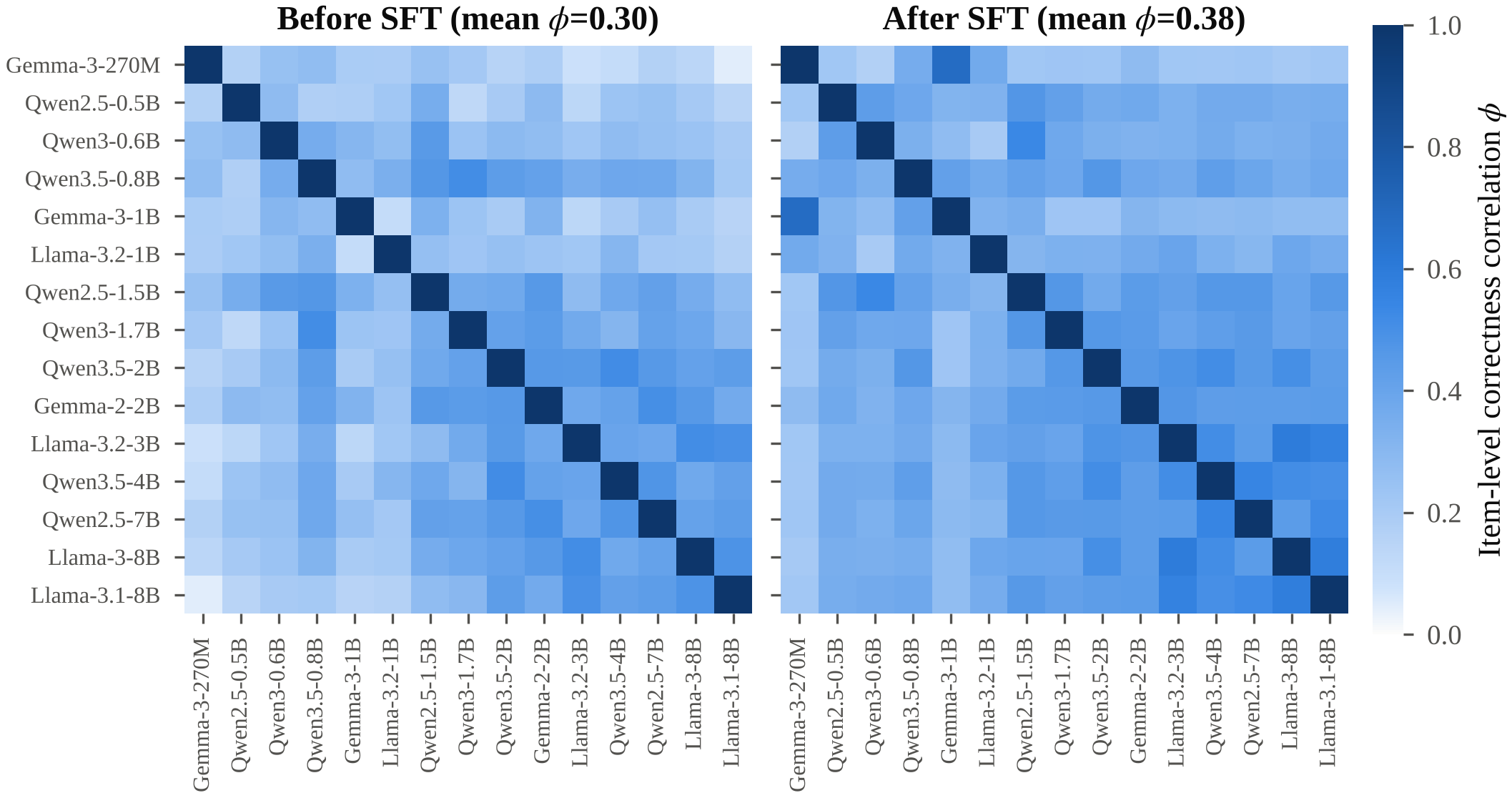}
\caption{\textbf{Inter-checkpoint agreement in joint success.}
Heatmaps show pairwise $\phi$ correlations between
checkpoints' binary joint-success outcomes, pooled
across benchmarks and inference configurations,
before and after SFT. Correlations describe shared
evaluation outcomes and can reflect both evaluator
acceptance and correctness. The pooled analysis
includes MBPP execution diagnostics.}
\label{fig:iclr_agreement}
\end{figure*}

\paragraph{Checkpoint agreement.}
\label{app:checkpoint_outcome_agreement}
Figure~\ref{fig:iclr_agreement} shows pairwise $\phi$ correlations in binary joint success. This pooled analysis includes MBPP and reflects both acceptance and correctness.

\FloatBarrier
\section{Oracle Configuration Selection}
\label{app:oracle_configuration_selection}

Table~\ref{tab:iclr_oracle} selects the highest observed $J$ configuration for each checkpoint, benchmark, and stage. Because selection uses the evaluation set itself, these scores are optimistic diagnostics, not validation-selected performance estimates.

\begin{table*}[!tp]
\centering
\footnotesize
\setlength{\tabcolsep}{3pt}
\begin{tabular}{@{}l*{8}{l}@{}}
\toprule
\hdr & \multicolumn{2}{c}{GSM8K}
& \multicolumn{2}{c}{StrategyQA}
& \multicolumn{2}{c}{LogiQA}
& \multicolumn{2}{c}{MBPP} \\
\cmidrule(lr){2-3}
\cmidrule(lr){4-5}
\cmidrule(lr){6-7}
\cmidrule(lr){8-9}
\hdr Checkpoint
& Pre & Post
& Pre & Post
& Pre & Post
& Pre & Post \\
\midrule
Gemma-3-270M
& 1 (Direct) & 3 (FS0)
& 45 (FS1) & 57 (Direct)
& 12 (SC5) & 31 (FS5)
& 0 (Direct) & 1 (Direct) \\
Qwen2.5-0.5B
& 9 (SC5) & 26 (CoT)
& 57 (FS1) & 58 (CoT)
& 37 (FS5) & 44 (FS5)
& 0 (Direct) & 3 (Direct) \\
Qwen3-0.6B
& 17 (FS3) & 27 (SC5)
& 57 (FS3) & 57 (FS3)
& 36 (FS5) & 39 (FS3)
& 3 (SC5) & 6 (Direct) \\
Qwen3.5-0.8B
& 4 (SC5) & 23 (CoT)
& 58 (FS1) & 60 (Direct)
& 36 (Direct) & 43 (FS5)
& 2 (CoT) & 2 (Direct) \\
Gemma-3-1B
& 12 (SC5) & 15 (CoT)
& 56 (FS3) & 58 (Direct)
& 32 (FS0) & 29 (Direct)
& 2 (FS0) & 4 (Direct) \\
Llama-3.2-1B
& 4 (SC5) & 31 (CoT)
& 39 (FS3) & 65 (CoT)
& 1 (Direct) & 40 (SC1)
& 0 (Direct) & 3 (FS0) \\
Qwen2.5-1.5B
& 20 (SC5) & 49 (SC5)
& 63 (Direct) & 72 (Direct)
& 42 (CoT) & 43 (FS5)
& 2 (SC3) & 9 (Direct) \\
Qwen3-1.7B
& 43 (FS1) & 46 (CoT)
& 61 (FS5) & 68 (Direct)
& 33 (Direct) & 43 (FS3)
& 5 (SC5) & 6 (FS0) \\
Qwen3.5-2B
& 44 (SC5) & 43 (FS1)
& 55 (Direct) & 67 (Direct)
& 42 (FS1) & 52 (CoT)
& 4 (FS0) & 2 (Direct) \\
Gemma-2-2B
& 38 (SC5) & 38 (FS0)
& 68 (FS1) & 74 (Direct)
& 47 (FS1) & 37 (Direct)
& 6 (FS1) & 9 (FS0) \\
Llama-3.2-3B
& 61 (SC5) & 66 (SC5)
& 67 (FS1) & 79 (CoT)
& 30 (Direct) & 41 (SC1)
& 6 (FS5) & 5 (Direct) \\
Qwen3.5-4B
& 36 (SC5) & 66 (SC5)
& 68 (FS5) & 80 (SC3)
& 57 (Direct) & 60 (FS3)
& 7 (Direct) & 6 (FS3) \\
Qwen2.5-7B
& 36 (SC5) & 72 (SC5)
& 69 (FS0) & 78 (FS0)
& 58 (FS3) & 58 (FS1)
& 8 (SC3) & 11 (FS3) \\
Llama-3-8B
& 62 (SC5) & 63 (FS3)
& 70 (FS5) & 82 (FS5)
& 40 (CoT) & 44 (SC1)
& 7 (Direct) & 8 (FS1) \\
Llama-3.1-8B
& 63 (SC5) & 66 (SC5)
& 66 (FS0) & 80 (Direct)
& 44 (FS0) & 48 (FS3)
& 9 (FS5) & 8 (CoT) \\
\midrule
Mean
& 30.0 & 42.3
& 59.9 & 69.0
& 36.5 & 43.5
& 4.1 & 5.5 \\
\bottomrule
\end{tabular}
\caption{\textbf{Oracle-selected joint success by checkpoint
and benchmark.}
Each entry reports the highest observed joint-success
percentage among the nine configurations, followed by
one selected maximizing configuration.
Direct denotes the Zero configuration.
Selection is performed separately before and after SFT
using the same evaluation set; ties can admit additional
maximizing configurations.
The final row averages the selected scores over checkpoints.
These results do not represent an independently validated
configuration-selection procedure.
MBPP remains an execution-interface diagnostic.}
\label{tab:iclr_oracle}
\end{table*}

\FloatBarrier
\section{MBPP Execution Outcomes and Variation}
\label{app:mbpp_variation}
Table~\ref{tab:mbpperrors} gives the recorded MBPP outcomes and paired pass transitions summarized in Appendix~\ref{app:mbpp}.

\begin{table*}[!tp]
\centering
\small
\setlength{\tabcolsep}{4pt}
\begin{filltab}{\textwidth}{10}{lrrrr}
\toprule
\hdr & \multicolumn{2}{c}{Recorded outcomes}
& \multicolumn{2}{c}{Paired transitions} \\
\cmidrule(lr){2-3}
\cmidrule(l){4-5}
\hdr Outcome
& Pre & Post
& Pass $\to$ failure
& Failure $\to$ pass \\
\midrule
Passed & 450 & 491 & 0 & 0 \\
\midrule
NameError
& 10,248 & 11,615 & 194 & 249 \\
SyntaxError
& 1,633 & 492 & 5 & 17 \\
AssertionError
& 339 & 410 & 41 & 19 \\
TypeError
& 327 & 323 & 26 & 16 \\
IndentationError
& 129 & 68 & 0 & 1 \\
MissingCode
& 84 & 5 & 0 & 1 \\
EOFError
& 77 & 7 & 0 & 7 \\
ValueError
& 64 & 15 & 1 & 0 \\
IndexError
& 50 & 9 & 0 & 0 \\
Timeout
& 35 & 17 & 5 & 3 \\
RecursionError
& 13 & 10 & 0 & 0 \\
AttributeError
& 19 & 2 & 0 & 0 \\
ImportError
& 6 & 11 & 0 & 1 \\
ModuleNotFoundError
& 5 & 12 & 1 & 0 \\
UnboundLocalError
& 10 & 5 & 0 & 0 \\
TabError
& 0 & 7 & 0 & 0 \\
ZeroDivisionError
& 4 & 0 & 0 & 0 \\
OverflowError
& 3 & 0 & 0 & 0 \\
KeyError
& 1 & 0 & 0 & 0 \\
LinAlgError
& 1 & 0 & 0 & 0 \\
MemoryError
& 1 & 0 & 0 & 0 \\
\_ArrayMemoryError
& 1 & 0 & 0 & 0 \\
\_UFuncNoLoopError
& 0 & 1 & 0 & 0 \\
\midrule
Total
& 13,500 & 13,500 & 273 & 314 \\
\bottomrule
\end{filltab}
\caption{\textbf{Recorded MBPP execution
outcomes and paired pass transitions.}
The table includes all recorded outcome
categories, with pre/post frequencies and paired pass transitions.
Each evaluation stage contains 13,500
selected programs.
The pass-to-failure column identifies
the post-SFT failure category of
responses that passed before SFT,
while the failure-to-pass column
identifies the pre-SFT failure category
of responses that passed afterward.
The corresponding totals are 273
correct-to-incorrect transitions and
314 incorrect-to-correct transitions
under the recorded execution tests.
The passed row does not contribute
to either failure-category column.}
\label{tab:mbpperrors}
\end{table*}

Table~\ref{tab:mbppconfigs} reports all configurations. Acceptance rises substantially, reaching 100\% for Zero and CoT. Their recorded pass rates increase by $1.60\pp$ and $1.33\pp$, respectively; few-shot changes range from zero to $1.27\pp$, while all SC configurations decline slightly. Source-based voting does not test functional equivalence, and these shared-adapter comparisons do not isolate strategy effects.

\begin{table*}[!tp]
\centering
\small
\setlength{\tabcolsep}{3pt}
\begin{filltab}{\textwidth}{16}{lrrrrrrr}
\toprule
\hdr & \multicolumn{2}{c}{Acceptance $A$}
& \multicolumn{2}{c}{Joint success $J$}
& \multicolumn{2}{c}{Recorded correctness $C$}
& \\
\cmidrule(lr){2-3}
\cmidrule(lr){4-5}
\cmidrule(lr){6-7}
\hdr Configuration
& Pre & Post
& Pre & Post
& Pre & Post
& $\Delta C$ \\
\midrule
Zero
& 54.80 & 100.00
& 2.00 & 4.87
& 3.27 & 4.87 & +1.60 \\
CoT
& 53.60 & 100.00
& 2.07 & 4.73
& 3.40 & 4.73 & +1.33 \\
\addlinespace[3pt]
FS0
& 46.60 & 93.40
& 1.73 & 3.93
& 3.27 & 4.53 & +1.27 \\
FS1
& 42.60 & 94.13
& 1.80 & 3.60
& 4.00 & 4.00 & +0.00 \\
FS3
& 34.07 & 91.20
& 1.27 & 4.20
& 4.00 & 4.33 & +0.33 \\
FS5
& 36.13 & 81.67
& 1.80 & 3.60
& 3.87 & 3.87 & +0.00 \\
\addlinespace[3pt]
SC1
& 51.80 & 100.00
& 1.73 & 2.13
& 3.00 & 2.13 & -0.87 \\
SC3
& 51.20 & 99.87
& 1.73 & 2.33
& 2.67 & 2.33 & -0.33 \\
SC5
& 52.20 & 99.93
& 1.80 & 1.93
& 2.53 & 1.93 & -0.60 \\
\bottomrule
\end{filltab}
\caption{\textbf{MBPP evaluation outcomes
across inference configurations.}
Each configuration contains 1,500
matched pre/post selected-response pairs.
Pre/post values are percentages;
$\Delta C$ is expressed in percentage
points.
Acceptance ($A$) refers to the
required output convention, joint
success ($J$) requires both acceptance
and a recorded execution pass,
and $C$ is the stored
assertion result.
These values are not independently
validated functional correctness
or MBPP+ accuracy.}
\label{tab:mbppconfigs}
\end{table*}

Across the six greedy configurations, the recorded pass rate rises from 3.63\% to 4.39\%, a $0.76\pp$ change (95\% checkpoint-bootstrap interval $[0.16,1.29]$). Table~\ref{tab:mbppmodels} reports checkpoint estimates and task-bootstrap intervals. The largest positive and negative estimates are Qwen 3 0.6B ($+2.67\pp$) and Qwen 3.5 2B ($-2.00\pp$); both intervals include zero. Restricting to greedy decoding changes the analysis population but does not correct the prompts.

\begin{table*}[!tp]
\centering
\small
\setlength{\tabcolsep}{4pt}
\begin{filltab}{\textwidth}{10}{lrrrr}
\toprule
\hdr & \multicolumn{2}{c}{Recorded pass rate (\%)}
& \multicolumn{2}{c}{Observed change (pp)} \\
\cmidrule(lr){2-3}
\cmidrule(l){4-5}
\hdr Checkpoint
& Pre & Post
& $\Delta C$ & 95\% task CI \\
\midrule
Gemma 2 2B
& 4.83 & 6.67
& +1.83 & [-1.17,5.00] \\
Gemma 3 270M
& 0.00 & 0.33
& +0.33 & [0.00,1.00] \\
Gemma 3 1B
& 1.33 & 2.17
& +0.83 & [-0.83,3.00] \\
\addlinespace[3pt]
Llama 3 8B
& 5.50 & 5.83
& +0.33 & [-3.67,4.33] \\
Llama 3.1 8B
& 5.83 & 7.00
& +1.17 & [-1.33,3.83] \\
Llama 3.2 1B
& 0.83 & 2.00
& +1.17 & [-0.33,3.17] \\
Llama 3.2 3B
& 4.17 & 4.67
& +0.50 & [-2.83,3.83] \\
\addlinespace[3pt]
Qwen 2.5 0.5B
& 1.83 & 2.50
& +0.67 & [-1.00,2.50] \\
Qwen 2.5 1.5B
& 5.17 & 7.00
& +1.83 & [-1.83,5.83] \\
Qwen 2.5 7B
& 7.33 & 9.33
& +2.00 & [-2.50,6.67] \\
Qwen 3 0.6B
& 2.83 & 5.50
& +2.67 & [-0.17,6.17] \\
Qwen 3 1.7B
& 4.17 & 5.00
& +0.83 & [-2.67,4.17] \\
Qwen 3.5 0.8B
& 1.67 & 1.67
& +0.00 & [-1.00,1.00] \\
Qwen 3.5 2B
& 3.67 & 1.67
& -2.00 & [-4.50,0.17] \\
Qwen 3.5 4B
& 5.33 & 4.50
& -0.83 & [-5.17,3.67] \\
\bottomrule
\end{filltab}
\caption{\textbf{Recorded MBPP execution
outcomes by checkpoint under greedy decoding.}
Each checkpoint contributes 600 matched
response pairs across six greedy
inference configurations and 100 tasks.
Pre/post values are recorded
execution-test pass rates.
Changes and 95\% task-bootstrap
intervals are reported in percentage
points.
Task resampling retains all
configurations associated with each
sampled task.
The results remain conditional
on the incomplete callable
specifications in the evaluation
prompts.}
\label{tab:mbppmodels}
\end{table*}

\FloatBarrier
\section{Complete-Grid Results}
\label{app:full}

Across all 54,000 pairs, acceptance increases by $40.92\pp$, joint success by $11.82\pp$, and accepted-but-incorrect outcomes by $29.10\pp$ (95\% checkpoint-bootstrap interval $[22.21,37.24]$). The three-state transition matrix is
\begin{equation}
\mathbf N_{\mathrm{all}}=
\begin{pmatrix}
2{,}054&16{,}327&6{,}341\\
467&14{,}154&3{,}108\\
105&2{,}960&8{,}484
\end{pmatrix},
\label{eq:full_transition}
\end{equation}
with pre-SFT states in rows and post-SFT states in columns, ordered $Z_1,Z_2,Z_3$ as in Appendix~\ref{app:flows}. Thus,
\begin{equation}
\begin{aligned}
n\Delta\bar V
&=(N_{12}-N_{21})+(N_{32}-N_{23})\\
&=(16{,}327-467)+(2{,}960-3{,}108)\\
&=15{,}712.
\end{aligned}
\label{eq:full_accepted_error}
\end{equation}
Table~\ref{tab:full} compares reporting scopes. Pooling MBPP changes both the evaluation population and the correctness instrument; the three answer benchmarks remain the primary basis for empirical conclusions.

\begin{table*}[!tp]
\centering
\small
\setlength{\tabcolsep}{4pt}
\begin{filltab}{\textwidth}{14}{lrrrrrr}
\toprule
\hdr & \multicolumn{2}{c}{Acceptance $A$}
& \multicolumn{2}{c}{Joint success $J$}
& \multicolumn{2}{c}{Changes} \\
\cmidrule(lr){2-3}
\cmidrule(lr){4-5}
\cmidrule(l){6-7}
\hdr Scope
& Pre & Post
& Pre & Post
& $\Delta C$ & $\Delta V$ \\
\midrule
Primary
& 56.62 & 94.99
& 27.93 & 43.12
& +7.84 & +23.17 \\
MBPP
& 47.00 & 95.58
& 1.77 & 3.48
& +0.30 & +46.87 \\
Complete grid
& 54.22 & 95.14
& 21.39 & 33.21
& +5.95 & +29.10 \\
\bottomrule
\end{filltab}
\caption{\textbf{Evaluation outcomes across
the three reporting scopes.}
Pre/post rates are percentages, while
changes are expressed in percentage points.
The primary analysis contains 40,500
matched response pairs from three
answer benchmarks.
MBPP contributes 13,500 pairs and
is reported separately because
correctness is determined by stored
execution-test outcomes under an
underspecified callable interface.
The complete grid contains 54,000
matched pairs across all four benchmarks.
$\Delta V=\Delta A-\Delta J$ measures
the change in the accepted-but-incorrect
rate. The complete-grid aggregate
combines distinct correctness instruments
and should not be interpreted as a
uniform measure of general model capability.}
\label{tab:full}
\end{table*}

\subsection{Joint-Success Gain Accounting}
\label{app:joint_success_accounting}

\begin{figure*}[!tp]
\centering
\includegraphics[width=\textwidth]{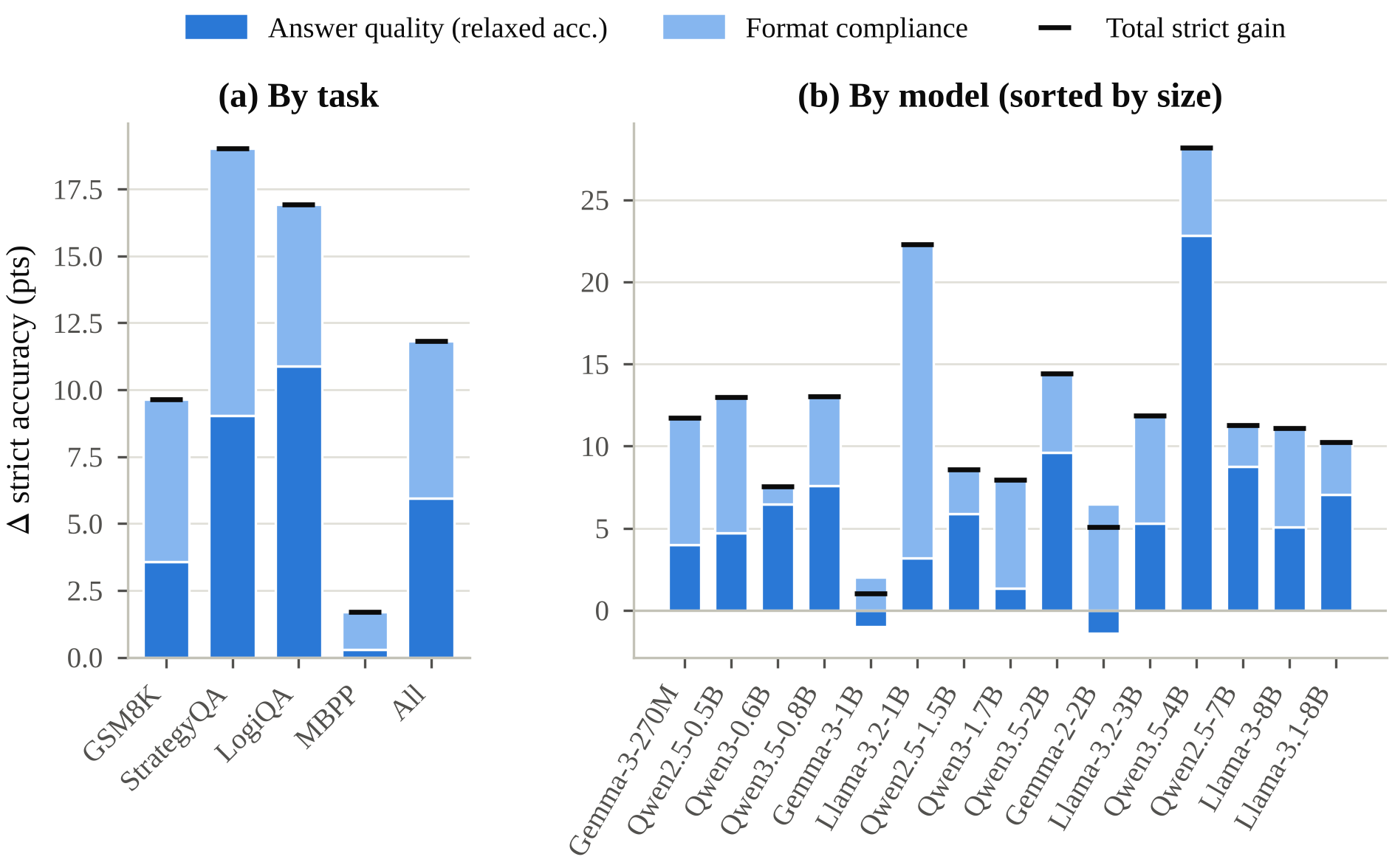}
\caption{\textbf{Accounting for changes in joint success
across the complete evaluation grid.}
Panels summarize the identity
$\Delta\bar{J}=\Delta\bar{C}-\Delta\bar{U}$,
where $U=C-J$ denotes correct but unaccepted responses.
In the figure, ``answer quality'' denotes $\Delta\bar{C}$ and
``format'' denotes $-\Delta\bar{U}$. These are descriptive accounting
components, rather than causal effects.
The complete-grid aggregate includes MBPP and therefore
combines distinct correctness instruments.}
\label{fig:iclr_gain_decomposition}
\end{figure*}

For correctness without acceptance, $U=C-J$, the identity
\[
\Delta\bar J=\Delta\bar C-\Delta\bar U
\]
separates correctness changes from changes in correct-but-unaccepted outcomes. Figure~\ref{fig:iclr_gain_decomposition} visualizes this accounting; its components do not identify causal effects of SFT.

\FloatBarrier
\section{Generation Limits, Weighting and Headroom}
\label{app:robustness_extra}
\subsection{Limit-Hit Frequencies}
\begin{table}[!htbp]
\centering
\small
\setlength{\tabcolsep}{2.5pt}
\begin{filltab}{\columnwidth}{10}{lrrrr}
\toprule
\hdr & \multicolumn{2}{c}{Any candidate}
& \multicolumn{2}{c}{Selected candidate} \\
\cmidrule(lr){2-3}
\cmidrule(l){4-5}
\hdr Benchmark & Pre & Post & Pre & Post \\
\midrule
GSM8K
& 51.96 & 23.30 & 46.11 & 17.07 \\
LogiQA
& 53.18 & 0.05 & 48.47 & 0.05 \\
StrategyQA
& 29.76 & 0.00 & 23.59 & 0.00 \\
MBPP
& 28.59 & 2.56 & 24.21 & 2.15 \\
\bottomrule
\end{filltab}
\caption{\textbf{Frequency of responses reaching
generation-token limits.}
Values are percentages, with 13,500
selected-response records per benchmark
and evaluation stage.
Any-candidate rates indicate whether
at least one generated candidate reaches
the limit, whereas selected-candidate
rates concern the response chosen for
evaluation.
A limit hit is identified from generated-token
counts; native finish reasons are unavailable.
No recorded evaluation input prompt or
training example was truncated.}
\label{tab:lengths}
\end{table}

\subsection{Weighting After Filtering}

Filtering unbalances cell sizes and can empty cells. Let $\mathcal{C}_m^*$ be checkpoint $m$'s nonempty retained cells, $c^*$ the retained pairs in cell $c$, and $n_c^*=|c^*|$. The filtered estimator is
\begin{equation}
\widehat{\Delta X}^{*}
=\frac{1}{15}\sum_{m=1}^{15}
\frac{1}{|\mathcal{C}_m^*|}\sum_{c\in\mathcal{C}_m^*}
\frac{1}{n_c^*}\sum_{i\in c^*}\Delta X_i.
\label{eq:filtered_estimator}
\end{equation}
It averages within cells, then within checkpoints, then equally across checkpoints. For the no-candidate-at-limit subset, $\Delta V=14.47\pp$ under this weighting, versus $10.14\pp$ with equal pair weights. Neither corrects selection induced by filtering or recovers unobserved continuations. The balanced-grid result remains primary.

\subsection{Generation Volume}
\label{app:generation_cost}

\begin{figure*}[!tp]
\centering
\includegraphics[width=\textwidth]{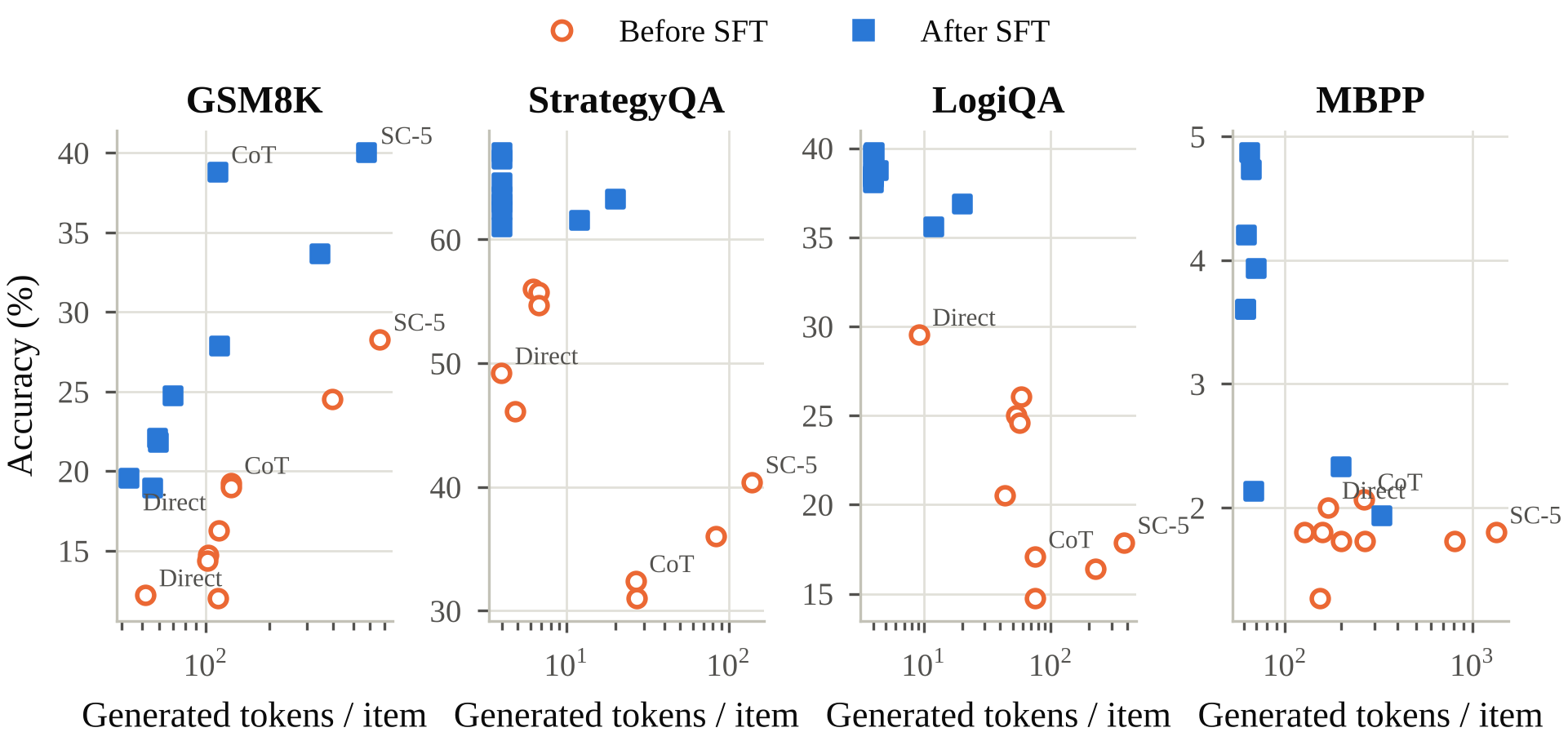}
\caption{\textbf{Joint success versus generated-token cost.}
Each point represents an inference configuration,
averaged over checkpoints, before or after SFT.
Self-consistency token counts include all generated
candidates. Generated-token counts provide a measure
of generation volume; they are not measurements of
wall-clock latency or monetary cost.
MBPP scores remain execution-interface diagnostics.}
\label{fig:iclr_cost}
\end{figure*}

Table~\ref{tab:iclr_generation_tokens} and Figure~\ref{fig:iclr_cost} report generated-token counts, including all self-consistency candidates. These measure evaluation-time generation volume, not training-token exposure, latency, or monetary cost.

\begin{table}[!htbp]
\centering
\small
\setlength{\tabcolsep}{5pt}
\begin{tabular}{@{}lrr@{}}
\toprule
\hdr & \multicolumn{2}{c}{Generated tokens per evaluation} \\
\cmidrule(lr){2-3}
\hdr Benchmark & Pre-SFT & Post-SFT \\
\midrule
GSM8K      & 201 & 161 \\
StrategyQA & 34  & 7   \\
LogiQA     & 108 & 7   \\
MBPP       & 386 & 109 \\
\midrule
Complete grid & 182 & 71 \\
\bottomrule
\end{tabular}
\caption{\textbf{Mean evaluation-time generation volume.}
Values are taken from the recorded generation diagnostics
and rounded to whole tokens.
Means average over 15 checkpoints, nine configurations,
and 100 items per benchmark.
For self-consistency, counts include all generated
candidates, so an evaluation can exceed the per-candidate
token limit. The complete-grid row averages over all
four benchmarks. Token counts do not directly measure
latency or monetary cost.}
\label{tab:iclr_generation_tokens}
\end{table}

\subsection{Baseline Acceptance and Headroom}

Table~\ref{tab:headroom} groups the 405 primary cells into quartiles of $A_0$, $C_0$, and $\Delta A$. The lowest $A_0$ quartile starts at 7.76\% acceptance and gains $85.19\pp$ in $A$ and $53.86\pp$ in $V$. The highest starts at 99.75\%, with almost no acceptance gain and $\Delta V=-4.60\pp$.

The acceptance ceiling mechanically limits gains in high-baseline cells. Conditioning on observed baselines or changes also permits selection effects and regression to the mean. The quartiles are descriptive, not evidence of a learning mechanism.

\begin{table*}[!tp]
\centering
\small
\setlength{\tabcolsep}{3pt}
\begin{filltab}{\textwidth}{16}{llrrrrrr}
\toprule
\hdr & & &
\multicolumn{2}{c}{Baseline rates (\%)}
& \multicolumn{3}{c}{Changes (pp)} \\
\cmidrule(lr){4-5}
\cmidrule(l){6-8}
\hdr Stratifier & Quartile & Cells
& $A_0$ & $C_0$
& $\Delta A$ & $\Delta C$ & $\Delta V$ \\
\midrule
$A_0$ & Q1
& 102 & 7.76 & 20.22
& +85.19 & +15.15 & +53.86 \\
$A_0$ & Q2
& 101 & 40.82 & 32.26
& +49.12 & +7.15 & +32.83 \\
$A_0$ & Q3
& 101 & 78.64 & 39.89
& +18.63 & +4.34 & +10.30 \\
$A_0$ & Q4
& 101 & 99.75 & 50.08
& +0.06 & +4.64 & -4.60 \\
\addlinespace[3pt]
$C_0$ & Q1
& 102 & 28.99 & 9.06
& +60.92 & +14.95 & +41.01 \\
$C_0$ & Q2
& 101 & 46.44 & 27.85
& +48.58 & +9.22 & +30.13 \\
$C_0$ & Q3
& 101 & 67.46 & 45.38
& +29.44 & +3.55 & +16.78 \\
$C_0$ & Q4
& 101 & 83.89 & 60.27
& +14.30 & +3.55 & +4.59 \\
\addlinespace[3pt]
$\Delta A$ & Q1
& 102 & 99.06 & 48.38
& -0.89 & +5.14 & -5.99 \\
$\Delta A$ & Q2
& 101 & 76.77 & 39.45
& +16.94 & +2.53 & +11.17 \\
$\Delta A$ & Q3
& 101 & 41.27 & 32.91
& +50.08 & +6.78 & +34.00 \\
$\Delta A$ & Q4
& 101 & 8.98 & 21.43
& +87.72 & +16.92 & +53.80 \\
\bottomrule
\end{filltab}
\caption{\textbf{Initial performance,
acceptance headroom, and observed
post-SFT changes.}
Each stratifier divides the same
405 primary evaluation cells into
increasing rank quartiles.
Stable tie resolution assigns
102 cells to Q1 and 101 to
each remaining quartile;
tied values at quartile
boundaries may be split.
Baseline rates are percentages,
while changes are percentage points.
$\Delta V$ represents the change
in the accepted-but-incorrect rate.
The quartiles are descriptive
and do not identify causal
effects of initial performance
or acceptance changes.}
\label{tab:headroom}
\end{table*}

\FloatBarrier
\section{Additional Paired-Outcome Tables}
\label{app:churn}
\begin{figure}[!htbp]
\centering
\includegraphics[width=\columnwidth]{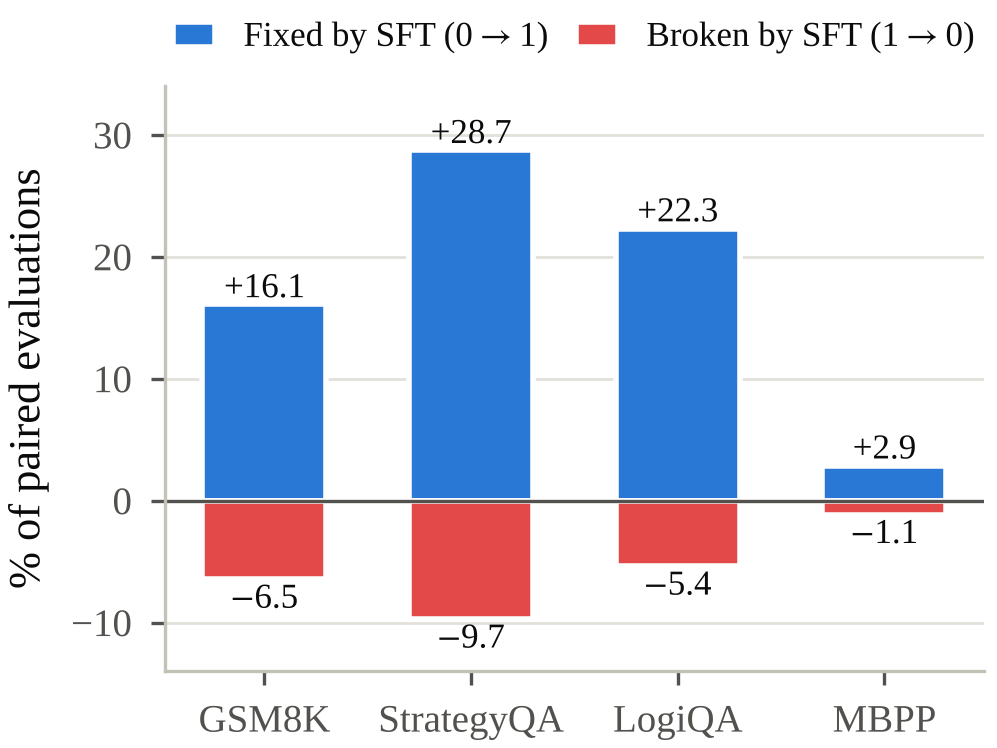}
\caption{\textbf{Joint-success acquisitions and regressions.}
Bars show the proportions of matched evaluations changing
from $J=0$ to $J=1$ and from $J=1$ to $J=0$ following SFT.
Each benchmark contains 13,500 matched pairs:
15 checkpoints, nine configurations, and 100 items.
These are transitions in joint success, rather than
correctness alone; the MBPP results remain subject to
the execution-interface limitations.}
\label{fig:iclr_churn}
\end{figure}

Figure~\ref{fig:iclr_churn} shows the joint-success transitions that accompany Table~\ref{tab:retention}. Table~\ref{tab:benchmarkE} gives the four-state transition matrices by benchmark, Table~\ref{tab:tests} the local paired tests described in Appendix~\ref{app:stats}, and Table~\ref{tab:interventions} the checkpoint-level assessments of fine-tuning discussed in Appendix~\ref{app:decisions}.

\begin{table*}[!tp]
\centering
\small
\setlength{\tabcolsep}{2.5pt}
\begin{minipage}[t]{0.48\textwidth}
\centering
\textbf{GSM8K}\\[3pt]
\begin{filltab}{\linewidth}{12}{lrrrrr}
\toprule
\hdr & \multicolumn{4}{c}{Post-SFT} & \\
\cmidrule(lr){2-5}
\hdr Pre-SFT & $E_1$ & $E_2$ & $E_3$ & $E_4$ & Total \\
\midrule
$E_1$ & 1,414 & 4,106 & 78 & 1,367 & 6,965 \\
$E_2$ & 342 & 2,415 & 14 & 422 & 3,193 \\
$E_3$ & 59 & 483 & 7 & 383 & 932 \\
$E_4$ & 85 & 770 & 16 & 1,539 & 2,410 \\
\midrule
Total & 1,900 & 7,774 & 115 & 3,711 & 13,500 \\
\bottomrule
\end{filltab}
\end{minipage}
\hfill
\begin{minipage}[t]{0.48\textwidth}
\centering
\textbf{LogiQA}\\[3pt]
\begin{filltab}{\linewidth}{12}{lrrrrr}
\toprule
\hdr & \multicolumn{4}{c}{Post-SFT} & \\
\cmidrule(lr){2-5}
\hdr Pre-SFT & $E_1$ & $E_2$ & $E_3$ & $E_4$ & Total \\
\midrule
$E_1$ & 4 & 3,605 & 1 & 1,874 & 5,484 \\
$E_2$ & 1 & 3,575 & 0 & 748 & 4,324 \\
$E_3$ & 3 & 422 & 0 & 390 & 815 \\
$E_4$ & 0 & 727 & 0 & 2,150 & 2,877 \\
\midrule
Total & 8 & 8,329 & 1 & 5,162 & 13,500 \\
\bottomrule
\end{filltab}
\end{minipage}

\par\medskip

\begin{minipage}[t]{0.48\textwidth}
\centering
\textbf{StrategyQA}\\[3pt]
\begin{filltab}{\linewidth}{12}{lrrrrr}
\toprule
\hdr & \multicolumn{4}{c}{Post-SFT} & \\
\cmidrule(lr){2-5}
\hdr Pre-SFT & $E_1$ & $E_2$ & $E_3$ & $E_4$ & Total \\
\midrule
$E_1$ & 0 & 800 & 1 & 1,220 & 2,021 \\
$E_2$ & 1 & 2,312 & 0 & 1,793 & 4,106 \\
$E_3$ & 0 & 484 & 0 & 866 & 1,350 \\
$E_4$ & 2 & 1,309 & 1 & 4,711 & 6,023 \\
\midrule
Total & 3 & 4,905 & 2 & 8,590 & 13,500 \\
\bottomrule
\end{filltab}
\end{minipage}
\hfill
\begin{minipage}[t]{0.48\textwidth}
\centering
\textbf{MBPP}\\[3pt]
\begin{filltab}{\linewidth}{12}{lrrrrr}
\toprule
\hdr & \multicolumn{4}{c}{Post-SFT} & \\
\cmidrule(lr){2-5}
\hdr Pre-SFT & $E_1$ & $E_2$ & $E_3$ & $E_4$ & Total \\
\midrule
$E_1$ & 453 & 6,323 & 13 & 155 & 6,944 \\
$E_2$ & 108 & 5,852 & 1 & 145 & 6,106 \\
$E_3$ & 14 & 104 & 7 & 86 & 211 \\
$E_4$ & 1 & 154 & 0 & 84 & 239 \\
\midrule
Total & 576 & 12,433 & 21 & 470 & 13,500 \\
\bottomrule
\end{filltab}
\end{minipage}
\caption{\textbf{Four-category acceptance--correctness
transitions by benchmark.}
The categories are defined by $(A,C)$:
$E_1=(0,0)$, neither accepted nor correct;
$E_2=(1,0)$, accepted but incorrect;
$E_3=(0,1)$, correct but not accepted; and
$E_4=(1,1)$, accepted and correct.
Each panel contains the same 13,500 matched
response pairs as Table~\ref{tab:benchmarkZ}.
Rows and columns indicate pre-SFT and
post-SFT outcomes, respectively.
MBPP correctness refers to the recorded
execution-test labels.}
\label{tab:benchmarkE}
\end{table*}

\begin{table}[!htbp]
\centering
\small
\setlength{\tabcolsep}{4pt}
\begin{filltab}{\columnwidth}{6}{lrr}
\toprule
\hdr Outcome & Increase & Decrease \\
\midrule
Evaluator acceptance ($A$) & 374 & 8 \\
Joint success ($J$) & 197 & 7 \\
Extracted/test correctness ($C$) & 110 & 21 \\
Accepted but incorrect ($V$) & 338 & 21 \\
\bottomrule
\end{filltab}
\caption{\textbf{Local paired-test outcomes
across the complete evaluation grid.}
Entries indicate the numbers of
evaluation cells with detected
increases or decreases under
exact McNemar tests, followed
by BH adjustment across
540 cells separately for
each outcome at $q<0.05$.
Cells share questions and
task-specific adapters and
must not be interpreted as
independent experimental
replications.
MBPP outcomes retain the
callable-interface limitation
described in
Appendix~\ref{app:mbpp}.}
\label{tab:tests}
\end{table}

\begin{table*}[!tp]
\centering
\small
\setlength{\tabcolsep}{3pt}
\begin{filltab}{\textwidth}{14}{lrrrrll}
\toprule
\hdr & \multicolumn{2}{c}{Joint success $J$}
& \multicolumn{2}{c}{Extracted-answer accuracy $C$}
& \multicolumn{2}{c}{Interval classification} \\
\cmidrule(lr){2-3}
\cmidrule(lr){4-5}
\cmidrule(l){6-7}
\hdr Checkpoint
& $\Delta J$ & 95\% CI
& $\Delta C$ & 95\% CI
& $J$ & $C$ \\
\midrule
Gemma 2 2B
& +5.33 & [1.59,9.19]
& -2.00 & [-5.81,1.85]
& Increase & Unresolved \\
Gemma 3 270M
& +15.56 & [13.30,17.78]
& +5.26 & [1.89,8.44]
& Increase & Increase \\
Gemma 3 1B
& +1.22 & [-3.07,5.52]
& -1.44 & [-5.78,2.89]
& Unresolved & Unresolved \\
\addlinespace[3pt]
Llama 3 8B
& +14.15 & [10.85,17.48]
& +6.59 & [3.19,9.93]
& Increase & Increase \\
Llama 3.1 8B
& +13.41 & [9.74,17.11]
& +9.26 & [5.44,13.00]
& Increase & Increase \\
Llama 3.2 1B
& +29.04 & [26.41,31.74]
& +3.74 & [0.56,6.85]
& Increase & Increase \\
Llama 3.2 3B
& +15.22 & [12.07,18.41]
& +6.96 & [3.67,10.37]
& Increase & Increase \\
\addlinespace[3pt]
Qwen 2.5 0.5B
& +16.70 & [14.56,18.85]
& +6.11 & [3.44,8.70]
& Increase & Increase \\
Qwen 2.5 1.5B
& +9.74 & [7.63,11.93]
& +7.63 & [5.48,9.85]
& Increase & Increase \\
Qwen 2.5 7B
& +14.22 & [10.85,17.70]
& +11.56 & [8.07,15.11]
& Increase & Increase \\
Qwen 3 0.6B
& +8.89 & [6.41,11.41]
& +8.11 & [5.67,10.59]
& Increase & Increase \\
Qwen 3 1.7B
& +10.30 & [5.96,14.56]
& +1.96 & [-2.82,6.63]
& Increase & Unresolved \\
Qwen 3.5 0.8B
& +16.96 & [14.00,20.00]
& +10.15 & [6.74,13.59]
& Increase & Increase \\
Qwen 3.5 2B
& +19.59 & [15.59,23.56]
& +13.26 & [8.93,17.59]
& Increase & Increase \\
Qwen 3.5 4B
& +37.56 & [34.26,40.93]
& +30.41 & [26.89,33.96]
& Increase & Increase \\
\bottomrule
\end{filltab}
\caption{\textbf{Observed pre/post-SFT changes
and interval-based assessments across
the primary benchmarks.}
Changes and 95\% bootstrap intervals
are expressed in percentage points.
Shared question identifiers are
resampled across checkpoints and
inference configurations.
An increase indicates an interval
entirely above zero, while unresolved
indicates that the interval contains zero.
The classifications are exploratory,
use marginal intervals without
multiple-comparison adjustment,
and do not establish equivalence
when a direction is unresolved.}
\label{tab:interventions}
\end{table*}
\FloatBarrier

\end{document}